\documentclass[preprint,nopreprintline,12pt]{elsarticle}

\usepackage[T1]{fontenc}
\usepackage{amsmath,amssymb}
\usepackage{graphicx}
\usepackage{booktabs}
\usepackage{multirow}
\usepackage{siunitx}
\usepackage{xcolor}
\usepackage{lineno}
\usepackage[section]{placeins} %
\usepackage{tikz}
\usetikzlibrary{positioning,calc,arrows.meta}
\usepackage{pgfplots}
\pgfplotsset{compat=1.18}
\usepgfplotslibrary{groupplots}
\usepackage[hidelinks]{hyperref}

\input{numbers}   %
\expandafter\def\csname num@ST5.n\endcsname{22}
\expandafter\def\csname num@ST5.same\endcsname{20}
\expandafter\def\csname num@ST5.changed\endcsname{2}
\expandafter\def\csname num@ST5.changedcells\endcsname{CW~$k{=}10$, CW~$k{=}20$}
\expandafter\def\csname num@ST5.CW.10.800\endcsname{+0.004}
\expandafter\def\csname num@ST5.CW.10.800.label\endcsname{var}
\expandafter\def\csname num@ST5.CW.10.1600\endcsname{+0.007}
\expandafter\def\csname num@ST5.CW.10.1600.label\endcsname{$+$}
\expandafter\def\csname num@ST5.CW.20.800\endcsname{$-$0.003}
\expandafter\def\csname num@ST5.CW.20.800.label\endcsname{$-$}
\expandafter\def\csname num@ST5.CW.20.1600\endcsname{+0.002}
\expandafter\def\csname num@ST5.CW.20.1600.label\endcsname{ns}
\expandafter\def\csname num@ST5.RF.1.800\endcsname{$-$0.001}
\expandafter\def\csname num@ST5.RF.1.800.label\endcsname{ns}
\expandafter\def\csname num@ST5.RF.1.1600\endcsname{$-$0.007}
\expandafter\def\csname num@ST5.RF.1.1600.label\endcsname{$-$}
\expandafter\def\csname num@ST5.GF.1.800\endcsname{+0.151}
\expandafter\def\csname num@ST5.GF.1.800.label\endcsname{$+$}
\expandafter\def\csname num@ST5.GF.1.1600\endcsname{+0.148}
\expandafter\def\csname num@ST5.GF.1.1600.label\endcsname{$+$}
\expandafter\def\csname num@ST5.PB.1.800\endcsname{$-$0.029}
\expandafter\def\csname num@ST5.PB.1.800.label\endcsname{$-$}
\expandafter\def\csname num@ST5.PB.1.1600\endcsname{$-$0.054}
\expandafter\def\csname num@ST5.PB.1.1600.label\endcsname{$-$}
\expandafter\def\csname num@ST5.VA.1.800\endcsname{$-$0.214}
\expandafter\def\csname num@ST5.VA.1.800.label\endcsname{$-$}
\expandafter\def\csname num@ST5.VA.1.1600\endcsname{$-$0.210}
\expandafter\def\csname num@ST5.VA.1.1600.label\endcsname{$-$}
\expandafter\def\csname num@ST5.CW.1.800\endcsname{+0.024}
\expandafter\def\csname num@ST5.CW.1.800.label\endcsname{$+$}
\expandafter\def\csname num@ST5.CW.1.1600\endcsname{+0.028}
\expandafter\def\csname num@ST5.CW.1.1600.label\endcsname{$+$}
\expandafter\def\csname num@ST5.IRF.1.800\endcsname{+0.020}
\expandafter\def\csname num@ST5.IRF.1.800.label\endcsname{$+$}
\expandafter\def\csname num@ST5.IRF.1.1600\endcsname{+0.023}
\expandafter\def\csname num@ST5.IRF.1.1600.label\endcsname{$+$}
\expandafter\def\csname num@ST1.changed\endcsname{1}
\expandafter\def\csname num@ST1.changedcells\endcsname{RF~$k{=}1$}
\expandafter\def\csname num@ST1.PB.dL\endcsname{0.040}
\expandafter\def\csname num@ST1.PB.worst\endcsname{0.246}
\expandafter\def\csname num@ST3.n\endcsname{22}
\expandafter\def\csname num@ST3.same\endcsname{18}
\expandafter\def\csname num@ST3.changed\endcsname{4}
\expandafter\def\csname num@ST3.changedcells\endcsname{RF~$k{=}50$, CW~$k{=}5$, CW~$k{=}10$, CW~$k{=}20$}
\expandafter\def\csname num@ST3.800.ft\endcsname{12}
\expandafter\def\csname num@ST3.800.fuse\endcsname{3}
\expandafter\def\csname num@ST3.800.var\endcsname{4}
\expandafter\def\csname num@ST3.800.ns\endcsname{3}
\expandafter\def\csname num@ST3.1600.ft\endcsname{10}
\expandafter\def\csname num@ST3.1600.fuse\endcsname{5}
\expandafter\def\csname num@ST3.1600.var\endcsname{4}
\expandafter\def\csname num@ST3.1600.ns\endcsname{3}
\expandafter\def\csname num@ST3.3200.ft\endcsname{9}
\expandafter\def\csname num@ST3.3200.fuse\endcsname{6}
\expandafter\def\csname num@ST3.3200.var\endcsname{5}
\expandafter\def\csname num@ST3.3200.ns\endcsname{2}
\expandafter\def\csname num@ST3.sel.ft\endcsname{10}
\expandafter\def\csname num@ST3.sel.fuse\endcsname{6}
\expandafter\def\csname num@ST3.sel.var\endcsname{4}
\expandafter\def\csname num@ST3.sel.ns\endcsname{2}
\expandafter\def\csname num@ST3.Lbehind\endcsname{13}
\expandafter\def\csname num@ST3.nsel.800\endcsname{3}
\expandafter\def\csname num@ST3.gain.800\endcsname{0.015}
\expandafter\def\csname num@ST3.gainPB.800.min\endcsname{0.020}
\expandafter\def\csname num@ST3.gainPB.800.max\endcsname{0.037}
\expandafter\def\csname num@ST3.nsel.1600\endcsname{9}
\expandafter\def\csname num@ST3.gain.1600\endcsname{0.012}
\expandafter\def\csname num@ST3.gainPB.1600.min\endcsname{0.009}
\expandafter\def\csname num@ST3.gainPB.1600.max\endcsname{0.022}
\expandafter\def\csname num@ST3.nsel.3200\endcsname{10}
\expandafter\def\csname num@ST3.gain.3200\endcsname{0.011}
\expandafter\def\csname num@ST3.gainPB.3200.min\endcsname{0.005}
\expandafter\def\csname num@ST3.gainPB.3200.max\endcsname{0.014}
\expandafter\def\csname num@ST3.edge\endcsname{10}
\expandafter\def\csname num@ST3.worseboth\endcsname{VA~$k{=}5$, VA~$k{=}10$}
\expandafter\def\csname num@ST3.worseFuse\endcsname{RF~$k{=}5$, RF~$k{=}10$, RF~$k{=}20$, VA~$k{=}5$, VA~$k{=}10$}
\expandafter\def\csname num@ST3.CW.5.800\endcsname{+0.004}
\expandafter\def\csname num@ST3.CW.5.800.label\endcsname{var}
\expandafter\def\csname num@ST3.CW.5.3200\endcsname{+0.010}
\expandafter\def\csname num@ST3.CW.5.3200.label\endcsname{$+$}
\expandafter\def\csname num@ST3.CW.5.sel\endcsname{+0.010}
\expandafter\def\csname num@ST3.CW.5.sel.label\endcsname{$+$}
\expandafter\def\csname num@ST3.CW.10.800\endcsname{+0.004}
\expandafter\def\csname num@ST3.CW.10.800.label\endcsname{ns}
\expandafter\def\csname num@ST3.CW.10.3200\endcsname{+0.009}
\expandafter\def\csname num@ST3.CW.10.3200.label\endcsname{$+$}
\expandafter\def\csname num@ST3.CW.10.sel\endcsname{+0.009}
\expandafter\def\csname num@ST3.CW.10.sel.label\endcsname{$+$}
\expandafter\def\csname num@ST3.CW.20.800\endcsname{$-$0.003}
\expandafter\def\csname num@ST3.CW.20.800.label\endcsname{$-$}
\expandafter\def\csname num@ST3.CW.20.3200\endcsname{+0.003}
\expandafter\def\csname num@ST3.CW.20.3200.label\endcsname{$+$}
\expandafter\def\csname num@ST3.CW.20.sel\endcsname{+0.003}
\expandafter\def\csname num@ST3.CW.20.sel.label\endcsname{$+$}
\expandafter\def\csname num@ST3.RF.50.800\endcsname{$-$0.010}
\expandafter\def\csname num@ST3.RF.50.800.label\endcsname{$-$}
\expandafter\def\csname num@ST3.RF.50.3200\endcsname{$-$0.007}
\expandafter\def\csname num@ST3.RF.50.3200.label\endcsname{var}
\expandafter\def\csname num@ST3.RF.50.sel\endcsname{$-$0.007}
\expandafter\def\csname num@ST3.RF.50.sel.label\endcsname{var}
\expandafter\def\csname num@ST3.VA.50.800\endcsname{$-$0.016}
\expandafter\def\csname num@ST3.VA.50.800.label\endcsname{$-$}
\expandafter\def\csname num@ST3.VA.50.3200\endcsname{$-$0.007}
\expandafter\def\csname num@ST3.VA.50.3200.label\endcsname{var}
\expandafter\def\csname num@ST3.VA.50.sel\endcsname{$-$0.010}
\expandafter\def\csname num@ST3.VA.50.sel.label\endcsname{$-$}
\expandafter\def\csname num@ST3.CW.20.abs\endcsname{0.003}
\expandafter\def\csname num@ST3.CW.20.lo\endcsname{+0.0001}
\expandafter\def\csname num@ST3.PBgap.min\endcsname{0.014}
\expandafter\def\csname num@ST3.PBgap.max\endcsname{0.018}
\expandafter\def\csname num@TS.L800\endcsname{0.825}
\expandafter\def\csname num@TS.L1600\endcsname{0.849}
\expandafter\def\csname num@TS.stuFT\endcsname{0.853}
\expandafter\def\csname num@TS.stuZS\endcsname{0.834}
\expandafter\def\csname num@TS.ZS\endcsname{0.845}
\expandafter\def\csname num@TS.T_M\endcsname{0.875}
\expandafter\def\csname num@TS.stuFT-L800\endcsname{+0.028}
\expandafter\def\csname num@TS.stuFT-L800.lo\endcsname{+0.025}
\expandafter\def\csname num@TS.stuFT-L800.hi\endcsname{+0.032}
\expandafter\def\csname num@TS.stuFT-L1600\endcsname{+0.004}
\expandafter\def\csname num@TS.stuFT-L1600.lo\endcsname{+0.003}
\expandafter\def\csname num@TS.stuFT-L1600.hi\endcsname{+0.006}
\expandafter\def\csname num@TS.stuFT-stuZS\endcsname{+0.019}
\expandafter\def\csname num@TS.stuFT-stuZS.lo\endcsname{+0.018}
\expandafter\def\csname num@TS.stuFT-stuZS.hi\endcsname{+0.021}
\expandafter\def\csname num@TS.stuFT-T_M\endcsname{$-$0.022}
\expandafter\def\csname num@TS.stuFT-T_M.lo\endcsname{$-$0.024}
\expandafter\def\csname num@TS.stuFT-T_M.hi\endcsname{$-$0.020}
\expandafter\def\csname num@TS.margin\endcsname{0.02}
\expandafter\def\csname num@CW.neval\endcsname{21}
\expandafter\def\csname num@TS.met\endcsname{not met}
\expandafter\def\csname num@FL.n\endcsname{28}
\expandafter\def\csname num@FL.better\endcsname{22}
\expandafter\def\csname num@FL.ns\endcsname{6}
\expandafter\def\csname num@FL.worse\endcsname{0}
\expandafter\def\csname num@FL.nscells\endcsname{GF~$k{=}5$, GF~$k{=}10$, GF~$k{=}20$, GF~$k{=}50$, IRF~$k{=}10$, IRF~$k{=}20$}
\expandafter\def\csname num@FL.ng.better\endcsname{22}
\expandafter\def\csname num@FL.ng.ns\endcsname{6}
\expandafter\def\csname num@FL.ng.worse\endcsname{0}
\expandafter\def\csname num@FL.GF.1\endcsname{0.291}
\expandafter\def\csname num@FL.ng.GF.1\endcsname{0.025}
\expandafter\def\csname num@FL.PB.1\endcsname{0.262}
\expandafter\def\csname num@FL.ng.PB.1\endcsname{0.093}
\expandafter\def\csname num@FL.wins\endcsname{9}
\expandafter\def\csname num@FL.winsL\endcsname{6}
\expandafter\def\csname num@FL.winsLcells\endcsname{GF~$k{=}10$, CW~$k{=}1$, IRF~$k{=}1$, IRF~$k{=}5$, IRF~$k{=}10$, IRF~$k{=}20$}
\expandafter\def\csname num@FL.winsLgain\endcsname{CW~$k{=}1$, IRF~$k{=}1$, IRF~$k{=}5$}
\expandafter\def\csname num@ZS.n\endcsname{28}
\expandafter\def\csname num@ZS.better\endcsname{22}
\expandafter\def\csname num@ZS.worse\endcsname{2}
\expandafter\def\csname num@ZS.worsecells\endcsname{GF~$k{=}1$, VA~$k{=}1$}
\expandafter\def\csname num@ZS.othercells\endcsname{RF~$k{=}1$, GF~$k{=}10$, GF~$k{=}20$, IRF~$k{=}1$}
\expandafter\def\csname num@KL.strict.fuse\endcsname{11}
\expandafter\def\csname num@KL.strict.ft\endcsname{14}
\expandafter\def\csname num@KL.strict.ns\endcsname{3}
\expandafter\def\csname num@KL.main.fuse\endcsname{9}
\expandafter\def\csname num@KL.main.ft\endcsname{14}
\expandafter\def\csname num@KL.main.ns\endcsname{5}
\expandafter\def\csname num@KL.guard.fuse\endcsname{12}
\expandafter\def\csname num@KL.guard.ft\endcsname{13}
\expandafter\def\csname num@KL.guard.ns\endcsname{3}
\expandafter\def\csname num@KL.n\endcsname{28}
\expandafter\def\csname num@KL.changed\endcsname{5}
\expandafter\def\csname num@KL.tofuse\endcsname{RF~$k{=}5$, GF~$k{=}5$, CW~$k{=}10$}
\expandafter\def\csname num@KL.tofuse.n\endcsname{3}
\expandafter\def\csname num@KL.toft\endcsname{GF~$k{=}1$}
\expandafter\def\csname num@KL.toft.n\endcsname{1}
\expandafter\def\csname num@KL.tons\endcsname{CW~$k{=}20$}
\expandafter\def\csname num@KL.tons.n\endcsname{1}
\expandafter\def\csname num@KL.dft.lower\endcsname{18}
\expandafter\def\csname num@KL.dft.higher\endcsname{3}
\expandafter\def\csname num@KL.dft.same\endcsname{7}
\expandafter\def\csname num@KL.gap.k1\endcsname{0.015}
\expandafter\def\csname num@KL.gap.k5\endcsname{0.003}
\expandafter\def\csname num@KL.big.fuse\endcsname{$-$0.208}
\expandafter\def\csname num@KL.big.fusecell\endcsname{VA~$k{=}1$}
\expandafter\def\csname num@KL.big.ft\endcsname{+0.095}
\expandafter\def\csname num@KL.big.ftcell\endcsname{GF~$k{=}5$}
\expandafter\def\csname num@KL.runs.mixed\endcsname{GF~$k{=}10$}
\expandafter\def\csname num@KL.dft.mean\endcsname{$-$0.008}
\expandafter\def\csname num@KL.dft.worst\endcsname{$-$0.091}
\expandafter\def\csname num@KL.dft.worstcell\endcsname{GF~$k{=}5$}
\expandafter\def\csname num@KL.RF.1.d\endcsname{$-$0.003}
\expandafter\def\csname num@KL.RF.1.dft\endcsname{+0.001}
\expandafter\def\csname num@KL.RF.1.fuse\endcsname{0.873}
\expandafter\def\csname num@KL.RF.1.ft\endcsname{0.875}
\expandafter\def\csname num@KL.RF.5.d\endcsname{+0.014}
\expandafter\def\csname num@KL.RF.5.dft\endcsname{$-$0.013}
\expandafter\def\csname num@KL.RF.5.fuse\endcsname{0.887}
\expandafter\def\csname num@KL.RF.5.ft\endcsname{0.873}
\expandafter\def\csname num@KL.RF.10.d\endcsname{$-$0.010}
\expandafter\def\csname num@KL.RF.10.dft\endcsname{+0.003}
\expandafter\def\csname num@KL.RF.10.fuse\endcsname{0.891}
\expandafter\def\csname num@KL.RF.10.ft\endcsname{0.901}
\expandafter\def\csname num@KL.RF.20.d\endcsname{$-$0.009}
\expandafter\def\csname num@KL.RF.20.dft\endcsname{$-$0.002}
\expandafter\def\csname num@KL.RF.20.fuse\endcsname{0.893}
\expandafter\def\csname num@KL.RF.20.ft\endcsname{0.902}
\expandafter\def\csname num@KL.RF.50.d\endcsname{$-$0.011}
\expandafter\def\csname num@KL.RF.50.dft\endcsname{+0.001}
\expandafter\def\csname num@KL.RF.50.fuse\endcsname{0.899}
\expandafter\def\csname num@KL.RF.50.ft\endcsname{0.910}
\expandafter\def\csname num@KL.GF.1.d\endcsname{$-$0.073}
\expandafter\def\csname num@KL.GF.1.dft\endcsname{$-$0.036}
\expandafter\def\csname num@KL.GF.1.fuse\endcsname{0.561}
\expandafter\def\csname num@KL.GF.1.ft\endcsname{0.634}
\expandafter\def\csname num@KL.GF.5.d\endcsname{+0.095}
\expandafter\def\csname num@KL.GF.5.dft\endcsname{$-$0.091}
\expandafter\def\csname num@KL.GF.5.fuse\endcsname{0.842}
\expandafter\def\csname num@KL.GF.5.ft\endcsname{0.747}
\expandafter\def\csname num@KL.GF.10.d\endcsname{+0.048}
\expandafter\def\csname num@KL.GF.10.dft\endcsname{+0.020}
\expandafter\def\csname num@KL.GF.10.fuse\endcsname{0.849}
\expandafter\def\csname num@KL.GF.10.ft\endcsname{0.801}
\expandafter\def\csname num@KL.GF.20.d\endcsname{+0.038}
\expandafter\def\csname num@KL.GF.20.dft\endcsname{$-$0.008}
\expandafter\def\csname num@KL.GF.20.fuse\endcsname{0.853}
\expandafter\def\csname num@KL.GF.20.ft\endcsname{0.815}
\expandafter\def\csname num@KL.GF.50.d\endcsname{+0.011}
\expandafter\def\csname num@KL.GF.50.dft\endcsname{$-$0.011}
\expandafter\def\csname num@KL.GF.50.fuse\endcsname{0.851}
\expandafter\def\csname num@KL.GF.50.ft\endcsname{0.839}
\expandafter\def\csname num@KL.PB.1.d\endcsname{$-$0.194}
\expandafter\def\csname num@KL.PB.1.dft\endcsname{$-$0.004}
\expandafter\def\csname num@KL.PB.1.fuse\endcsname{0.665}
\expandafter\def\csname num@KL.PB.1.ft\endcsname{0.859}
\expandafter\def\csname num@KL.PB.5.d\endcsname{$-$0.010}
\expandafter\def\csname num@KL.PB.5.dft\endcsname{$-$0.012}
\expandafter\def\csname num@KL.PB.5.fuse\endcsname{0.859}
\expandafter\def\csname num@KL.PB.5.ft\endcsname{0.869}
\expandafter\def\csname num@KL.PB.10.d\endcsname{$-$0.024}
\expandafter\def\csname num@KL.PB.10.dft\endcsname{+0.000}
\expandafter\def\csname num@KL.PB.10.fuse\endcsname{0.859}
\expandafter\def\csname num@KL.PB.10.ft\endcsname{0.884}
\expandafter\def\csname num@KL.PB.20.d\endcsname{$-$0.033}
\expandafter\def\csname num@KL.PB.20.dft\endcsname{+0.001}
\expandafter\def\csname num@KL.PB.20.fuse\endcsname{0.853}
\expandafter\def\csname num@KL.PB.20.ft\endcsname{0.887}
\expandafter\def\csname num@KL.PB.50.d\endcsname{$-$0.024}
\expandafter\def\csname num@KL.PB.50.dft\endcsname{$-$0.004}
\expandafter\def\csname num@KL.PB.50.fuse\endcsname{0.862}
\expandafter\def\csname num@KL.PB.50.ft\endcsname{0.886}
\expandafter\def\csname num@KL.VA.1.d\endcsname{$-$0.208}
\expandafter\def\csname num@KL.VA.1.dft\endcsname{$-$0.005}
\expandafter\def\csname num@KL.VA.1.fuse\endcsname{0.586}
\expandafter\def\csname num@KL.VA.1.ft\endcsname{0.794}
\expandafter\def\csname num@KL.VA.5.d\endcsname{$-$0.035}
\expandafter\def\csname num@KL.VA.5.dft\endcsname{$-$0.006}
\expandafter\def\csname num@KL.VA.5.fuse\endcsname{0.814}
\expandafter\def\csname num@KL.VA.5.ft\endcsname{0.849}
\expandafter\def\csname num@KL.VA.10.d\endcsname{$-$0.028}
\expandafter\def\csname num@KL.VA.10.dft\endcsname{$-$0.010}
\expandafter\def\csname num@KL.VA.10.fuse\endcsname{0.809}
\expandafter\def\csname num@KL.VA.10.ft\endcsname{0.836}
\expandafter\def\csname num@KL.VA.20.d\endcsname{$-$0.020}
\expandafter\def\csname num@KL.VA.20.dft\endcsname{+0.000}
\expandafter\def\csname num@KL.VA.20.fuse\endcsname{0.834}
\expandafter\def\csname num@KL.VA.20.ft\endcsname{0.854}
\expandafter\def\csname num@KL.VA.50.d\endcsname{$-$0.011}
\expandafter\def\csname num@KL.VA.50.dft\endcsname{$-$0.007}
\expandafter\def\csname num@KL.VA.50.fuse\endcsname{0.843}
\expandafter\def\csname num@KL.VA.50.ft\endcsname{0.854}
\expandafter\def\csname num@KL.CW.1.d\endcsname{+0.028}
\expandafter\def\csname num@KL.CW.1.dft\endcsname{$-$0.003}
\expandafter\def\csname num@KL.CW.1.fuse\endcsname{0.890}
\expandafter\def\csname num@KL.CW.1.ft\endcsname{0.863}
\expandafter\def\csname num@KL.CW.5.d\endcsname{+0.026}
\expandafter\def\csname num@KL.CW.5.dft\endcsname{$-$0.021}
\expandafter\def\csname num@KL.CW.5.fuse\endcsname{0.892}
\expandafter\def\csname num@KL.CW.5.ft\endcsname{0.866}
\expandafter\def\csname num@KL.CW.10.d\endcsname{+0.010}
\expandafter\def\csname num@KL.CW.10.dft\endcsname{$-$0.007}
\expandafter\def\csname num@KL.CW.10.fuse\endcsname{0.892}
\expandafter\def\csname num@KL.CW.10.ft\endcsname{0.882}
\expandafter\def\csname num@KL.CW.20.d\endcsname{+0.001}
\expandafter\def\csname num@KL.CW.20.dft\endcsname{$-$0.003}
\expandafter\def\csname num@KL.CW.20.fuse\endcsname{0.892}
\expandafter\def\csname num@KL.CW.20.ft\endcsname{0.891}
\expandafter\def\csname num@KL.IRF.1.d\endcsname{+0.020}
\expandafter\def\csname num@KL.IRF.1.dft\endcsname{+0.000}
\expandafter\def\csname num@KL.IRF.1.fuse\endcsname{0.897}
\expandafter\def\csname num@KL.IRF.1.ft\endcsname{0.877}
\expandafter\def\csname num@KL.IRF.5.d\endcsname{+0.023}
\expandafter\def\csname num@KL.IRF.5.dft\endcsname{$-$0.008}
\expandafter\def\csname num@KL.IRF.5.fuse\endcsname{0.905}
\expandafter\def\csname num@KL.IRF.5.ft\endcsname{0.882}
\expandafter\def\csname num@KL.IRF.10.d\endcsname{+0.012}
\expandafter\def\csname num@KL.IRF.10.dft\endcsname{$-$0.003}
\expandafter\def\csname num@KL.IRF.10.fuse\endcsname{0.905}
\expandafter\def\csname num@KL.IRF.10.ft\endcsname{0.893}
\expandafter\def\csname num@KL.IRF.20.d\endcsname{+0.010}
\expandafter\def\csname num@KL.IRF.20.dft\endcsname{$-$0.003}
\expandafter\def\csname num@KL.IRF.20.fuse\endcsname{0.905}
\expandafter\def\csname num@KL.IRF.20.ft\endcsname{0.895}
\expandafter\def\csname num@KL.k1.n\endcsname{6}
\expandafter\def\csname num@KL.k1.mean\endcsname{$-$0.072}
\expandafter\def\csname num@KL.k1.fuse\endcsname{2}
\expandafter\def\csname num@KL.k1.ft\endcsname{3}
\expandafter\def\csname num@KL.k1.lossfuse\endcsname{0.208}
\expandafter\def\csname num@KL.k1.lossft\endcsname{0.028}
\expandafter\def\csname num@KL.k5.n\endcsname{22}
\expandafter\def\csname num@KL.k5.mean\endcsname{+0.003}
\expandafter\def\csname num@KL.k5.fuse\endcsname{9}
\expandafter\def\csname num@KL.k5.ft\endcsname{11}
\expandafter\def\csname num@KL.k5.lossfuse\endcsname{0.035}
\expandafter\def\csname num@KL.k5.lossft\endcsname{0.095}
\newcommand{\irfNtiles}{80}
\newcommand{\irfNtune}{30}
\newcommand{\irfNeval}{50}
\newcommand{\irfNdates}{20}
\newcommand{\irfNblocksTune}{8}
\newcommand{\irfNblocksEval}{16}
\newcommand{\irfPremaskIoUmedian}{0.985}
\newcommand{\irfPremaskIoUmin}{0.790}
\newcommand{\irfNunchanged}{14}
\newcommand{\irfFgMedianPct}{27}
\newcommand{\irfFgMinPct}{7}
\newcommand{\irfFgMaxPct}{63}

\newcommand{\irfPremaskIoUevalMean}{0.967}

\begin{document}

\begin{frontmatter}

\title{Fine-tuning versus fusion for adapting SAM\,3 to plant segmentation with few labelled images: a controlled comparison on six datasets}

\author[unvr]{Mehran Tarif\corref{cor1}}
\ead{mehran.tarifhokmabadi@univr.it}
\author[unvr]{Fatemeh Moradi}
\author[irf]{Marcello Militello}
\author[unvr]{Davide Quaglia}

\cortext[cor1]{Corresponding author}
\affiliation[unvr]{organization={Department of Computer Science, University of Verona},
            city={Verona}, postcode={37134}, country={Italy}}
\affiliation[irf]{organization={Istituto Regionale per la Floricoltura (IRF)},
            city={Sanremo}, country={Italy}}

\begin{abstract}
Segmentation of a new target often starts from few labelled images. With SAM\,3, a text-prompted foundation
model, two routes are open: fine-tune it, or keep it frozen and average its output with that of a small network trained on
these images. We compared both on plant and flower segmentation, with
1 to 50 labelled images and five random draws, on five public datasets, where the fusion was developed, and on a
new greenhouse dataset, labelled by correcting rule-based masks. Fine-tuning chose its learning rate and
output mode with extra labelled images and was repeated three times; a difference in accuracy (IoU) was
robust only if it held in every run. Neither was better everywhere: of \res{R3.all.n} dataset and support-size
combinations, \res{R3.all.ft} robustly
favoured fine-tuning and \res{R3.all.fuse} fusion, including all on the greenhouse data (without a post-hoc safeguard,
\res{S.ng.ft} and \res{S.ng.fuse}; resampling draws too, \res{HB.ft} and \res{HB.fuse}). With fine-tuning settings taken
from the other datasets and no safeguard (exploratory, single run), \res{KL.strict.ft} favoured fine-tuning,
\res{KL.strict.fuse} fusion and \res{KL.strict.ns} neither. Selecting the training length of the small network on extra labels (later analysis, three draws) changed \res{ST3.changed} of
\res{ST3.n} outcomes, all towards fusion. Fusion gained over its two parts mainly when they were similarly accurate.
Combining the fine-tuned SAM\,3 with the small network was often better than either (secondary, single run). A rule
picking a route by cross-validation was, on average, better than always fusing and not worse,
but not better, than always fine-tuning. Data and code are released.
\end{abstract}


\end{frontmatter}

\section{Introduction}\label{sec:intro}

Segmentation models are often needed for a new object category or imaging set-up for which only a handful of labelled
images exist. Pixel-level labels are slow to produce, and training a specialised network usually takes many of them.
Foundation models such as the Segment Anything family~\cite{kirillov2023sam,ravi2025sam2} reduce this need, and
SAM\,3~\cite{carion2025sam3} segments a concept from a short text prompt. Used without adaptation, however, such models
can remain below networks trained on the target
data~\cite{carraro2023sam,williams2024leafonlysam,sapkota2025sam3yolo,pawar2027sam3agri}. The practical question is then
how a few labels should be spent.

Two routes are open. The first fine-tunes the foundation model on the labelled
images~\cite{chen2023samadapter,xu2026sam3lesion,blushtein2025sam3rs}. It adapts the stronger model, but with few images it can distort
pre-trained features~\cite{kumar2022finetuning}, and its hyperparameters are hard to select without a larger labelled
set~\cite{oliver2018realistic,perez2021truefewshot}. The second keeps the foundation model frozen, trains a small
network on the same labels and combines the two outputs~\cite{zhang2022tipadapter,zhang2024persam}. It avoids changing
the foundation model, but depends on what the small network adds. It is not obvious which route makes better use of a few labels. Results that rest on one draw of the labelled images or one training run
can also be unstable~\cite{dodge2020finetuning,bouthillier2021variance}.

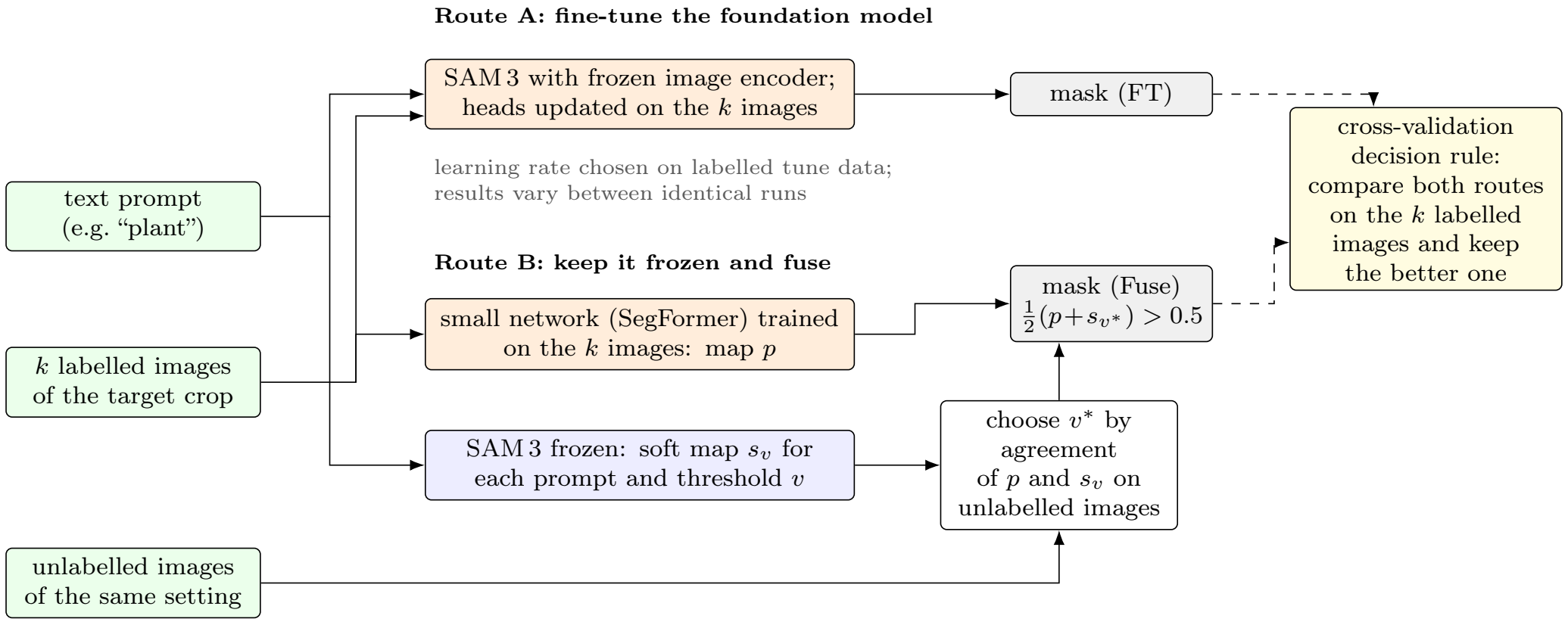
\begin{figure}[!htbp]
\centering
\resizebox{\textwidth}{!}{\begin{tikzpicture}[
  font=\fontsize{8}{9.6}\selectfont, >=Latex,
  box/.style={draw, rounded corners=2pt, align=center, inner sep=3pt, fill=white},
  frozen/.style={box, fill=blue!7},
  trained/.style={box, fill=orange!14},
  data/.style={box, fill=green!8, text width=27mm},
  outp/.style={box, fill=gray!12, text width=21mm},
  lab/.style={font=\fontsize{7}{8.4}\selectfont\bfseries, anchor=west},
  note/.style={font=\fontsize{7}{8.4}\selectfont, text=black!65, align=left, anchor=north west}]
\node[data] (prompt) at (0, 2.3) {text prompt\\(e.g.\ ``plant'')};
\node[data] (sup)    at (0, 0.4) {$k$ labelled images\\of the target crop};
\node[data] (unl)    at (0,-1.9) {unlabelled images\\of the same setting};
\node[lab] at (3.3, 4.6) {Route A: fine-tune the foundation model};
\node[trained, text width=47mm] (ft) at (5.8, 3.7) {SAM\,3 with frozen image encoder;\\heads updated on the $k$ images};
\node[note] at (3.3, 3.1) {learning rate chosen on labelled tune data;\\results vary between identical runs};
\node[outp] (ftm) at (11.2, 3.7) {mask (FT)};
\node[lab] at (3.3, 1.75) {Route B: keep it frozen and fuse};
\node[trained, text width=47mm] (seg) at (5.8, 0.95) {small network (SegFormer) trained\\on the $k$ images: map $p$};
\node[frozen, text width=47mm] (s3) at (5.8,-0.55) {SAM\,3 frozen: soft map $s_v$ for\\each prompt and threshold $v$};
\node[box, text width=25mm] (agree) at (10.6,-0.55) {choose $v^\ast$ by agreement\\of $p$ and $s_v$ on\\unlabelled images};
\node[outp] (fm) at (11.2, 1.3) {mask (Fuse)\\$\tfrac12(p+s_{v^\ast})>0.5$};
\node[box, fill=yellow!14, text width=29mm] (rule) at (14.8, 2.5) {cross-validation\\decision rule:\\compare both routes\\on the $k$ labelled\\images and keep\\the better one};
\draw[->] (prompt.east) -- (2.25,2.3) |- (ft.west);
\draw[->] (2.25,2.3) |- (s3.west);
\draw[->] (sup.east) -- (2.55,0.4) |- ($(ft.west)+(0,-0.25)$);
\draw[->] (2.55,0.4) |- (seg.west);
\draw[->] (unl.east) -- (10.6,-1.9) -- (agree.south);
\draw[->] (s3.east) -- (agree.west);
\draw[->] (seg.east) -- (8.95,0.95) -- (8.95,1.3) -- (fm.west);
\draw[->] (agree.north) -- (10.6,0.55) -- ($(fm.south)+(-0.6,0)$);
\draw[->] (ft) -- (ftm);
\draw[->, dashed] (ftm.east) -| ($(rule.north)+(-0.6,0)$);
\draw[->, dashed] (fm.east) -- ($(fm.east)+(0.7,0)$) |- ($(rule.west)+(0,-0.5)$);
\end{tikzpicture}}
\caption{The two ways of adapting SAM\,3 to a new target that this study compares. Route A fine-tunes the
SAM\,3 heads on the $k$ labelled images; it needs a learning rate chosen on labelled tune data and its result
varies between runs. Route B keeps SAM\,3 frozen, trains only a small segmentation network on the $k$ images,
chooses the SAM\,3 prompt and threshold by agreement with that network on unlabelled images, and averages the
two probability maps. The decision rule chooses between the routes by cross-validation on the $k$
labelled images, with the FT learning rate fixed on tune.}
\label{fig:routes}
\end{figure}

We compare the two routes with SAM\,3 and a SegFormer network under one protocol (Fig.~\ref{fig:routes}). Plant and flower segmentation serves as the
test case, because it spans thin leaves, dense canopies, single flowers and strong changes of scale and background
within one binary task. The evaluation covers five public datasets and a new greenhouse dataset, one to fifty labelled
images (one to twenty on the two smaller datasets), five random draws for each support size and three fine-tuning runs.
A difference between the routes is called robust only if it has the same sign and is significant in all three runs. The
conclusions are limited to this type of binary segmentation. The learning rate and output mode of fine-tuning were
selected on up to a hundred further labelled images per draw, so the fine-tuning results use more labels than the
support size states. The robustness rule, the decision rule, the explanatory analyses and the experiment on the new dataset were
specified in a written plan before their results existed; the fusion method and the first comparison on the public
datasets were exploratory, and analyses designed later are labelled as such.

The contributions are:
\begin{enumerate}
\item A controlled comparison of fine-tuning and output fusion for few-shot segmentation with a text-prompted
foundation model. Neither route dominates: of \res{R3.all.n} combinations of dataset and support size, \res{R3.all.ft}
robustly favour fine-tuning and \res{R3.all.fuse} favour fusion (800 steps, five draws).
\item A test of a rule that chooses between the routes by cross-validation on the labelled images.
\item An analysis of when fusion helps, and of how much the comparison depends on the training run, the draw of the
labelled images and the training length of the small network. The gain of fusion over the better of its two components is consistent with the accuracy gap
between them, partly for a mechanical reason.
\item A greenhouse dataset of \irfNtiles{} labelled ranunculus tiles, with the code and all per-image results.
\end{enumerate}

\section{Related work}\label{sec:related}

\subsection{Segmentation foundation models}

The Segment Anything Model (SAM)~\cite{kirillov2023sam} made promptable, class-agnostic segmentation available as a
pre-trained model, and SAM\,2~\cite{ravi2025sam2} extended it to video. SAM\,3~\cite{carion2025sam3} adds concept
prompts: a short noun phrase or an image exemplar returns masks for all matching instances, together with a semantic
mask. The target can thus be named directly, which is the setting we study.

Plant images are a common test of these models outside their training data, mostly without adaptation. SAM was assessed
on objects in precision agriculture~\cite{carraro2023sam}, combined with post-processing to segment potato
leaves~\cite{williams2024leafonlysam} and with other models to segment grape bunches~\cite{devanna2025grape}; zero-shot
SAM\,3 was compared with fine-tuned YOLO11 models on apples~\cite{sapkota2025sam3yolo} and evaluated across crops and
field conditions~\cite{pawar2027sam3agri}. These studies mostly compare a foundation model used as it is with fully
supervised specialists. The case in between, with a handful of labelled images, has received less attention.

\subsection{Adapting SAM with few labels}

One family of methods changes the model's weights. SAM-Adapter~\cite{chen2023samadapter} and the Medical SAM
Adapter~\cite{wu2025medsamadapter} insert small trainable modules, and MedSAM~\cite{ma2024medsam} fine-tunes SAM on a
large collection of medical images. For SAM\,3, SAM3-UNet~\cite{xiong2025sam3unet} pairs the image encoder with an
adapter and a light decoder, Xu et al.~\cite{xu2026sam3lesion} compare partial-module, adapter-based and full
fine-tuning, and Blushtein-Livnon et al.~\cite{blushtein2025sam3rs} report gains over zero-shot inference, followed by
diminishing returns, with increasing supervision on remote sensing targets.

The second family leaves the foundation model untouched. PerSAM~\cite{zhang2024persam} derives a location prior and
target-guided attention from a single annotated image, and Matcher~\cite{liu2024matcher} uses feature matching with a
separate encoder to produce prompts for SAM. Our fine-tuning route belongs to the first family. Our fusion route is
closer to the second: SAM\,3 stays frozen, and a small network trained on the labelled images also guides the
choice of prompt and threshold.

\subsection{Few-shot segmentation}

Few-shot semantic segmentation was formalised as segmenting a novel class given $k$ annotated support images, after
meta-training on base classes~\cite{shaban2017oslsm}. Later networks align class prototypes~\cite{wang2019panet}, use
prior masks~\cite{tian2022pfenet} or analyse dense feature correlations~\cite{min2021hsnet}, and one was evaluated for
crop and weed segmentation~\cite{catalano2026fewshot}; few-shot methods for agricultural images have also been reviewed
and benchmarked~\cite{wu2025weedfewshot,li2021metalearning}. In our setting each dataset has one fixed target class and there is no
meta-training. Simple transfer-learning baselines can compete with meta-learning when evaluated
consistently~\cite{chen2019closer}, so we compare plain fine-tuning and a simple fusion under one protocol.

\subsection{Fine-tuning versus combining models}

Fine-tuning pre-trained networks is long established~\cite{abdalla2019finetuning}, but it can distort pre-trained
features and underperform out of distribution~\cite{kumar2022finetuning}. WiSE-FT~\cite{wortsman2022wiseft} interpolates
the weights of a zero-shot and a fine-tuned model, and Tip-Adapter~\cite{zhang2022tipadapter} combines zero-shot CLIP
predictions with a cache of few-shot examples. Averaging the predictions of several models is a long-standing way to
improve accuracy and calibration~\cite{lakshminarayanan2017ensembles}. The averaging step of our fusion is the simplest form of this
idea; the SAM\,3 prompt and threshold are chosen without labels, by agreement with the small network.

\subsection{Evaluation practice in the few-label regime}

Choosing hyperparameters on a large labelled validation set gives an optimistic picture of methods meant for small
labelled sets~\cite{oliver2018realistic,perez2021truefewshot}. Fine-tuning results also vary with the random seed and
data order~\cite{dodge2020finetuning}, and benchmark comparisons that ignore this variance can reach wrong
conclusions~\cite{bouthillier2021variance}. These points shaped our protocol (Sections~\ref{sec:protocol}
and~\ref{sec:prereg}).

\section{Methods}\label{sec:methods}

\subsection{Task and evaluation measure}\label{sec:task}

The task is binary segmentation of an RGB image into target and background. The target is \emph{plant} (all living
plant material, crop and weeds) on five datasets and \emph{flower} on the flower photographs
(Table~\ref{tab:datasets}). For a predicted mask $\hat{M}$ and a reference mask $M$, the score of one image is
\begin{equation}
  \mathrm{IoU}(\hat{M}, M) = \frac{|\hat{M} \cap M|}{|\hat{M} \cup M|},
\end{equation}
with $\mathrm{IoU}=1$ when both masks are empty. Void pixels (GrowliFlower only) are excluded. A method is scored on a
split by the mean IoU over its images.

\subsection{Datasets}\label{sec:datasets}

We use five public datasets and one dataset collected and labelled for this study
(Table~\ref{tab:datasets}, Fig.~\ref{fig:examples}). Every dataset has two disjoint splits. The $k$ support images are
drawn from the \emph{tune} split, and methods are compared on the \emph{eval} split. In the main comparison, every choice that
needs labels is made on the tune split. Eval results of the public datasets were seen while the fusion was developed and
motivated some later analyses (Section~\ref{sec:prereg}); one stress test selects on eval by design (Supplementary material).

\begin{table}[!htbp]
\centering
\caption{Datasets and splits. $k$: support sizes used. The tune split of CWFID is the official
training list without image 28, which is also in the official test list.}
\label{tab:datasets}
\footnotesize
\setlength{\tabcolsep}{4pt}
\resizebox{\textwidth}{!}{%
\begin{tabular}{@{}llllrrl@{}}
\toprule
Code & Dataset & Imagery & Target & Tune & Eval & $k$ \\
\midrule
RF  & Oxford Flowers 102~\cite{nilsback2008flowers} & flower photographs & flower & 300 & 1058 & 1, 5, 10, 20, 50 \\
GF  & GrowliFlower~\cite{kierdorf2023growliflower} & cauliflower field & plant & 326 & 330 & 1, 5, 10, 20, 50 \\
PB  & PhenoBench~\cite{weyler2024phenobench} & sugar beet field & plant & 300 & 772 & 1, 5, 10, 20, 50 \\
VA  & VegAnn~\cite{madec2023vegann} & multi-crop, multi-site & plant & 204 & 486 & 1, 5, 10, 20, 50 \\
CW  & CWFID~\cite{haug2015cwfid} & carrot field & plant & 39 & 21 & 1, 5, 10, 20 \\
IRF & IRF ranunculus (ours)~\cite{tarif2026irf} & greenhouse, top view & plant & \irfNtune & \irfNeval & 1, 5, 10, 20 \\
\bottomrule
\end{tabular}}
\end{table}

\begin{figure}[!htbp]
\centering
\setlength{\tabcolsep}{3pt}
\begin{tabular}{ccc}
\includegraphics[width=0.3\textwidth]{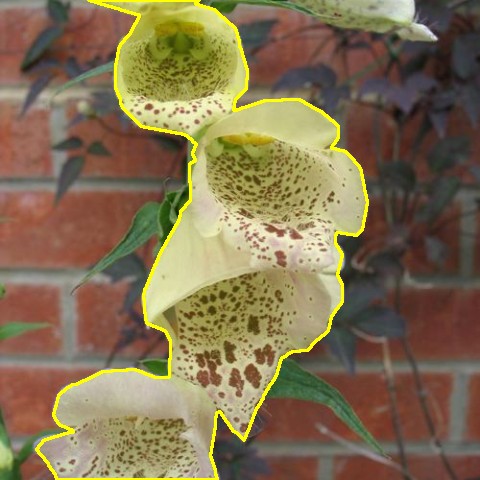} &
\includegraphics[width=0.3\textwidth]{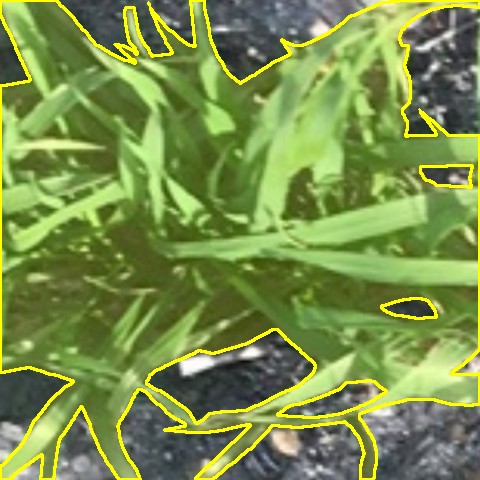} &
\includegraphics[width=0.3\textwidth]{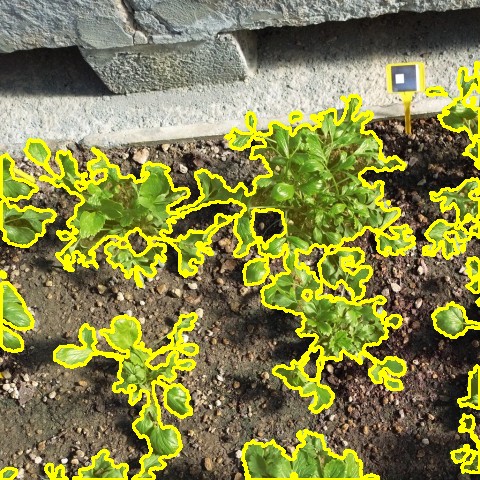} \\
\footnotesize RF (flower photographs) & \footnotesize VA (multi-crop field) & \footnotesize IRF (greenhouse, ours) \\
\end{tabular}

\caption{Example eval images with the outline of the reference flower or plant mask in yellow, for the
datasets whose licences allow reproduction (RF and VA, CC BY 4.0; IRF, ours). For each dataset the image is the one
whose plant fraction is closest to the median of its eval split, shown as a centred square crop.}
\label{fig:examples}
\end{figure}

\paragraph{Public datasets}
Sources and splits are given in \ref{app:data}. The official CWFID lists interleave consecutive frames of the
same field, so very similar neighbouring images fall into both splits. The GrowliFlower images are patches of larger
field images, so the tune images used for selection can be neighbours of the support patches. On GF
\res{Empty.GF.n} of the \res{Empty.GF.total} eval images and on VA \res{Empty.VA.n} of \res{Empty.VA.total} have an
empty reference mask; there a prediction scores 1 or 0.

\paragraph{IRF ranunculus dataset}
Top-view images of ranunculus beds were taken in a greenhouse of the Istituto Regionale per la Floricoltura (IRF),
Sanremo, Italy, on \irfNdates{} capture dates that cover only the early growth stages; later dates, with denser canopies, were
excluded before labelling to limit the annotation effort. The split is by bed block, so that no plant appears in both splits. We labelled
\irfNtiles{} tiles of $1024 \times 1024$ pixels, \irfNtune{} from tune blocks and \irfNeval{} from eval blocks
(\res{IRF.blocks.n} blocks), one tile per image.

Each tile was first given a rule-based
pre-mask from the excess-green (ExG) index~\cite{woebbecke1995exg}, without a neural network, and one annotator then
corrected every pre-mask. The labels were frozen before any model was run on the dataset. \ref{app:data} describes the imaging, the
annotation tool and the quality control.

The corrected masks stay close to the pre-masks (median IoU \irfPremaskIoUmedian, minimum \irfPremaskIoUmin;
\irfNunchanged{} tiles unchanged), so the labels are anchored to the ExG pre-mask. On the \irfNeval{} eval
tiles the pre-mask alone reaches a mean IoU of \irfPremaskIoUevalMean{} with the final labels, higher than any method in
Table~\ref{tab:main}. This value measures how much the labels depend on the pre-mask; it is not a baseline. On IRF the methods are compared with each other on labels of this kind.
We have no measure of inter-annotator agreement.

\subsection{Compared approaches}\label{sec:approaches}

All approaches start from SAM\,3~\cite{carion2025sam3}, which segments the instances of a concept given as a short
text prompt. Full recipes are in \ref{app:data}.

\paragraph{SAM\,3 zero-shot (S3)}
We take either the union of the instance masks whose score is at least $t$ (mode I) or the semantic head
thresholded at $t$ (mode S). Nine generic prompts, four prompt unions and several thresholds give 92 variants. The
\emph{tune variant} is the variant with the highest mean IoU on the labelled tune split; S3 denotes SAM\,3 with
this variant and therefore uses more labels than the support.

\paragraph{Few-shot learner (L)}
SegFormer-B5~\cite{xie2021segformer}, pre-trained on ADE20K~\cite{zhou2017ade20k}, is fine-tuned on the $k$ support
images for 800 steps with batch size 4. Its output is a plant probability map $p$. The number of steps was not tuned; its effect is examined in Section~\ref{sec:res-var}.

\paragraph{Fusion with frozen SAM\,3 (Fuse)}
SAM\,3 is not trained. For a variant $v$ let $s_v$ be its soft map, that is, the sigmoid of the maximum logit over the
selected instances (mode I) or of the semantic head, rescaled so that $t$ maps to 0.5 (mode S). The fused mask is
\begin{equation}
  A = \left[\tfrac{1}{2}\,(p + s_{v^\ast}) > 0.5\right].
\end{equation}
The variant $v^\ast$ is chosen without labels beyond the support: it has the highest mean agreement
$\mathrm{IoU}(p > 0.5,\ s_v > 0.5)$ on the unlabelled non-support images of the tune split.

When the support contains almost no foreground, the learner predicts background everywhere, the agreement is maximal
for a variant that also predicts almost nothing, and the fusion fails. We added a guard: if the foreground
fraction of the support is below 1\%, Fuse returns S3 with the tune variant. The guard is post-hoc, designed after these
failures had been seen on two datasets at $k=1$. It fires in \res{guard.total} draws only (\res{guard.cells}), and
its fallback variant is chosen with tune labels.

\paragraph{SAM\,3 fine-tuning (FT)}
The heads of SAM\,3 (DETR encoder and decoder, mask decoder and scoring module) are fine-tuned on the $k$ support
images; the vision backbone and the text encoder stay frozen. The text prompt is the one with the best mode-I
IoU on the support. Training uses 300 steps of AdamW~\cite{loshchilov2019adamw} with one image per step and the sum of
binary cross-entropy and Dice loss~\cite{milletari2016vnet}. The learning rate is chosen from five values between
$10^{-6}$ and $10^{-4}$, later extended to $10^{-3}$, and the output from mode I or S, both at threshold 0.5
(Section~\ref{sec:protocol}).

\paragraph{FT with learner (FT+L)}
As a secondary arm, the fine-tuned SAM\,3 is fused with the learner in the same way:
$[\tfrac{1}{2}(p + s_{\mathrm{FT}}) > 0.5]$.

\paragraph{Full-data reference (UB)}
SegFormer-B5 trained on the whole tune split, with the number of steps chosen from 800 to 8000 on an internal 80/20
split and three final seeds. It shows what the learner reaches with all labels and is not an upper bound for methods
built on SAM\,3.

\paragraph{Secondary baselines}
Three ways of adapting a frozen SAM\,3 (prompt choice on the support, visual exemplars, prompt tuning), two other
learners (U-Net, DeepLabv3+) and a SAM\,2 refinement of the fused mask were run on the public datasets
(Supplementary material).

\subsection{Few-shot protocol}\label{sec:protocol}

For each dataset, support size $k$ and seed $s \in \{0, \dots, 4\}$, the $k$ support images are drawn from the tune
split. A pair $(k, s)$ is called a \emph{draw}; all approaches use the same draws. CWFID and IRF have small tune
splits, so $k \le 20$ there. On the eval split, each image gets the mean of its IoU over the five draws, and methods are
compared on these per-image values.

The FT learning rate and output mode are selected on the tune split: each configuration is trained on the support
of seeds 0--2 and scored on up to 100 labelled non-support tune images, and the one with the highest mean IoU is kept. FT
therefore uses more labels than the $k$ support images. In the \emph{single} version, one configuration per dataset is selected from
$k \in \{5, 10\}$ and used at every $k$; in the \emph{per-k} version, the selection is repeated at every $k$. The
per-k version is the primary FT baseline. It was added after a post-hoc check showed that one learning rate for all
$k$ disadvantages FT at $k=1$. The grid was extended with $3\times10^{-4}$ and $10^{-3}$ on the four datasets where the first grid
gave a pick at its largest value. This extension was added after the results with the first grid were known and
specified before any result with the new learning rates existed. The main comparison, with the per-k version, uses the
extended grid; what the extension changed is reported in Section~\ref{sec:res-var} and \ref{app:stats}. The single version and
the exploratory comparison with the $k$ labels only (Section~\ref{sec:prereg}) use the first grid.

\subsection{Analysis plan and statistical analysis}\label{sec:prereg}

The analyses were specified in a written plan, in the spirit of pre-registration~\cite{nosek2018preregistration},
which was kept by the authors and not registered with an external service. The plan was started while the fusion
method was being developed. Fusion and fine-tuning were first compared on the public datasets before the
robustness rule, the decision rule and the explanatory analyses were added to it; this first comparison is therefore
exploratory. Each later analysis, with its outcome measure and criterion, was written into the plan before its
own numbers existed. Table~S1 of the Supplementary material lists the order and what had been seen by then. IRF,
prepared after the method was fixed, is the only test on data that played no part in its development. Analyses
designed after seeing results are labelled post-hoc.

\paragraph{Paired comparisons}
For two methods on one dataset and $k$, the difference of the mean per-image IoU is tested with a paired bootstrap
over eval images (10{,}000 resamples, 95\% percentile interval~\cite{efron1993bootstrap}). A difference is called
significant when the interval excludes zero.

\paragraph{FT run-to-run variability}
Two GPU runs of FT with the same draws and learning rate can differ by about as much as the differences we want to
measure. FT was therefore run three times with identical settings, for both versions of the selection. A Fuse-versus-FT difference
is called \emph{robust} only if it is significant with the same sign in all three runs (labels $+$ and $-$). It is
labelled \emph{ns} if it is not significant in any run, whatever the signs, and \emph{var} otherwise.

\paragraph{Cross-validation decision rule}
For $k \ge 5$ the rule runs five-fold cross-validation inside the support. It chooses FT if its cross-validated IoU is
higher than that of Fuse, and Fuse otherwise. It has no free parameter, but the FT learning rate is the single tune selection of the dataset. The
pre-specified criterion, on the pooled draws of the five public datasets (paired bootstrap over draws), is that the rule is
non-inferior to always choosing FT and to always choosing Fuse, with a margin of 0.005 IoU, and better than at least one of
them. The IRF draws enter only a secondary pooled analysis. A four-way version that also considers S3 and FT+L was added
post-hoc.

\paragraph{When and why fusion helps}
Three explanatory analyses use eval labels for analysis only. The \emph{variant-choice analysis} asks whether the
label-free agreement ranks SAM\,3 variants like their true IoU. The \emph{fusion-gain analysis} models the gain of
fusion over its better component from the quality gap between learner and SAM\,3 and the overlap of their errors.
The \emph{error analysis} separates errors that both components make from disagreements that the fusion resolves
wrongly. Each has a pre-specified criterion (\ref{app:stats}). The first two were formulated after the
empty-support and VegAnn failures had been seen, so results without those draws are reported next to the planned
ones.

\paragraph{Later checks}
A post-hoc stress test compares Fuse with FT at the configuration that is best \emph{on the eval split}, which is
biased in favour of FT. An exploratory comparison, added after the main results had been seen, uses only the $k$ labels of the target dataset. For
each target dataset and $k$, FT takes the learning rate and output mode with the highest tune score averaged over the other datasets that have this $k$, and Fuse runs
without the guard. Each cell has one FT run and gets the sign of its 95\% interval (better, worse or
not significant), not a robustness label. Cost is wall-clock time on one NVIDIA RTX A5000 (\ref{app:stats}).

\subsection{Implementation}\label{sec:implementation}
All experiments ran on NVIDIA RTX A5000 GPUs with PyTorch and the Hugging Face \texttt{transformers} implementations
of SAM\,3 and SegFormer.

\section{Results}\label{sec:results}

\subsection{Fusion versus fine-tuning}\label{sec:res-main}

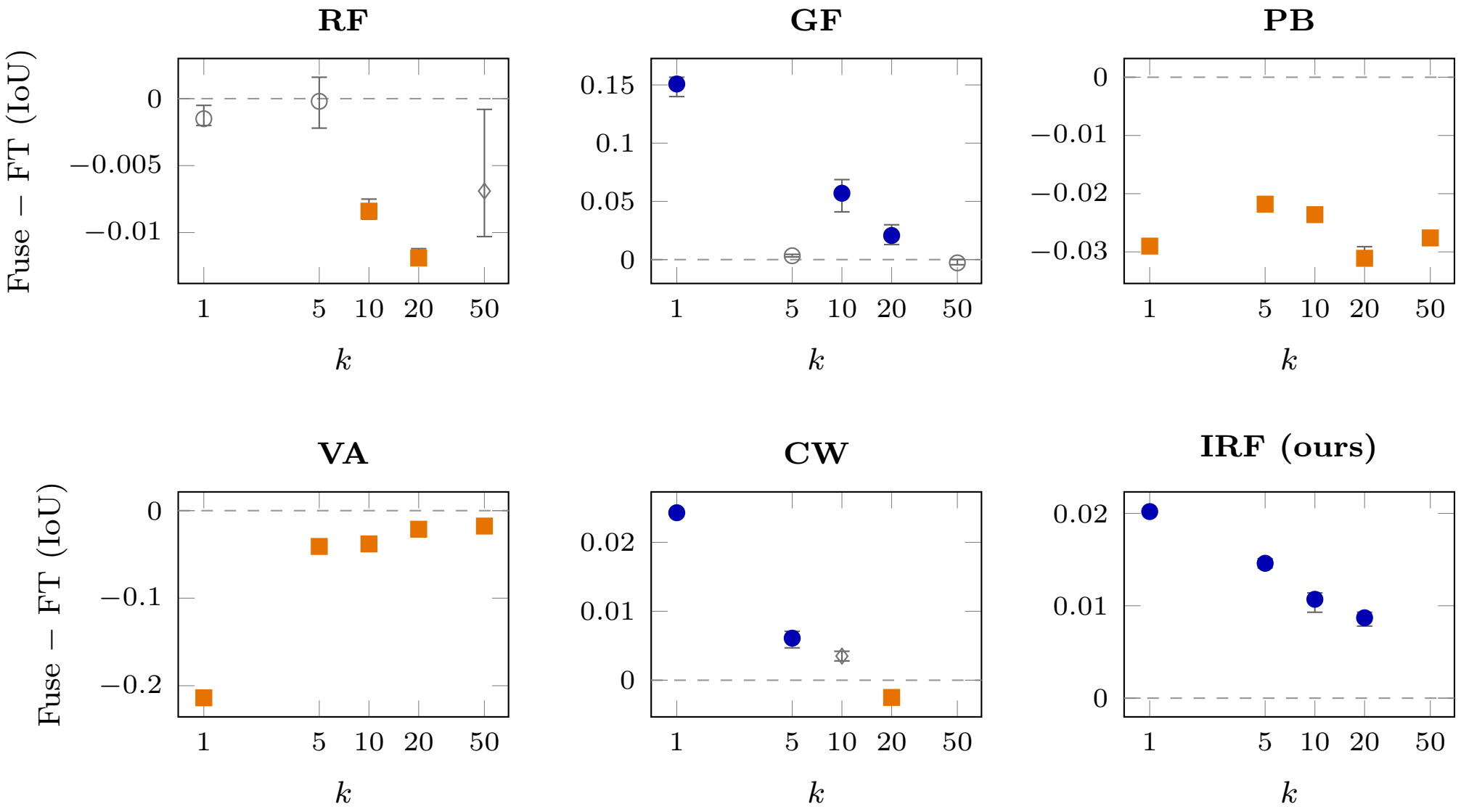
\begin{figure}[!htbp]
\centering
\pgfplotsset{discard if not/.style 2 args={x filter/.append code={\edef\tempa{\thisrow{#1}}\edef\tempb{#2}%
  \ifx\tempa\tempb\else\def\pgfmathresult{inf}\fi}}}
\begin{tikzpicture}
\begin{groupplot}[group style={group size=3 by 2, horizontal sep=13mm, vertical sep=19mm},
  width=0.335\textwidth, height=0.265\textwidth, xmode=log, xmin=0.7, xmax=70, xtick={1,5,10,20,50},
  xticklabels={1,5,10,20,50}, xlabel={$k$}, tick label style={font=\fontsize{7}{8}\selectfont}, label style={font=\fontsize{8}{9}\selectfont},
  title style={font=\fontsize{8}{9}\selectfont\bfseries, yshift=-1mm}, scaled y ticks=false,
  yticklabel style={/pgf/number format/fixed, /pgf/number format/precision=3},
  extra y ticks={0}, extra y tick style={grid=major, grid style={black!40, dashed}, tick label style={opacity=0}}]
\nextgroupplot[title={RF}, ylabel={Fuse $-$ FT (IoU)}]
\addplot+[only marks, scatter, scatter src=explicit symbolic, mark size=2pt,
  scatter/classes={fuse={mark=*, blue!70!black}, ft={mark=square*, orange!90!black},
                   ns={mark=o, black!55}, var={mark=diamond, black!55}},
  error bars/.cd, y dir=both, y explicit, error bar style={black!60}]
  table[x=k, y=d, y error plus=ep, y error minus=em, meta=label, discard if not={ds}{RF}] {tables/fig_diff.dat};
\addplot[draw=none, forget plot] coordinates {(1,0)};
\nextgroupplot[title={GF}]
\addplot+[only marks, scatter, scatter src=explicit symbolic, mark size=2pt,
  scatter/classes={fuse={mark=*, blue!70!black}, ft={mark=square*, orange!90!black},
                   ns={mark=o, black!55}, var={mark=diamond, black!55}},
  error bars/.cd, y dir=both, y explicit, error bar style={black!60}]
  table[x=k, y=d, y error plus=ep, y error minus=em, meta=label, discard if not={ds}{GF}] {tables/fig_diff.dat};
\addplot[draw=none, forget plot] coordinates {(1,0)};
\nextgroupplot[title={PB}]
\addplot+[only marks, scatter, scatter src=explicit symbolic, mark size=2pt,
  scatter/classes={fuse={mark=*, blue!70!black}, ft={mark=square*, orange!90!black},
                   ns={mark=o, black!55}, var={mark=diamond, black!55}},
  error bars/.cd, y dir=both, y explicit, error bar style={black!60}]
  table[x=k, y=d, y error plus=ep, y error minus=em, meta=label, discard if not={ds}{PB}] {tables/fig_diff.dat};
\addplot[draw=none, forget plot] coordinates {(1,0)};
\nextgroupplot[title={VA}, ylabel={Fuse $-$ FT (IoU)}]
\addplot+[only marks, scatter, scatter src=explicit symbolic, mark size=2pt,
  scatter/classes={fuse={mark=*, blue!70!black}, ft={mark=square*, orange!90!black},
                   ns={mark=o, black!55}, var={mark=diamond, black!55}},
  error bars/.cd, y dir=both, y explicit, error bar style={black!60}]
  table[x=k, y=d, y error plus=ep, y error minus=em, meta=label, discard if not={ds}{VA}] {tables/fig_diff.dat};
\addplot[draw=none, forget plot] coordinates {(1,0)};
\nextgroupplot[title={CW}]
\addplot+[only marks, scatter, scatter src=explicit symbolic, mark size=2pt,
  scatter/classes={fuse={mark=*, blue!70!black}, ft={mark=square*, orange!90!black},
                   ns={mark=o, black!55}, var={mark=diamond, black!55}},
  error bars/.cd, y dir=both, y explicit, error bar style={black!60}]
  table[x=k, y=d, y error plus=ep, y error minus=em, meta=label, discard if not={ds}{CW}] {tables/fig_diff.dat};
\addplot[draw=none, forget plot] coordinates {(1,0)};
\nextgroupplot[title={IRF (ours)}]
\addplot+[only marks, scatter, scatter src=explicit symbolic, mark size=2pt,
  scatter/classes={fuse={mark=*, blue!70!black}, ft={mark=square*, orange!90!black},
                   ns={mark=o, black!55}, var={mark=diamond, black!55}},
  error bars/.cd, y dir=both, y explicit, error bar style={black!60}]
  table[x=k, y=d, y error plus=ep, y error minus=em, meta=label, discard if not={ds}{IRF}] {tables/fig_diff.dat};
\addplot[draw=none, forget plot] coordinates {(1,0)};
\end{groupplot}
\end{tikzpicture}
\caption{Difference in eval IoU between fusion and fine-tuning (per-$k$ learning rate) for each dataset and
support size: mean over the three FT runs, with bars spanning the three runs. Filled circles: fusion robustly
better; filled squares: fine-tuning robustly better; open circles: no significant difference in any run; diamonds:
significant in some runs only, or with opposite signs. The dashed line marks no difference; note the different vertical
scales.}
\label{fig:diff}
\end{figure}

Table~\ref{tab:main} compares the two routes on every dataset and support size, with 800 training steps for the small
network and five draws. On the five public datasets, \res{R3.pub.robust} of the \res{R3.pub.n} dataset$\times k$ cells
give a robust difference. Fusion wins \res{R3.pub.fuse} of them (\res{R3.pub.fusecells}), fine-tuning wins
\res{R3.pub.ft}, \res{R3.pub.ns} cells show no significant difference in any run, and in \res{R3.pub.var} cells the
result depends on the FT run. No approach is better everywhere: the outcome depends mainly on the dataset, and less on
$k$ (Fig.~\ref{fig:diff}).

\begin{table}[!htbp]
\centering
\caption{Mean IoU on the eval split (per-image IoU averaged over the five draws, then over images).
S3: zero-shot SAM\,3 with the tune-selected prompt and threshold; L: few-shot SegFormer alone; Fuse: average
of L and S3 at the label-free chosen variant (with the empty-support guard); FT: SAM\,3 heads fine-tuned with the
learning rate selected on tune for each $k$ (mean of three runs); Fuse$-$FT: mean difference over the three FT
runs, with the range over runs in brackets; R: robustness label (Section~\ref{sec:prereg}): $+$ Fuse better and
$-$ FT better, with the 95\% interval excluding zero in all three runs; ns: not significant in any run (whatever the signs); var: significant in some runs
only, or with opposite signs. FT+L: fine-tuned SAM\,3 averaged with L (single tune-selected learning rate,
one run). S3 uses the variant selected with all tune labels, so it is not a few-shot baseline. The value after the
dataset name is the full-tune-split SegFormer reference (UB), which is not an upper
bound for SAM\,3-based methods. Bold: the robust winner of Fuse versus FT.}
\label{tab:main}
\resizebox{\textwidth}{!}{\begin{tabular}{llrrrrrcr}
\toprule
Dataset & $k$ & S3 & L & Fuse & FT & Fuse$-$FT [range over runs] & R & FT+L \\
\midrule
RF (0.909) & 1 & 0.870 & 0.799 & 0.873 & 0.874 & $-$0.001 {\scriptsize[$-$0.002, $-$0.000]} & ns & 0.818 \\
 & 5 & 0.870 & 0.861 & 0.887 & 0.887 & $-$0.000 {\scriptsize[$-$0.002, +0.002]} & ns & 0.892 \\
 & 10 & 0.870 & 0.871 & 0.891 & \textbf{0.899} & $-$0.008 {\scriptsize[$-$0.009, $-$0.007]} & $-$ & 0.902 \\
 & 20 & 0.870 & 0.879 & 0.893 & \textbf{0.905} & $-$0.012 {\scriptsize[$-$0.012, $-$0.011]} & $-$ & 0.907 \\
 & 50 & 0.870 & 0.890 & 0.899 & 0.906 & $-$0.007 {\scriptsize[$-$0.010, $-$0.001]} & var & 0.909 \\
\midrule
GF (0.855) & 1 & 0.821 & 0.536 & \textbf{0.826} & 0.676 & +0.151 {\scriptsize[+0.140, +0.157]} & $+$ & 0.556 \\
 & 5 & 0.821 & 0.829 & 0.842 & 0.839 & +0.003 {\scriptsize[+0.002, +0.005]} & ns & 0.846 \\
 & 10 & 0.821 & 0.836 & \textbf{0.849} & 0.792 & +0.057 {\scriptsize[+0.041, +0.069]} & $+$ & 0.816 \\
 & 20 & 0.821 & 0.842 & \textbf{0.853} & 0.832 & +0.021 {\scriptsize[+0.013, +0.030]} & $+$ & 0.835 \\
 & 50 & 0.821 & 0.843 & 0.851 & 0.854 & $-$0.003 {\scriptsize[$-$0.004, +0.000]} & ns & 0.854 \\
\midrule
PB (0.873) & 1 & 0.845 & 0.572 & 0.835 & \textbf{0.864} & $-$0.029 {\scriptsize[$-$0.029, $-$0.029]} & $-$ & 0.724 \\
 & 5 & 0.845 & 0.825 & 0.859 & \textbf{0.881} & $-$0.022 {\scriptsize[$-$0.023, $-$0.021]} & $-$ & 0.874 \\
 & 10 & 0.845 & 0.828 & 0.859 & \textbf{0.883} & $-$0.024 {\scriptsize[$-$0.024, $-$0.023]} & $-$ & 0.873 \\
 & 20 & 0.845 & 0.828 & 0.853 & \textbf{0.885} & $-$0.031 {\scriptsize[$-$0.032, $-$0.029]} & $-$ & 0.873 \\
 & 50 & 0.845 & 0.831 & 0.862 & \textbf{0.889} & $-$0.028 {\scriptsize[$-$0.028, $-$0.027]} & $-$ & 0.877 \\
\midrule
VA (0.845) & 1 & 0.821 & 0.524 & 0.586 & \textbf{0.800} & $-$0.214 {\scriptsize[$-$0.214, $-$0.213]} & $-$ & 0.698 \\
 & 5 & 0.821 & 0.784 & 0.814 & \textbf{0.854} & $-$0.041 {\scriptsize[$-$0.041, $-$0.040]} & $-$ & 0.849 \\
 & 10 & 0.821 & 0.796 & 0.809 & \textbf{0.847} & $-$0.038 {\scriptsize[$-$0.039, $-$0.037]} & $-$ & 0.842 \\
 & 20 & 0.821 & 0.812 & 0.834 & \textbf{0.855} & $-$0.021 {\scriptsize[$-$0.022, $-$0.020]} & $-$ & 0.852 \\
 & 50 & 0.821 & 0.832 & 0.843 & \textbf{0.861} & $-$0.018 {\scriptsize[$-$0.018, $-$0.017]} & $-$ & 0.866 \\
\midrule
CW (0.893) & 1 & 0.843 & 0.879 & \textbf{0.890} & 0.866 & +0.024 {\scriptsize[+0.024, +0.025]} & $+$ & 0.892 \\
 & 5 & 0.843 & 0.882 & \textbf{0.892} & 0.886 & +0.006 {\scriptsize[+0.005, +0.007]} & $+$ & 0.899 \\
 & 10 & 0.843 & 0.882 & 0.892 & 0.889 & +0.004 {\scriptsize[+0.003, +0.004]} & var & 0.899 \\
 & 20 & 0.843 & 0.882 & 0.892 & \textbf{0.894} & $-$0.003 {\scriptsize[$-$0.003, $-$0.002]} & $-$ & 0.900 \\
\midrule
IRF (0.917) & 1 & 0.877 & 0.887 & \textbf{0.897} & 0.877 & +0.020 {\scriptsize[+0.020, +0.020]} & $+$ & 0.893 \\
 & 5 & 0.877 & 0.902 & \textbf{0.905} & 0.890 & +0.015 {\scriptsize[+0.014, +0.015]} & $+$ & 0.908 \\
 & 10 & 0.877 & 0.904 & \textbf{0.905} & 0.894 & +0.011 {\scriptsize[+0.009, +0.011]} & $+$ & 0.909 \\
 & 20 & 0.877 & 0.905 & \textbf{0.905} & 0.896 & +0.009 {\scriptsize[+0.008, +0.009]} & $+$ & 0.911 \\
\bottomrule
\end{tabular}
}
\end{table}

On VegAnn and PhenoBench, fine-tuning SAM\,3 is better at every $k$. On VegAnn the gap is largest at $k=1$, where the
learner alone reaches only \res{VA.1.L} and pulls the fused prediction (\res{VA.1.ours}) below zero-shot SAM\,3
(\res{VA.1.s3}); it narrows to \res{VA.50.d} at $k=50$. On PhenoBench the difference lies between \res{PB.20.d} and
\res{PB.5.d}. On the Oxford flowers (RF), FT is better at $k=10$ and $k=20$, the runs disagree at $k=50$, and the
differences at $k=1$ and $k=5$ are not significant.

On CWFID and GrowliFlower fusion is better where fine-tuning is weak. On CWFID fusion leads at $k=1$ and $k=5$
(\res{CW.1.d} and \res{CW.5.d}), the runs disagree at $k=10$, and FT is ahead by a small margin at $k=20$
(\res{CW.20.d}). This margin depends on the training length of the small network: in the sensitivity analysis added
later, with the step count selected on tune images, fusion is ahead at $k=20$ by \res{ST3.CW.20.abs} (three draws, \res{CW.neval}
evaluation images; Section~\ref{sec:res-var}).

On GrowliFlower the $k=1$ advantage (\res{GF.1.d}) relies on the post-hoc empty-support guard, which replaced the
fusion by zero-shot SAM\,3 in \res{GF.1.guard} of the \res{GF.1.seeds} draws. In post-hoc sensitivity analyses,
fine-tuning is ahead in this cell without the guard (\res{S.ng.GF.1.d}), and fusion stays ahead if fine-tuning gets the
same fallback (\res{S.sg.GF.1.d}). Part of the advantage at $k=10$ (\res{GF.10.d}) comes from the \res{Empty.GF.n} eval
images with an empty reference: without them (post-hoc) it is \res{S.ne.GF.10.d}. At $k=20$ it is about the
same without them (\res{S.ne.GF.20.d}) as with them (\res{GF.20.d}). In both cells it is no longer robust without these images.

In the post-hoc stress test in which the FT configuration is chosen on the eval split itself (biased towards FT;
Supplementary material), \res{Oracle.kept.n} of the \res{Oracle.wins.n} robust fusion wins on RF, GF, VegAnn and CWFID
stay significant (\res{Oracle.kept.list}). The advantage at \res{Oracle.lost.list} therefore depends on the choice of
the FT learning rate. On GrowliFlower at $k=10$ the learning rate selected on tune also gave a weaker FT (\res{GF.10.ft}) than the single
one (\res{GF.10.ft1}).

On our own IRF dataset, fusion is robustly better at all \res{R3.irf.n} support sizes, from \res{IRF.1.d} at $k=1$ to
\res{IRF.20.d} at $k=20$. Over all six datasets, with 800 steps and five draws, \res{R3.all.robust} of \res{R3.all.n} cells are
robust, \res{R3.all.fuse} of them for fusion and \res{R3.all.ft} for fine-tuning (\res{S.ng.fuse} and \res{S.ng.ft} without the
post-hoc guard). Two points limit the IRF result. From $k=5$ on, the learner alone is already close to the fusion (\res{IRF.20.L} versus \res{IRF.20.ours} at
$k=20$), so the gain from adding SAM\,3 is small there; in a post-hoc comparison, the learner alone is also robustly
better than fine-tuning at every support size. And fusing the learner with the fine-tuned SAM\,3 (FT+L) is higher still
from $k=5$ on (\res{IRF.20.ftl} at $k=20$); this secondary baseline was run with a single learning rate and one run, so
it has no robustness label.

A post-hoc comparison measures the gain of the complete fusion procedure, including the empty-support guard, over the small
network alone (Supplementary material). Fusion is better in \res{FL.better} of \res{FL.n} cells, not significantly different in
\res{FL.ns} (\res{FL.nscells}), and worse in none. In \res{FL.winsL} of the \res{FL.wins} cells where fusion robustly beats
fine-tuning, the small network alone does so as well (\res{FL.winsLcells}), so these wins do not depend on
SAM\,3, although adding it still gives a significant gain in three of them (\res{FL.winsLgain}).

In the exploratory comparison with only the $k$ labels of the target dataset (one FT run per cell; Section~\ref{sec:prereg}, Supplementary material),
FT is better in \res{KL.strict.ft} of \res{KL.n} cells, fusion in \res{KL.strict.fuse}, and \res{KL.strict.ns} are not significant, against
\res{KL.main.ft}, \res{KL.main.fuse} and \res{KL.main.ns} for the first FT run of the main comparison. FT stays ahead at every $k$ on PhenoBench and
VegAnn and fusion at every $k$ on IRF, and no CWFID cell favours FT. \res{KL.tofuse} move from ns to fusion, \res{KL.tons} from FT to ns, and
\res{KL.toft} from fusion to FT because the guard is absent. The transferred settings significantly lower the IoU of FT in \res{KL.dft.lower} cells and
raise it in \res{KL.dft.higher} (mean change \res{KL.dft.mean}, largest \res{KL.dft.worst} at \res{KL.dft.worstcell}). Over the \res{KL.k5.n} cells with
$k\geq5$, the simple mean over cells of Fuse$-$FT is \res{KL.k5.mean}; FT is better in \res{KL.k5.ft} and fusion in \res{KL.k5.fuse}, and the largest
deficit is \res{KL.k5.lossfuse} for fusion and \res{KL.k5.lossft} for FT. At $k=1$ this mean is \res{KL.k1.mean}, and the fusion loses most on VegAnn
(\res{KL.VA.1.d}), as in the main comparison, and, without the guard, on PhenoBench (\res{KL.PB.1.d}). For $k\geq5$ the best two settings differ by at
most \res{KL.gap.k5} in mean tune score, so the choice is sensitive.

Among the secondary baselines (Supplementary material), a plain U-Net alone was above both routes on CWFID only
(\res{S.unetalone.CW.min}--\res{S.unetalone.CW.max}). Prompt tuning was the strongest of the frozen-model alternatives
and better than fusion in \res{S.PT.worse} of \res{S.PT.n} cells, mostly on VegAnn and PhenoBench. Refining the fused mask with SAM\,2 did
not help consistently.

\begin{figure}[!htbp]
\centering
\def\figmasksftdev{0.002}
\setlength{\tabcolsep}{0.8pt}
\begin{tabular}{cccccc}
 & \fontsize{8}{9}\selectfont\bfseries Image & \fontsize{8}{9}\selectfont\bfseries SAM\,3 & \fontsize{8}{9}\selectfont\bfseries Learner & \fontsize{8}{9}\selectfont\bfseries Fuse & \fontsize{8}{9}\selectfont\bfseries FT \\[0.5mm]
\raisebox{0.085\textwidth}{\rotatebox{90}{\fontsize{7.5}{9}\selectfont\bfseries RF, $k=5$}} & \includegraphics[width=0.18\textwidth]{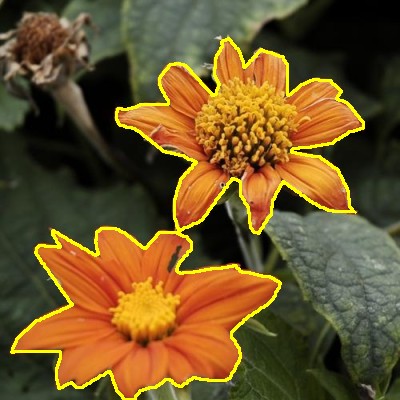} & \includegraphics[width=0.18\textwidth]{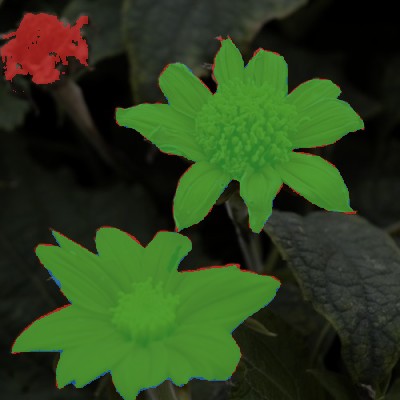} & \includegraphics[width=0.18\textwidth]{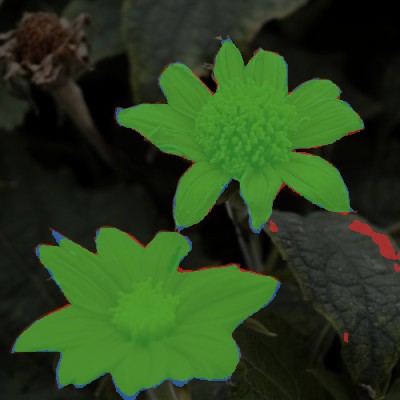} & \includegraphics[width=0.18\textwidth]{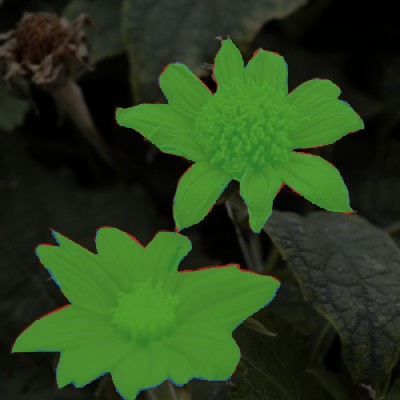} & \includegraphics[width=0.18\textwidth]{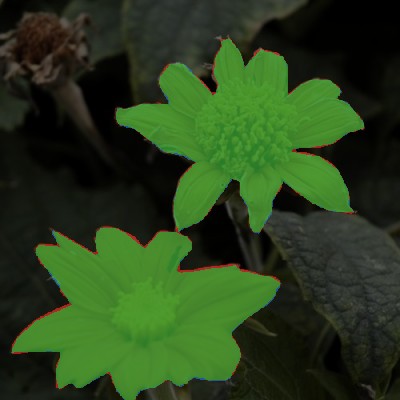} \\[-0.6mm]
 & \fontsize{7}{8}\selectfont reference & \fontsize{7}{8}\selectfont IoU 0.902 & \fontsize{7}{8}\selectfont IoU 0.945 & \fontsize{7}{8}\selectfont IoU 0.972 & \fontsize{7}{8}\selectfont IoU 0.973 \\[1.2mm]
\raisebox{0.085\textwidth}{\rotatebox{90}{\fontsize{7.5}{9}\selectfont\bfseries VA, $k=1$}} & \includegraphics[width=0.18\textwidth]{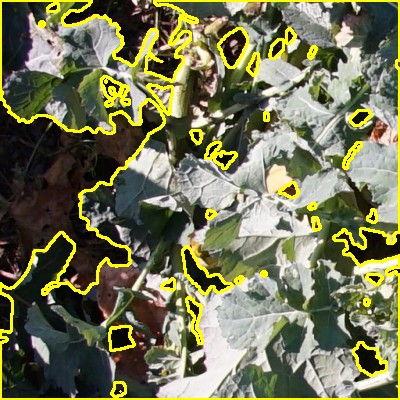} & \includegraphics[width=0.18\textwidth]{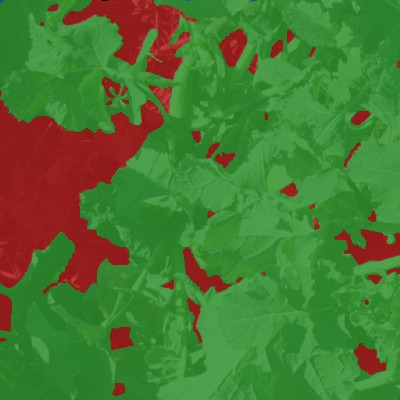} & \includegraphics[width=0.18\textwidth]{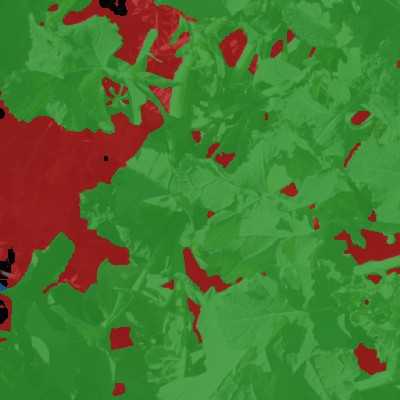} & \includegraphics[width=0.18\textwidth]{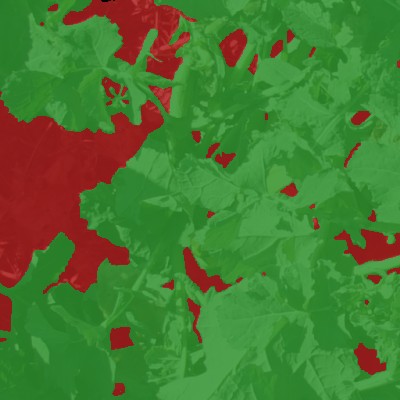} & \includegraphics[width=0.18\textwidth]{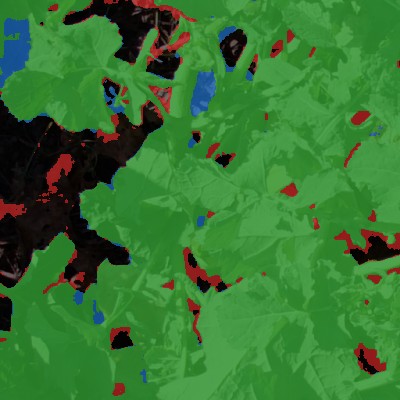} \\[-0.6mm]
 & \fontsize{7}{8}\selectfont reference & \fontsize{7}{8}\selectfont IoU 0.823 & \fontsize{7}{8}\selectfont IoU 0.827 & \fontsize{7}{8}\selectfont IoU 0.823 & \fontsize{7}{8}\selectfont IoU 0.927 \\[1.2mm]
\raisebox{0.085\textwidth}{\rotatebox{90}{\fontsize{7.5}{9}\selectfont\bfseries VA, $k=5$}} & \includegraphics[width=0.18\textwidth]{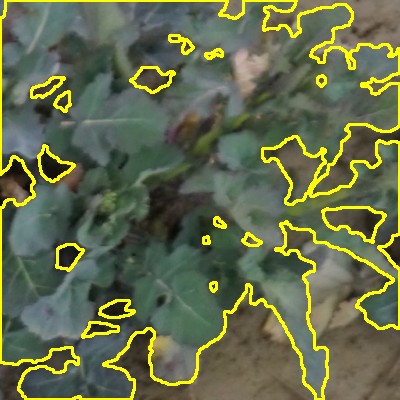} & \includegraphics[width=0.18\textwidth]{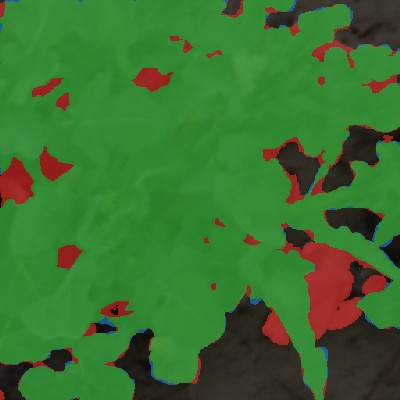} & \includegraphics[width=0.18\textwidth]{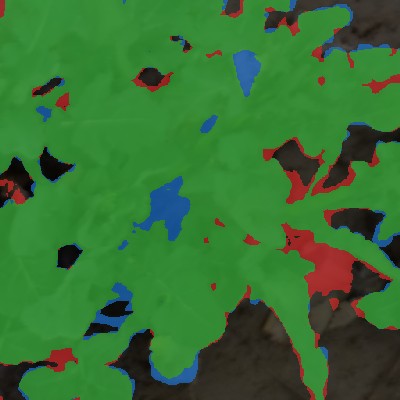} & \includegraphics[width=0.18\textwidth]{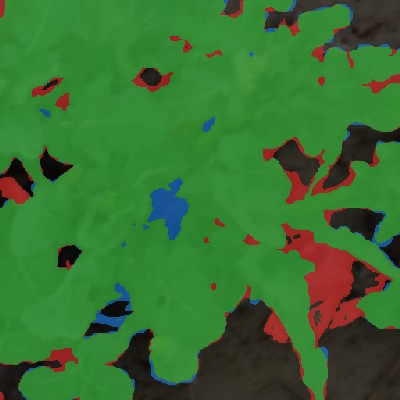} & \includegraphics[width=0.18\textwidth]{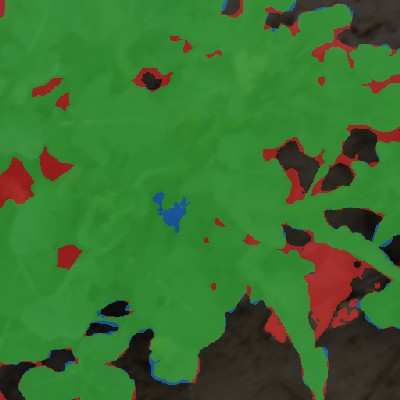} \\[-0.6mm]
 & \fontsize{7}{8}\selectfont reference & \fontsize{7}{8}\selectfont IoU 0.905 & \fontsize{7}{8}\selectfont IoU 0.896 & \fontsize{7}{8}\selectfont IoU 0.899 & \fontsize{7}{8}\selectfont IoU 0.905 \\[1.2mm]
\raisebox{0.085\textwidth}{\rotatebox{90}{\fontsize{7.5}{9}\selectfont\bfseries IRF, $k=5$}} & \includegraphics[width=0.18\textwidth]{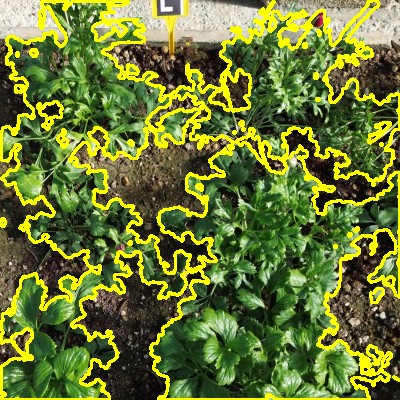} & \includegraphics[width=0.18\textwidth]{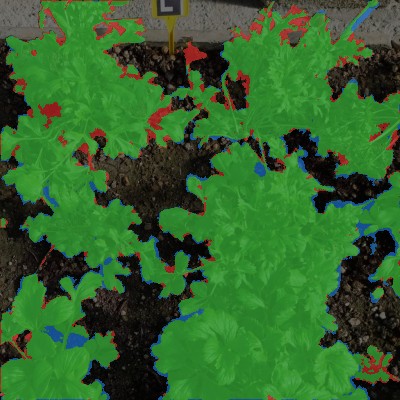} & \includegraphics[width=0.18\textwidth]{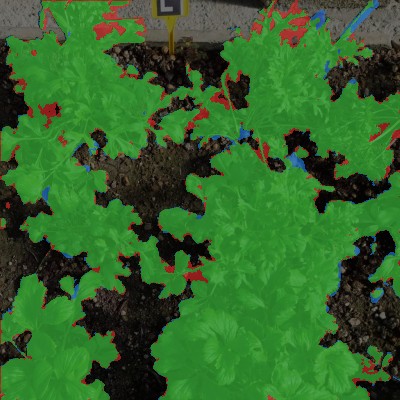} & \includegraphics[width=0.18\textwidth]{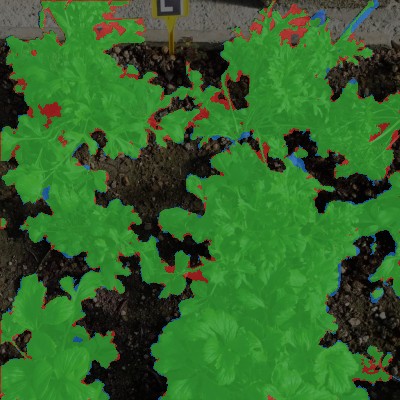} & \includegraphics[width=0.18\textwidth]{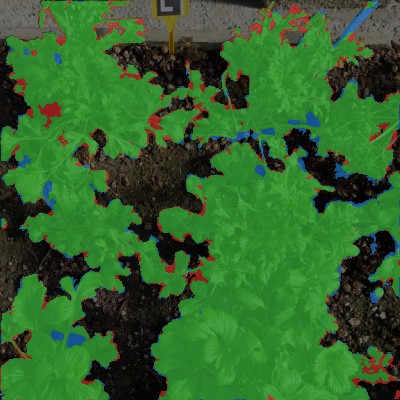} \\[-0.6mm]
 & \fontsize{7}{8}\selectfont reference & \fontsize{7}{8}\selectfont IoU 0.892 & \fontsize{7}{8}\selectfont IoU 0.917 & \fontsize{7}{8}\selectfont IoU 0.919 & \fontsize{7}{8}\selectfont IoU 0.906 \\[1.2mm]
\end{tabular}

\caption{Masks on one eval image per cell (seed 0). The image of each row is the one whose difference
IoU(Fuse) $-$ IoU(FT) is closest to the median difference of that cell, so it is a typical case and not a best or
worst case. Image: reference outline in yellow. Other panels: green, plant in both the mask and the reference; red,
predicted plant that is not in the reference; blue, reference plant that the mask misses. SAM\,3: the frozen model
with the agreement-selected prompt and threshold (the SAM\,3 component of the fusion); Learner: the few-shot
SegFormer. The IoU is computed on the full image; the panels show a centred square crop. The FT masks come from a
re-run of the same training, because repeated runs are not identical (Section~\ref{sec:res-var}); on these four
images its IoU differs from the logged run by at most \figmasksftdev. Only RF, VegAnn and IRF are shown because their
licences allow the images to be reproduced.}
\label{fig:masks}
\end{figure}

Figure~\ref{fig:masks} shows typical masks. On VegAnn at $k=1$, SAM\,3, the learner and the fusion all mark a large
background region as plant, while fine-tuning does not. On RF at $k=5$ the fusion removes the separate errors of its two parts. In the
other rows the two routes differ mainly along leaf edges.

\subsection{Run-to-run variability and training length}\label{sec:res-var}

\emph{Repeated fine-tuning.} Repeating the fine-tuning with identical settings changes its eval IoU enough to matter for
this comparison. With the single learning rate of the original protocol, \res{R2.pub.robust} of the \res{R2.pub.n}
public cells were robust and \res{R2.pub.var} were within FT variability (\res{R2.pub.varcells}; Table~S2 of the
Supplementary material); in two of them (RF $k=5$ and $k=50$) the sign changed between runs. Selecting the learning rate
for each $k$ changed the label of two cells: RF $k=1$ went from a fusion win to no significant difference, and RF $k=5$ from within FT
variability to no significant difference. The latter is also the only label that changed when the learning-rate grid was extended
(\ref{app:stats}).

\emph{Draws.} The intervals above resample eval images for the five draws at hand. In a post-hoc analysis with the draws
as a second sampling level (and bed blocks instead of images on IRF), \res{HB.robust} cells stay robust,
\res{HB.ft} for fine-tuning and \res{HB.fuse} for fusion; \res{HB.lost.list} lose their label, and all IRF cells stay robust for fusion. A post-hoc look at single
draws showed that the robust winner was not ahead in every draw in \res{DL.mixed.n} robust cell (\res{DL.mixed.list}).

\emph{Training steps of the small network.} In a sensitivity analysis added after the main results, the small network was
also trained for 1600 and 3200 steps. With 1600 steps ($k\geq5$, \res{ST5.n} cells, five draws) the label of the
Fuse-versus-FT comparison was unchanged in \res{ST5.same} cells; on CWFID it changed from var to $+$ at $k=10$ and from
$-$ to ns at $k=20$. We then selected 800, 1600 or 3200 steps per dataset and $k$ on the tune images, as was done for the
learning rate and output mode of fine-tuning (three draws). The small network then also uses labelled tune images. The largest step count was selected in \res{ST3.edge} of
\res{ST3.n} cells. Compared with 800 steps on the same draws,
\res{ST3.same} of \res{ST3.n} labels were unchanged and \res{ST3.changed} moved towards fusion: RF at $k=50$ ($-$ to var)
and CWFID at $k=5$ and $k=10$ (to $+$) and $k=20$ ($-$ to $+$). Fine-tuning was ahead in \res{ST3.sel.ft} cells instead
of \res{ST3.800.ft}, and fusion in \res{ST3.sel.fuse} instead of \res{ST3.800.fuse}. The small network alone remained behind
fine-tuning in the same \res{ST3.Lbehind} cells. Longer training did not help everywhere: on VegAnn at $k=5$ and $k=10$, both
the small network and the fusion were worse at 3200 than at 800 steps. The mean gain of fusion over the small network fell from
\res{ST3.gain.800} at 800 to \res{ST3.gain.3200} at 3200 steps, and on PhenoBench from
\res{ST3.gainPB.800.min}--\res{ST3.gainPB.800.max} to \res{ST3.gainPB.3200.min}--\res{ST3.gainPB.3200.max}. At $k=1$, tested
with 1600 steps only (five draws), the label changed on RF alone, from ns to $-$; the results vary strongly between
support draws (Supplementary material).

\emph{Transfer to the small network.} We also tested, on PhenoBench only ($k=5$ and $k=10$, three draws), whether the fine-tuned SAM\,3 can teach the small network
with pseudo-labels. The pre-set criterion was \res{TS.met}: it required a gain of at least \res{TS.margin} over the best network trained on the labels alone, and the gain was \res{TS.stuFT-L1600}
over 1600 steps and \res{TS.stuFT-L800} over 800 steps (Supplementary material).

\subsection{Choosing between the two routes from the support images}\label{sec:res-r1}

On its planned pool of \res{R1.pub.n} draws, the cross-validation decision rule (Table~\ref{tab:r1}) picked
FT in \res{R1.pub.pickft} draws and met the criterion: it was better than always using fusion (\res{R1.pub.dou}
[\res{R1.pub.doulo}, \res{R1.pub.douhi}]) and not worse than always fine-tuning (\res{R1.pub.dft} [\res{R1.pub.dftlo},
\res{R1.pub.dfthi}]), but not better than it, since that interval includes zero. With the datasets as resampling units,
both intervals include zero (Rule$-$FT [\res{R1.pub.cdftlo}, \res{R1.pub.cdfthi}], Rule$-$Fuse [\res{R1.pub.cdoulo},
\res{R1.pub.cdouhi}]); with five datasets this check is descriptive. Per dataset (descriptive), the rule was better than always
fine-tuning on GF and CWFID; on RF and VegAnn it did not meet the margin, and on RF it was significantly worse. The criterion was also met with the other FT runs and with the per-$k$ FT on the eval side (\ref{app:stats}).

The rule is undefined at $k=1$ and does not rely on the $k$ labelled images alone: it uses the FT learning rate and output mode selected on
the labelled tune split, and in each fold the SAM\,3 variant is the one chosen with the learner trained on all $k$
images. On IRF it picked fusion in every draw, which was the better choice in each of them. In a secondary analysis that
pools IRF with the public draws it was also better than always fine-tuning (\res{R1.all.dft} [\res{R1.all.dftlo},
\res{R1.all.dfthi}]).

\begin{table}[!htbp]
\centering
\caption{Cross-validation decision rule: choose FT if its cross-validated IoU on the $k$ support images is higher
than that of Fuse, otherwise Fuse ($k\geq5$). Rule$-$FT and Rule$-$Fuse: mean eval IoU difference between the
rule and always using FT or always using Fuse, with a paired bootstrap 95\% interval over draws. Regret: mean
shortfall from the better of the two per draw. Acc.: share of draws where the rule picked the better approach.
$\rho$: Spearman correlation between the cross-validated and the eval difference. Criterion: non-inferior to
both fixed policies (lower bounds above $-0.005$) and better than at least one (lower bound above zero).
Single-lr FT is the protocol for which the rule was planned; per-$k$ FT replaces the eval value of FT by the per-$k$
pick (the cross-validation side is unchanged).}
\label{tab:r1}
\resizebox{\textwidth}{!}{\begin{tabular}{lrrrrrrl}
\toprule
Pool & Draws & Rule$-$FT [95\% CI] & Rule$-$Fuse [95\% CI] & Regret & Acc. & $\rho$ & Criterion \\
\midrule
Five public datasets, single-lr FT (primary) & 95 & +0.0027 [$-$0.0004, +0.0072] & +0.0117 [+0.0083, +0.0154] & 0.0022 & 0.76 & +0.63 & met \\
Five public datasets, per-$k$ FT & 95 & +0.0022 [$-$0.0009, +0.0062] & +0.0097 [+0.0050, +0.0141] & 0.0042 & 0.71 & +0.56 & met \\
IRF & 15 & +0.0115 [+0.0096, +0.0135] & +0.0000 [+0.0000, +0.0000] & 0.0000 & 1.00 & +0.32 & met \\
Six datasets, single-lr FT (secondary) & 110 & +0.0039 [+0.0011, +0.0076] & +0.0101 [+0.0071, +0.0134] & 0.0019 & 0.79 & +0.67 & met \\
\bottomrule
\end{tabular}
}
\end{table}

\subsection{When fusion helps}\label{sec:res-why}

Three planned analyses on the public datasets examine why the outcome differs between them. They use reference labels
and are explanatory, not deployable rules.

\emph{Variant selection without labels.} The agreement-based choice of the SAM\,3 variant lost almost nothing for
$k\geq5$ on RF, GF and PB (mean regret at most \res{H4.PB.20.regret}) and at most \res{H4.VA.10.regret} on VegAnn and
\res{H4.CW.5.regret} on CWFID. The predicted link between a weaker learner and a larger regret had a pooled correlation
of \res{H4.all.rho} [\res{H4.all.clo}, \res{H4.all.chi}] with datasets as clusters, so the criterion was
\res{H4.all.met}, with or without the known failure draws. The draws with an empty support image (GF and PB at $k=1$)
had regrets of \res{H4.knownmin}--\res{H4.knownmax}; they motivated the post-hoc guard and are not evidence for this
link.

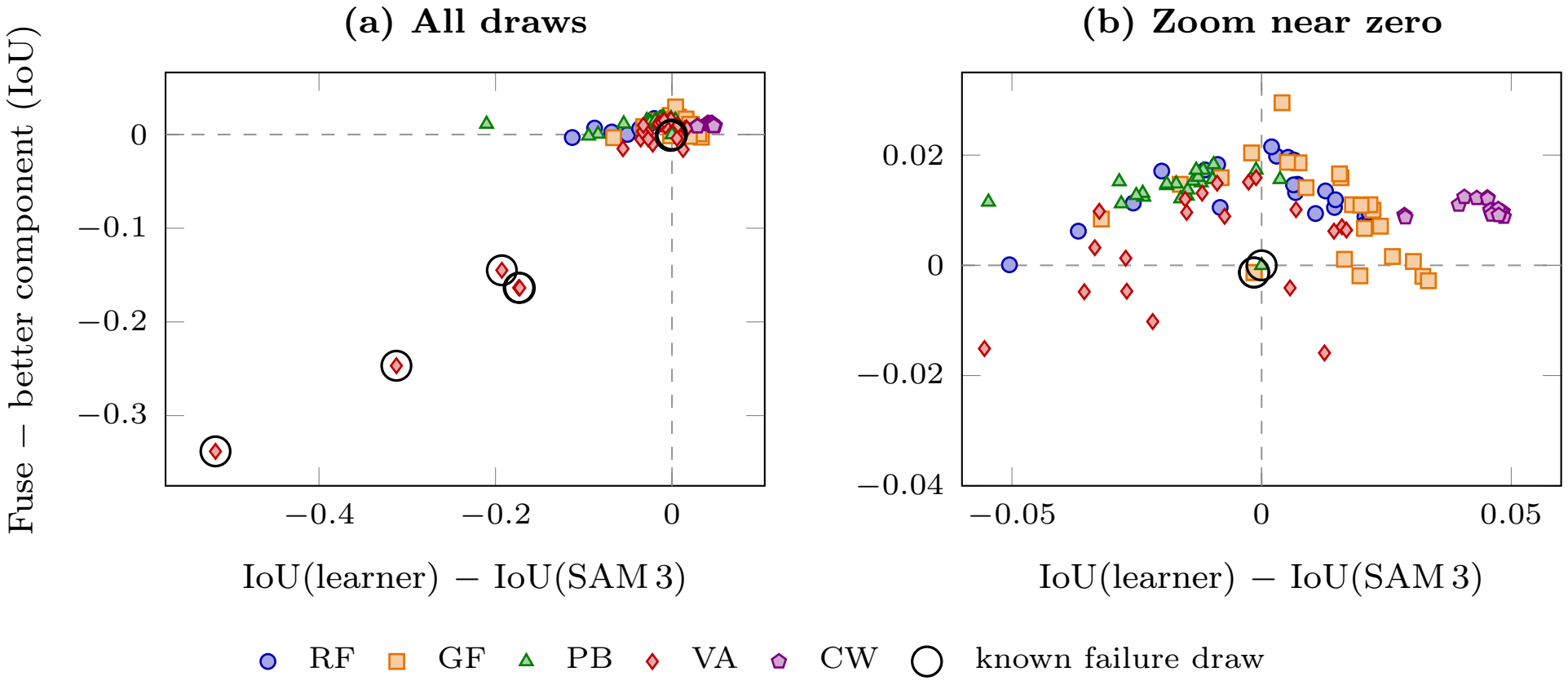
\begin{figure}[!htbp]
\centering
\pgfplotsset{discard if not/.style 2 args={x filter/.append code={\edef\tempa{\thisrow{#1}}\edef\tempb{#2}%
  \ifx\tempa\tempb\else\def\pgfmathresult{inf}\fi}},
  h2ds/.style 2 args={only marks, mark size=1.7pt, mark=#2, #1, mark options={fill=#1!35, draw=#1, line width=0.5pt}},
  h2known/.style={only marks, mark=o, mark size=3.4pt, black, line width=0.6pt}}
\begin{tikzpicture}
\begin{groupplot}[group style={group size=2 by 1, horizontal sep=16mm},
  width=0.47\textwidth, height=0.36\textwidth,
  xlabel={IoU(learner) $-$ IoU(SAM\,3)}, tick label style={font=\fontsize{7}{8}\selectfont},
  label style={font=\fontsize{8}{9}\selectfont}, title style={font=\fontsize{8}{9}\selectfont\bfseries, yshift=-1mm},
  scaled ticks=false, xticklabel style={/pgf/number format/fixed, /pgf/number format/precision=2},
  yticklabel style={/pgf/number format/fixed, /pgf/number format/precision=2},
  extra y ticks={0}, extra y tick style={grid=major, grid style={black!40, dashed}, tick label style={opacity=0}},
  extra x ticks={0}, extra x tick style={grid=major, grid style={black!40, dashed}, tick label style={opacity=0}}]
\nextgroupplot[title={(a) All draws}, ylabel={Fuse $-$ better component (IoU)},
  legend to name=h2legend, legend columns=6, legend style={font=\fontsize{7}{8}\selectfont, draw=none, column sep=2mm}]
\addplot[h2ds={blue!70!black}{*}]          table[x=x, y=gain, discard if not={ds}{RF}] {tables/fig_h2.dat}; \addlegendentry{RF}
\addplot[h2ds={orange!90!black}{square*}]  table[x=x, y=gain, discard if not={ds}{GF}] {tables/fig_h2.dat}; \addlegendentry{GF}
\addplot[h2ds={green!50!black}{triangle*}] table[x=x, y=gain, discard if not={ds}{PB}] {tables/fig_h2.dat}; \addlegendentry{PB}
\addplot[h2ds={red!75!black}{diamond*}]    table[x=x, y=gain, discard if not={ds}{VA}] {tables/fig_h2.dat}; \addlegendentry{VA}
\addplot[h2ds={violet}{pentagon*}]         table[x=x, y=gain, discard if not={ds}{CW}] {tables/fig_h2.dat}; \addlegendentry{CW}
\addplot[h2known] table[x=x, y=gain, discard if not={known}{1}] {tables/fig_h2.dat}; \addlegendentry{known failure draw}
\nextgroupplot[title={(b) Zoom near zero}, xmin=-0.06, xmax=0.06, ymin=-0.04, ymax=0.035]
\addplot[h2ds={blue!70!black}{*}]          table[x=x, y=gain, discard if not={ds}{RF}] {tables/fig_h2.dat};
\addplot[h2ds={orange!90!black}{square*}]  table[x=x, y=gain, discard if not={ds}{GF}] {tables/fig_h2.dat};
\addplot[h2ds={green!50!black}{triangle*}] table[x=x, y=gain, discard if not={ds}{PB}] {tables/fig_h2.dat};
\addplot[h2ds={red!75!black}{diamond*}]    table[x=x, y=gain, discard if not={ds}{VA}] {tables/fig_h2.dat};
\addplot[h2ds={violet}{pentagon*}]         table[x=x, y=gain, discard if not={ds}{CW}] {tables/fig_h2.dat};
\addplot[h2known] table[x=x, y=gain, discard if not={known}{1}] {tables/fig_h2.dat};
\end{groupplot}
\end{tikzpicture}

\vspace{1mm}
\pgfplotslegendfromname{h2legend}
\caption{Gain of fusion over the better of its two components against the accuracy difference between the few-shot
SegFormer learner and SAM\,3, one point per draw on the five public datasets (SAM\,3 is the
agreement-selected variant of the draw). Circled points are the known failure draws (empty support images on GF and
PB at $k=1$, and VegAnn at $k=1$). Panel (b) enlarges the region around zero; points outside it appear only in (a).}
\label{fig:h2}
\end{figure}

\emph{Predicting the fusion gain.} The gain of fusion over the better of its two components (not over fine-tuning) was
modelled from their error overlap and accuracy gap. With a label-free disagreement proxy in place of the overlap the
criterion was \res{H2a.all.met}: the sign of the proxy was not as predicted, and without the known failure draws the
model had no out-of-dataset predictive power (Spearman \res{H2a.nk.rho} [\res{H2a.nk.clo}, \res{H2a.nk.chi}]). With the
measured overlap and all draws, as planned, it was \res{H2.met} (held-out Spearman \res{H2.rho} [\res{H2.clo},
\res{H2.chi}]). Without the known failure draws the overlap interval includes zero (\res{H2nk.b1lo} to
\res{H2nk.b1hi}), while the held-out ranking remains (\res{H2nk.rho}). Most of the predictive power comes from the
accuracy gap (univariate Spearman \res{H2.ugap}), and part of this relation is mechanical: an unweighted average gains
little over its better component when the other one is much worse. The results are consistent with fusion helping when
the learner and SAM\,3 are of similar quality and hurting when one is clearly weaker, as for VegAnn at $k=1$
(Fig.~\ref{fig:h2}).

\emph{Where the remaining error is.} The share of the fused error that both components make, which no averaging can
fix, was above one half on four datasets for $k\geq5$ (\res{H1.CW.shared} to \res{H1.RF.shared}) but \res{H1.VA.shared}
on VegAnn, so the first prediction was \res{H1.P1met}. Fusion resolved most disagreement pixels correctly except on
VegAnn at $k=1$ (\res{H1.VA.1.resolve}) and, not as predicted, on GrowliFlower at $k=1$ (\res{H1.GF.1.resolve}, driven by the empty-support
draws), so the second prediction was \res{H1.P2met}. On CWFID and PhenoBench almost all of the remaining error
(\res{H1.PB.bndmin}--\res{H1.CW.bndmax}) lies in a thin band around plant boundaries, against
\res{H1.RF.bndmin}--\res{H1.RF.bndmax} on RF.

\subsection{Cost}\label{sec:res-cost}

Table~\ref{tab:cost} lists the cost of each route at $k=5$. Fusion takes \res{H5.fuse5.min}--\res{H5.fuse5.max} minutes
per draw for the learner training (800 steps) and the variant choice, against \res{H5.RF.5.T_FT}\,s for one FT run on RF. Selecting the FT learning rate on tune with the first grid, however, takes about \res{H5.RF.ftsel}
minutes of training per support size. The decision rule trains both routes once per fold, about \res{H5.RF.r1cost}
minutes per draw. At inference, fusion adds the learner's forward pass to that of SAM\,3 (\res{H5.RF.inf_L} versus
\res{H5.RF.inf_S3}\,ms per image on RF).

\begin{table}[!htbp]
\centering
\caption{Cost of each route on one RTX A5000. Adaptation: seconds per draw at $k=5$, seed 0, mean of two
repeats; variant choice is the label-free agreement selection over the unlabelled tune images. The FT time
excludes the learning-rate selection on tune. Inference: milliseconds per eval image, mean of three repeats. IRF was not timed.}
\label{tab:cost}
\resizebox{\columnwidth}{!}{\begin{tabular}{lrrrrrrrr}
\toprule
 & \multicolumn{3}{c}{Adaptation at $k=5$ (s)} & \multicolumn{5}{c}{Inference (ms per image)} \\
\cmidrule(lr){2-4}\cmidrule(lr){5-9}
Dataset & L & Variant choice & FT & S3 & L & Fuse & FT & FT+L \\
\midrule
RF & 277 & 377 & 81 & 620 & 64 & 680 & 620 & 680 \\
GF & 276 & 410 & 81 & 619 & 61 & 677 & 619 & 679 \\
PB & 281 & 390 & 82 & 622 & 63 & 682 & 623 & 681 \\
VA & 278 & 332 & 82 & 693 & 68 & 757 & 620 & 684 \\
CW & 281 & 45 & 82 & 624 & 64 & 685 & 624 & 687 \\
\bottomrule
\end{tabular}
}
\end{table}

\section{Discussion}\label{sec:discussion}

\subsection{Which route to use}

No route was the better one on every dataset. When at least five support images and suitable fine-tuning settings are
available, cross-validation can help choose between the two routes: pooled over the planned draws, the rule was not worse than
always fine-tuning by more than the pre-set margin and was better than always fusing, although not on every single dataset
(Table~\ref{tab:r1}). It costs extra training, and it did not beat always fine-tuning. When only one route can be run, the choice
depends on the source of the fine-tuning settings. With a learning rate and output mode chosen on extra labelled images of the
target, fine-tuning is a reasonable default. With settings from other datasets, the better route depended on the dataset for
$k\geq5$, and the largest losses were those of fusion at $k=1$, on VegAnn and, without the guard, on PhenoBench
(Section~\ref{sec:res-main}).

Whether fusion helps depends mostly on the small network. Fusion is an average of two maps, so it cannot repair errors
that both components make, and it is pulled down when one component is much weaker. The clearest
failure, VegAnn at $k=1$, is a case where the learner alone reached only
\res{VA.1.L}. Fusion did well where a small network learns the target quickly from a few images, as on CWFID (where
similar frames appear in both splits) or IRF. A label-free proxy for this condition did not work, so for now support cross-validation is the way to detect it. Longer training of the small network moved some cells towards
fusion, but it also made fusion add less to that network (Section~\ref{sec:res-var}).

Fine-tuning was less stable than its mean suggests: with the same recipe and draws, the conclusion depended on the run in \res{R2.pub.var} cells with the single learning
rate and in \res{R3.pub.var} with the per-$k$ one, and the learning rate chosen on the tune split did not always transfer to the eval split (GrowliFlower at $k=10$).
We did not repeat the training of the learner, however, so we cannot claim that fusion is more stable, and its largest
failures (VegAnn at $k=1$, and GrowliFlower and PhenoBench at $k=1$ without the guard) were larger than any failure of
fine-tuning.

\subsection{Comparison with previous studies}

\emph{Zero-shot foundation models versus trained models.} Evaluations of SAM and SAM\,3 without adaptation found them
useful but below models trained on many images of the target data~\cite{williams2024leafonlysam,sapkota2025sam3yolo}. Our
results extend this to the few-label regime: in the planned pool of the decision rule ($k\geq5$), zero-shot SAM\,3 was
the best of the four available options in \res{S.4way.bests3} of \res{S.4way.n} draws. Fusion itself fell below
zero-shot SAM\,3 where the learner was weak or the support poor (\res{FuseBelowS3.list}).

\emph{Fine-tuning foundation models with few labels.} Studies that fine-tune SAM\,3 report gains over zero-shot
inference~\cite{blushtein2025sam3rs,xu2026sam3lesion}, and parameter-efficient and prompt tuning have been used for
few-shot classification~\cite{khankalantary2026peft,zhu2027adpt,liu2025pestpeft}. Our results agree: in a post-hoc count,
fine-tuning was robustly better than zero-shot SAM\,3 (tune variant) in \res{ZS.better} of \res{ZS.n} cells and worse in
\res{ZS.worse}. It was better than fusion at every support size on two datasets. The run-to-run variation is similar to what is known for
language models~\cite{dodge2020finetuning,bouthillier2021variance}. Studies that report one run per configuration, or
select hyperparameters on large labelled validation sets~\cite{oliver2018realistic,perez2021truefewshot}, may
therefore overstate small differences between adaptation strategies.

\emph{Combining a foundation model with a task-specific model.} Combining zero-shot and fine-tuned models in weight
space~\cite{wortsman2022wiseft}, with a cache of few-shot examples~\cite{zhang2022tipadapter}, or with other
segmentation networks~\cite{devanna2025grape,owais2026samconvformer,hossain2027vlws} improved accuracy or robustness on
the data considered. Across our six datasets the same simple fusion helped on some and hurt on others. A
combination that works on one dataset is therefore not evidence that it will work on another, unless the
quality of its components is comparable there. 

\subsection{Combining both routes}

Fusing the learner with the fine-tuned SAM\,3 (FT+L) had the highest eval IoU in \res{R1.pub.ftloracle} of the
\res{R1.pub.n} draws in the planned pool of the decision rule. It was run as a secondary baseline with one learning rate and one run, and
rules that could also choose it (a planned, descriptive three-way rule and a post-hoc four-way rule) did not improve on
the two-way rule, so we do not draw a firm conclusion from it.

\subsection{Limitations}

\emph{Scope.} We study binary segmentation of plants or flowers on six datasets, with one foundation model and one main
learner. Other object categories were not tested. Conclusions that pool datasets rest on five or six clusters.

\emph{Training length of the small network.} The main results use a fixed number of steps for the small network, whereas the learning rate and output
mode of fine-tuning were selected on tune images. When the step count was selected in the same way, it was the largest one tested in
\res{ST3.edge} of \res{ST3.n} cells, including all PhenoBench and CWFID cells, so longer training might narrow the
PhenoBench gap further (\res{ST3.PBgap.min}--\res{ST3.PBgap.max} at 3200 steps). The decision rule, FT+L and the
explanatory analyses were not repeated with longer training.

\emph{Fine-tuning recipe.} Fine-tuning updated the SAM\,3 heads with the image encoder frozen, for a fixed number of
steps, with a constant learning rate and one image per step. Adapters or low-rank updates of the encoder, longer schedules
or other optimisers might change the balance in favour of fine-tuning; we chose a recipe that is cheap enough for the repeated runs that the
robustness rule requires. No pick was at the upper edge of the extended learning-rate grid, but the smallest value was
picked for GF and IRF at $k=1$. FT also starts from a different SAM\,3 than the fusion: a prompt chosen on the $k$
support images with a fixed threshold, instead of a variant chosen on unlabelled tune images from a larger set. On
VegAnn at every $k$ and on GF at $k=10$ this start was below zero-shot SAM\,3 at the tune variant (\ref{app:stats}), so a better starting
prompt might help FT there.

\emph{Post-hoc elements.} The empty-support guard was designed after its failure cases had been seen; without it, fine-tuning
wins GrowliFlower at $k=1$. The variant-choice and fusion-gain analyses were formulated after some
failures had been seen. The per-$k$ selection of the fine-tuning learning rate was added after a post-hoc analysis, its grid was
extended after the results with the first grid were known, and the step-count analysis was added after the main results.

\emph{Label budget.} Fine-tuning uses up to a hundred labelled tune images per draw to select its learning rate and
output mode, and S3 and the guard use the variant selected on the whole labelled tune split. In the main results the learner has fixed
settings and its variant choice uses no labels, so fine-tuning had a larger validation budget than a user with only
$k$ labelled images would have. The exploratory comparison without these labels (Section~\ref{sec:res-main}) has one FT run per cell. Its
settings come from labelled images of the other datasets that have this $k$, also of plants or flowers, and the fusion was developed on the public datasets.

\emph{Reference model.} The full-data SegFormer (UB) used the longest training length tested on \res{UB.edge.n} of the
six datasets, so it may be slightly low there (\ref{app:stats}).

\emph{Explanatory analyses.} They explain differences after the fact, use reference labels, and cover fusion with
zero-shot SAM\,3 only.

\emph{IRF dataset.} The IRF results rest on \irfNeval{} eval tiles from one greenhouse, labelled by a single annotator
who corrected a rule-based pre-mask, and cover early growth stages only. The labels are anchored to that
pre-mask (Section~\ref{sec:datasets}).

\emph{Statistics and splits.} The intervals resample eval images for the five draws at hand; they do not include the
variation between draws, which is larger, and no correction for multiple comparisons was made across cells. The IRF eval
tiles come from \res{IRF.blocks.n} bed blocks and are not independent; a bootstrap over draws and blocks gives the same
IRF labels. CWFID has only \res{CW.neval} eval images, and similar neighbouring images appear in both of its splits. On
GrowliFlower the advantage of fusion at $k=10$ and $k=20$ is not robust without the eval images with an empty reference.

\emph{Cost.} Timings come from one GPU model, with two repeats (three for inference).

\section{Conclusions}\label{sec:conclusions}

We compared two ways of adapting SAM\,3 to plant and flower segmentation from a few labelled images: fine-tuning its
heads, and fusing its zero-shot output with a small segmentation network trained on the same images. Neither route was
better everywhere. Fine-tuning was better at every support size on PhenoBench and VegAnn, and fusion on our greenhouse
data, also in an exploratory single-run comparison with fine-tuning settings from other datasets. Fusion did well where the
small network learned the target quickly and poorly where it stayed weak. Repeated fine-tuning runs were needed to tell real
differences from run-to-run variation, and the training length of the small network changed the outcome in a few cells,
towards fusion. Pooled over draws, a rule that chooses between the routes by cross-validation on the labelled images was
better than always fusing and, within a pre-set margin, not worse than always fine-tuning, but not better than it. With extra
labelled images of the target for choosing its settings, fine-tuning is a reasonable default when only one route can be run.
With settings taken from other datasets, the largest losses were those of fusion with one image; from five images on, the
better route depended on the dataset. Combining the fine-tuned model with the small network may be better than either. Code,
per-image results and the greenhouse dataset are released to support further comparisons.

\section*{CRediT authorship contribution statement}
\textbf{Mehran Tarif:} Conceptualization, Methodology, Software, Data curation, Formal analysis,
Investigation, Visualization, Writing -- original draft, Writing -- review \& editing.
\textbf{Fatemeh Moradi:} Methodology, Data curation, Investigation, Validation, Writing -- review \& editing.
\textbf{Marcello Militello:} Resources, Writing -- review \& editing.
\textbf{Davide Quaglia:} Supervision, Project administration, Funding acquisition, Writing -- review \& editing.

\section*{Declaration of competing interest}
The authors declare that they have no known competing financial interests or personal relationships
that could have appeared to influence the work reported in this paper.

\section*{Funding}
This work has been funded by the Italian Space Agency with the project ``An Open, Efficient, and
Customizable Pipeline for the Automated Processing of Remote Sensed Data for Computational
Agroecology'', and by Regione del Veneto under PR FESR 2021--2027, Action 1.1.1, in the context of the
project ``Vitivolution: Lo Sviluppo di Soluzioni Innovative per l'Evoluzione del Sistema Vitivinicolo
Veneto'' (ID 24279\_001703\_04499230235). The funders had no role in the study.

\section*{Data availability}
The IRF ranunculus dataset (images, masks and splits)~\cite{tarif2026irf} is available on Zenodo at \url{https://doi.org/10.5281/zenodo.25539662}
under a CC BY 4.0 licence. The code and all per-image results are available at \url{https://github.com/mehran-tarif/sam3-finetune-or-fuse} and archived on Zenodo at
\url{https://doi.org/10.5281/zenodo.25540167}. The five public datasets are available from their original sources.

\section*{Declaration of generative AI and AI-assisted technologies in the manuscript preparation process}
During the preparation of this work, the authors used Claude (Anthropic) in order to assist with
drafting and editing the manuscript text. After using this tool, the authors reviewed and edited the
content as needed and take full responsibility for the content of the published article.

\bibliographystyle{elsarticle-num}
\bibliography{refs}

\appendix

\section{Data and training recipes}\label{app:data}

\subsection{Public datasets}
For RF we use the flower images of Oxford Flowers 102~\cite{nilsback2008flowers} with binary flower masks from version
19 of the Roboflow Universe project \emph{flowers\_\allowbreak\hspace{0pt}segmentation}~\cite{roboflow2023flowers}
(``only oxford flower dataset 102, no augmentation'', CC BY 4.0), with its 102 flower classes merged into one class;
the eval split is the validation set (1058 images) and the tune split is a fixed subset of 300 training images with no
file-name overlap with the eval split. For GF the official validation and test splits are used as tune and eval, and
the void region of the reference masks is excluded from scoring. For PB the test labels are not public; the eval split
is the official validation set and the tune split is a fixed subset of 300 training images. For VA we use the official
split~1 of VegAnn (validation as tune, test as eval). For CW the reference masks encode the plant as 0 and are
inverted before use.

\subsection{IRF ranunculus dataset}
The images were taken near midday on most capture days (on two dates in the afternoon). The camera (24\,mm equivalent
focal length, 4:3 or 16:9 frames) looked straight down from about 2\,m above the beds, so that one pixel of the resized
images described below covers about 1.4\,mm. The greenhouse is divided into 24 bed blocks, and one image per block was
taken on each capture date (one image is missing: block 9 on 12 October). We use the first \irfNdates{} capture dates
(6 October to 2 November 2026). This restriction was set before any tile was labelled.

The 24 blocks were shuffled with a fixed seed (2026); the first \irfNblocksTune{} form the tune split and the other
\irfNblocksEval{} the eval split. The eval tiles fall in \res{IRF.blocks.n} of the \irfNblocksEval{} eval blocks. Capture dates are
spread evenly over the period, and blocks were drawn without replacement within a date. Each image was resized to a
width of 2048 pixels and one $1024 \times 1024$ tile was cropped at a random position whose ExG plant fraction lay
between 5\% and 80\%. The ten images used in a pilot of the annotation protocol were excluded.

Foreground is all living plant material (leaves, stems, buds and flowers of the crop, and weeds, also in shadow);
background is soil, stones, dead material, stakes, labels, markers, irrigation pipes and bed walls. The pre-mask uses
ExG with an Otsu threshold~\cite{otsu1979} and hysteresis, removal of saturated yellow and pink objects (stakes,
labels), hole filling and small morphological clean-up. The annotator corrected it in a browser tool with lasso and
brush (add and remove), a mask-only and an image-only view, and two overlay colours, which was needed to see pink and
red flowers under the overlay. Two quality-control passes sent back tiles with unlabelled flowers and with irrigation
hose inside the mask. A final automatic rule removed thin yellow hose strips from the mask; it changed two tiles. The
plant fraction of a tile ranges from \irfFgMinPct\% to \irfFgMaxPct\% (median \irfFgMedianPct\%).

\subsection{SAM\,3 variants and soft maps}
In mode I the score of an instance is the product of the instance and presence probabilities, with
$t \in \{0.2, 0.3, 0.4, 0.5, 0.6\}$; in mode S, $t \in \{0.3, 0.5, 0.7\}$. The nine prompts are \emph{plant, plants, leaf,
leaves, vegetation, green plant, crop, weed} and \emph{flower}; the four prompt unions, in mode I only, are \emph{plant} with
\emph{leaf}, \emph{weed} or \emph{flower}, and \emph{vegetation} with \emph{leaf}. In the fusion, the mode-I map is 0
where no instance is selected, and the mode-S map is rescaled piecewise linearly so that $t$ maps to 0.5 ($s \mapsto
s/(2t)$ below $t$, $s \mapsto \tfrac12 + \tfrac{s-t}{2(1-t)}$ above), so that the threshold of a mode-S variant also
acts in the fusion.

\subsection{Training recipes}
\emph{Learner.} SegFormer-B5 with a new two-class head; $640 \times 640$ random resized crops (scale 0.5--1) and
flips; AdamW~\cite{loshchilov2019adamw} with learning rate $6\times10^{-5}$ ($6\times10^{-4}$ for the head), weight decay 0.01 and linear
decay to zero; batch size 4, 800 steps, bf16. In the runs with 1600 and 3200 steps only the number of steps, and with it
the length of the decay, changes.

\emph{Fine-tuning.} 300 steps of AdamW (weight decay 0.01, constant learning rate) with one support image per step and
horizontal flips. The loss is the sum of binary cross-entropy and Dice loss on the semantic head and on the soft union
of the instance masks. The first grid is $\{10^{-6},\allowbreak 3\times10^{-6},\allowbreak 10^{-5},\allowbreak
3\times10^{-5},\allowbreak 10^{-4}\}$ with two output modes (ten configurations); the extended grid adds
$3\times10^{-4}$ and $10^{-3}$ (fourteen).

\emph{Full-data reference.} The learner recipe on the whole tune split. The number of steps is chosen from
$\{800,\allowbreak 2000,\allowbreak 4000,\allowbreak 8000\}$ on an 80/20 split of the tune split, then the model is
retrained on the whole split with three seeds.

\emph{Draws.} The support images of draw $(k, s)$ come from a generator seeded by $1000k + s$.

\section{Details of the statistical and explanatory analyses}\label{app:stats}

\subsection{Selection of the fine-tuning configuration}
Ties go to the smaller learning rate, then to mode I. With the first grid, the per-$k$ pick was its largest learning
rate ($10^{-4}$) in \res{R3X.r3top.n} of the \res{R3.all.n} cells. For the \res{R3X.ext.cells} cells of the four datasets with
such a pick (\res{R3X.ext.list}) the per-$k$ selection was repeated over the extended grid, with the same rule and the
same tune images. The pick changed in \res{R3X.chg.n} of these cells (\res{R3X.chg.list}), each time to
$3\times10^{-4}$, and no cell picked the new largest value $10^{-3}$. In these cells the eval IoU of FT moved by at
most \res{R3X.maxdft}. With $k=20$, only 19 (CWFID) and 10 (IRF) non-support tune images remain for this selection.
Where the per-$k$ selection picks a configuration different from the single one, FT was run three times at the new
configuration.

At the other end of the grid, \res{PICK.bottom.n} cells picked the smallest learning rate, $10^{-6}$ (GF and IRF at
$k=1$). A smaller learning rate keeps FT closer to its untrained start, SAM\,3 with a prompt chosen on the $k$ support
images and the fixed threshold of FT. On GF at $k=1$ this start reaches \res{ZSstart.GF.1}, above FT but still well
below the fusion (\res{GF.1.ours}), so a smaller learning rate would not close the gap there. The untrained
start was also below zero-shot SAM\,3 at the tune variant on GF at $k=10$ (\res{ZSstart.GF.10} against \res{GF.10.s3}) and on VegAnn at every $k$ (\res{ZSstart.VA.5}, \res{ZSstart.VA.10} and \res{ZSstart.VA.50} at $k=5$, $k=10$ and $k=50$, against
\res{VA.5.s3}), where FT was nevertheless robustly better than fusion at every $k$.

\subsection{Cross-validation decision rule}
Cross-validation uses five folds (leave-one-out at $k=5$) with a fixed fold assignment per draw. In each fold, FT and
the learner are trained on the other folds with the recipes above, and FT, Fuse and FT+L are scored on the held-out
images. Ties go to Fuse, which needs no SAM\,3 training. The criterion requires the lower interval bound of the mean
difference to each fixed policy to be above $-0.005$, and one of the two bounds to be above zero.

With the second or the third FT run on the eval side the criterion was also met. The criterion was still met when the
eval value of FT was replaced by the per-$k$ pick; the cross-validation side kept the single learning rate. Per dataset, the
rule then missed the margin against \res{R1.fail.perk}. A planned three-way rule that could also choose FT+L is
descriptive.

\subsection{Explanatory analyses}
\emph{Variant choice.} Besides the ranking of the variants, this analysis tests whether a weak learner predicts the
failures of the agreement. The criterion concerns the pooled Spearman correlation between learner quality and regret, with an interval that
takes the datasets as clusters. Without the known failure draws the pooled correlation was \res{H4.nk.rho}
[\res{H4.nk.clo}, \res{H4.nk.chi}], negative in \res{H4.nk.neg} of the five datasets, and the criterion was again
\res{H4.nk.met}.

\emph{Fusion gain.} The gain is modelled from the error overlap of the two components and the gap between their
accuracies and validated leave-one-dataset-out. With the label-free disagreement proxy in place of the overlap (SegFormer
learner), the coefficient of the proxy was \res{H2a.all.b1} [\res{H2a.all.b1lo}, \res{H2a.all.b1hi}]. The analysis with the measured overlap pools \res{H2.n} units from
three learners (SegFormer, U-Net, DeepLabv3+). With all draws the coefficients were \res{H2.b1} [\res{H2.b1lo},
\res{H2.b1hi}] for the overlap and \res{H2.b2} [\res{H2.b2lo}, \res{H2.b2hi}] for the gap. Without the known failure draws
the held-out ranking was \res{H2nk.rho} [\res{H2nk.clo}, \res{H2nk.chi}]; with the SegFormer learner alone it was \res{H2seg.rho} [\res{H2seg.clo},
\res{H2seg.chi}].

\emph{Error analysis.} We predicted that the shared error is more than half of the fused error at $k\geq5$ on every
dataset (first prediction) and that the fusion resolves more than half of the disagreement pixels correctly except on
VegAnn at $k=1$ (second prediction). Outside VegAnn and GrowliFlower at $k=1$, the fusion resolved
\res{H1.resolve.othermin}--\res{H1.resolve.othermax} of the disagreement pixels correctly. The boundary band is the dilated minus the eroded reference mask ($7\times7$
kernel); it covers \res{H1.CW.band}\% of the pixels on CWFID and \res{H1.PB.band}\% on PhenoBench.

With five or six datasets, dataset-level intervals are descriptive.

\subsection{Cost}
Wall-clock time and peak GPU memory were measured for the adaptation steps (learner training, agreement selection, FT
training) and for inference per image, on one NVIDIA RTX A5000 (24\,GB) with no other job running on it, with CUDA
synchronisation around every timed block. The time needed to select the FT learning rate on the tune split is not
included in the FT time. The time of the learning-rate selection given in Section~\ref{sec:res-cost} is estimated from
the measured time of one run; scoring each configuration on the tune images comes on top, and the extended grid adds
two learning rates. The inference time of S3 depends on the chosen prompt variant. IRF was not part of the timing runs.

\subsection{Full-data reference}
The longest training length was chosen for \res{UB.edge.n} of the six datasets (\res{UB.edge.list}), so the reference
may be slightly low there. On CWFID and IRF the tune split is small (Table~\ref{tab:datasets}), so there the reference
is trained on few more images than the largest support. Fusion reaches \res{CW.1.oursUBpct}\% of UB on CWFID already at $k=1$,
\res{IRF.5.oursUBpct}\% on IRF from $k=5$, and \res{GF.5.oursUBpct}--\res{GF.20.oursUBpct}\% on GrowliFlower for
$k\geq5$. Fine-tuned SAM\,3 exceeds UB on PhenoBench (\res{PB.5.ftUBpct}\% at $k=5$) and on VegAnn
(\res{VA.5.ftUBpct}\% at $k=5$).

\clearpage
\renewcommand{\thesection}{S\arabic{section}}
\renewcommand{\thetable}{S\arabic{table}}
\setcounter{section}{0}
\setcounter{table}{0}
\renewcommand{\theHsection}{S\arabic{section}}
\renewcommand{\theHtable}{S\arabic{table}}
\emergencystretch=4em
\begin{center}{\Large\bfseries Supplementary material}\end{center}
Unless stated otherwise, values are eval-split IoU means over the five draws of each support size, computed by
\texttt{make\_\allowbreak{}numbers.py}, \texttt{make\_\allowbreak{}steps\_\allowbreak{}numbers.py} and \texttt{make\_\allowbreak{}klabel\_\allowbreak{}numbers.py} from the released per-image results. Differences are per-image, seed-averaged and
tested with a paired bootstrap (10{,}000 resamples); $^{*}$ marks a 95\% interval that excludes zero. Section and
table numbers without an S refer to the main text.

\section{When each analysis was specified}

The analyses were specified in a written plan kept by the authors; its entries are
released with the code as \texttt{ANALYSIS\_PLAN.md}. Table~\ref{tab:s-time} lists, in order, when each analysis
entered the plan and which results had already been seen at that time. The fusion method itself was developed on the
public datasets before the first of these entries, and the first comparison of fusion and fine-tuning was made before
the robustness and decision rules existed.

\begin{table}[h]
\centering\footnotesize
\caption{Order in which the analyses were specified. \emph{Planned}: written into the plan before its own results
existed. \emph{Post-hoc}: designed after seeing the results that motivated it. Label: name of the analysis in the
released plan. The comparison in row 4 was run over the same period as rows 2 to 6. For IRF the order was: plan entry, tile
generation, labelling, freezing of the labels, model runs. The entry of row 20 was written between those of rows 17 and 18.}
\label{tab:s-time}
\resizebox{\textwidth}{!}{%
\begin{tabular}{rp{4.6cm}lp{3.2cm}p{6.2cm}}
\toprule
Order & Analysis & Label & Status & Already seen at that time \\
\midrule
1 & fusion method (learner, agreement selection) & -- & development & eval results of the fusion and its parts on the public datasets \\
2 & label-free safe fusion (second rule) & -- & planned & fusion results; no safe-fusion outcome \\
3 & empty-support guard & -- & post-hoc & the GF and PB $k=1$ failures \\
4 & fusion vs fine-tuning, single learning rate & -- & exploratory comparison & fusion results on all public eval splits; FT learning-rate selection on tune \\
5 & fusion-gain and variant-choice analyses & H2, H4 & planned & fusion and FT results on part of the datasets; hypotheses formed after the failures \\
6 & error analysis & H1 & planned & fusion vs FT on all public datasets; no error maps \\
7 & cross-validation decision rule & R1 & planned & single-run FT and fusion results; no cross-validation number \\
8 & robustness rule (three FT runs) & R2 & planned & single-run FT vs fusion; an earlier repeat with identical settings (GF, $k=10$) that motivated the rule \\
9 & cost, full-data reference & H5, UB & planned & no timing or full-data number \\
10 & four-way rule & R1-4way & post-hoc & interim results of the decision rule \\
11 & FT learning rate chosen on eval & FT-oracle-lr & post-hoc stress test & results of the decision rule and the robustness rule \\
12 & per-$k$ learning rate & R3 & planned, motivated by row 11 & stress-test result; no per-$k$ tune number \\
13 & full-data table, decision rule with per-$k$ FT & -- & planned & results of rows 7, 8 and 12 \\
14 & IRF dataset and IRF runs & irf & planned & no IRF label or model output \\
15 & sensitivity analyses (Section~\ref{sec:s-sens}) & -- & post-hoc, added later & all results \\
16 & extended learning-rate grid & R3x & added later, planned before its own results & all results with the first grid; no result with the new learning rates \\
17 & fine-tuned SAM\,3 as teacher of the small network, PB (Section~\ref{sec:s-ts}) & -- & added later, planned before its own results & all results above \\
18 & 1600 training steps for the small network (Section~\ref{sec:s-steps}) & -- & added later, planned before its own results & 1600-step results on PB from row 17 ($k=5$ and $k=10$, three draws); no 1600-step IoU on the other datasets \\
19 & 3200 steps and step selection on tune (Section~\ref{sec:s-steps}) & -- & added later, planned before its own results & as row 18; no 3200-step result \\
20 & fusion against the small network alone (Section~\ref{sec:s-hier}) & -- & post-hoc, added later & results of rows 1 to 16, including the mean IoU of both methods in every cell; no result of row 17 \\
21 & comparison with the $k$ labels only (Section~\ref{sec:s-klabel}) & -- & exploratory, added later, rule written before its own results & all results above, including the eval results of the first learning-rate grid \\
\bottomrule
\end{tabular}}
\end{table}

\section{Fine-tuning with the single learning rate}

Table~\ref{tab:s-r2} repeats the comparison of Table~2 with the single learning rate selected on tune at
$k\in\{5,10\}$, the protocol for which the robustness rule was planned. Each of the three FT runs is compared with the fusion
separately; R is the robustness label of the main text.

\begin{table}[h]
\centering\footnotesize
\caption{Fuse versus FT with the single tune-selected learning rate, per FT run.}
\label{tab:s-r2}
\resizebox{\textwidth}{!}{\begin{tabular}{llrcrrrc}
\toprule
Dataset & $k$ & Fuse & FT runs 1 / 2 / 3 & \multicolumn{3}{c}{Fuse$-$FT per run} & R \\
\midrule
RF & 1 & 0.873 & 0.804 / 0.815 / 0.824 & +0.069$^{*}$ & +0.058$^{*}$ & +0.049$^{*}$ & $+$ \\
 & 5 & 0.887 & 0.883 / 0.893 / 0.882 & +0.004 & $-$0.006$^{*}$ & +0.005 & var \\
 & 10 & 0.891 & 0.900 / 0.901 / 0.900 & $-$0.009$^{*}$ & $-$0.010$^{*}$ & $-$0.009$^{*}$ & $-$ \\
 & 20 & 0.893 & 0.905 / 0.901 / 0.899 & $-$0.012$^{*}$ & $-$0.008$^{*}$ & $-$0.006$^{*}$ & $-$ \\
 & 50 & 0.899 & 0.907 / 0.898 / 0.908 & $-$0.008$^{*}$ & +0.001 & $-$0.009$^{*}$ & var \\
\midrule
GF & 1 & 0.826 & 0.686 / 0.687 / 0.687 & +0.141$^{*}$ & +0.139$^{*}$ & +0.140$^{*}$ & $+$ \\
 & 5 & 0.842 & 0.838 / 0.839 / 0.840 & +0.005 & +0.003 & +0.002 & ns \\
 & 10 & 0.849 & 0.810 / 0.829 / 0.812 & +0.039$^{*}$ & +0.021$^{*}$ & +0.038$^{*}$ & $+$ \\
 & 20 & 0.853 & 0.827 / 0.816 / 0.819 & +0.025$^{*}$ & +0.036$^{*}$ & +0.034$^{*}$ & $+$ \\
 & 50 & 0.851 & 0.845 / 0.843 / 0.844 & +0.006 & +0.008 & +0.007 & ns \\
\midrule
PB & 1 & 0.835 & 0.844 / 0.848 / 0.857 & $-$0.009$^{*}$ & $-$0.013$^{*}$ & $-$0.022$^{*}$ & $-$ \\
 & 5 & 0.859 & 0.883 / 0.882 / 0.883 & $-$0.024$^{*}$ & $-$0.023$^{*}$ & $-$0.024$^{*}$ & $-$ \\
 & 10 & 0.859 & 0.886 / 0.886 / 0.887 & $-$0.027$^{*}$ & $-$0.027$^{*}$ & $-$0.027$^{*}$ & $-$ \\
 & 20 & 0.853 & 0.887 / 0.888 / 0.887 & $-$0.033$^{*}$ & $-$0.034$^{*}$ & $-$0.033$^{*}$ & $-$ \\
 & 50 & 0.862 & 0.890 / 0.890 / 0.889 & $-$0.028$^{*}$ & $-$0.028$^{*}$ & $-$0.027$^{*}$ & $-$ \\
\midrule
VA & 1 & 0.586 & 0.795 / 0.792 / 0.789 & $-$0.209$^{*}$ & $-$0.206$^{*}$ & $-$0.202$^{*}$ & $-$ \\
 & 5 & 0.814 & 0.855 / 0.854 / 0.855 & $-$0.041$^{*}$ & $-$0.040$^{*}$ & $-$0.041$^{*}$ & $-$ \\
 & 10 & 0.809 & 0.846 / 0.848 / 0.846 & $-$0.037$^{*}$ & $-$0.039$^{*}$ & $-$0.038$^{*}$ & $-$ \\
 & 20 & 0.834 & 0.854 / 0.854 / 0.853 & $-$0.020$^{*}$ & $-$0.020$^{*}$ & $-$0.020$^{*}$ & $-$ \\
 & 50 & 0.843 & 0.861 / 0.860 / 0.860 & $-$0.018$^{*}$ & $-$0.017$^{*}$ & $-$0.017$^{*}$ & $-$ \\
\midrule
CW & 1 & 0.890 & 0.869 / 0.871 / 0.868 & +0.021$^{*}$ & +0.020$^{*}$ & +0.022$^{*}$ & $+$ \\
 & 5 & 0.892 & 0.888 / 0.886 / 0.885 & +0.005$^{*}$ & +0.006$^{*}$ & +0.007$^{*}$ & $+$ \\
 & 10 & 0.892 & 0.887 / 0.887 / 0.889 & +0.005$^{*}$ & +0.005$^{*}$ & +0.003 & var \\
 & 20 & 0.892 & 0.894 / 0.894 / 0.894 & $-$0.003$^{*}$ & $-$0.002$^{*}$ & $-$0.003$^{*}$ & $-$ \\
\midrule
IRF & 1 & 0.897 & 0.867 / 0.867 / 0.867 & +0.030$^{*}$ & +0.031$^{*}$ & +0.030$^{*}$ & $+$ \\
 & 5 & 0.905 & 0.890 / 0.891 / 0.890 & +0.015$^{*}$ & +0.014$^{*}$ & +0.015$^{*}$ & $+$ \\
 & 10 & 0.905 & 0.892 / 0.895 / 0.893 & +0.012$^{*}$ & +0.010$^{*}$ & +0.011$^{*}$ & $+$ \\
 & 20 & 0.905 & 0.898 / 0.897 / 0.897 & +0.007$^{*}$ & +0.008$^{*}$ & +0.008$^{*}$ & $+$ \\
\bottomrule
\end{tabular}
}
\end{table}

\section{Fine-tuning with the extended learning-rate grid}

Table~\ref{tab:s-r3x} lists the cells in which extending the grid with $3\times10^{-4}$ and $10^{-3}$ changed the
per-$k$ pick on tune. For each cell it gives the pick, the mean eval IoU of the three FT runs, the mean Fuse$-$FT
difference and the robustness label, with the first grid and with the extended grid (used in the main text). In all other cells the two grids give the same pick.

\begin{table}[h]
\centering\footnotesize
\caption{Fine-tuning with the first and with the extended learning-rate grid, in the cells where the pick changed.}
\label{tab:s-r3x}
\resizebox{\textwidth}{!}{\begin{tabular}{llcrrccrrc}
\toprule
& & \multicolumn{4}{c}{First grid ($10^{-6}$--$10^{-4}$)} & \multicolumn{4}{c}{Extended grid ($10^{-6}$--$10^{-3}$)} \\
Dataset & $k$ & lr & FT & Fuse$-$FT & R & lr & FT & Fuse$-$FT & R \\
\midrule
RF & 5 & 1e-4\,I & 0.886 & +0.001 & var & 3e-4\,S & 0.887 & $-$0.000 & ns \\
 & 10 & 1e-4\,I & 0.901 & $-$0.010 & $-$ & 3e-4\,I & 0.899 & $-$0.008 & $-$ \\
\midrule
PB & 5 & 3e-5\,S & 0.882 & $-$0.023 & $-$ & 3e-4\,S & 0.881 & $-$0.022 & $-$ \\
 & 10 & 1e-5\,I & 0.884 & $-$0.024 & $-$ & 3e-4\,I & 0.883 & $-$0.024 & $-$ \\
 & 20 & 1e-4\,I & 0.886 & $-$0.033 & $-$ & 3e-4\,S & 0.885 & $-$0.031 & $-$ \\
\midrule
CW & 10 & 1e-4\,S & 0.888 & +0.004 & var & 3e-4\,S & 0.889 & +0.004 & var \\
\midrule
IRF & 10 & 1e-4\,S & 0.893 & +0.011 & $+$ & 3e-4\,S & 0.894 & +0.011 & $+$ \\
 & 20 & 1e-4\,S & 0.898 & +0.008 & $+$ & 3e-4\,S & 0.896 & +0.009 & $+$ \\
\bottomrule
\end{tabular}
}
\end{table}

\section{Cross-validation decision rule per dataset and support size}

Table~\ref{tab:s-r1} gives the cross-validated (CV) and eval means behind Table~3 for every dataset and
support size ($k\geq5$), the number of draws in which the rule picked FT, and the mean eval difference between the
rule and each fixed policy. FT is the single-lr protocol (the first of the three FT runs), as planned.

\begin{table}[h]
\centering\footnotesize
\caption{Cross-validation decision rule per dataset and support size.}
\label{tab:s-r1}
\resizebox{\textwidth}{!}{\begin{tabular}{llrrrrcrr}
\toprule
Dataset & $k$ & CV FT & CV Fuse & Eval FT & Eval Fuse & FT picked & Rule$-$FT & Rule$-$Fuse \\
\midrule
RF & 5 & 0.894 & 0.893 & 0.883 & 0.887 & 3/5 & +0.0036 & $-$0.0009 \\
 & 10 & 0.890 & 0.909 & 0.900 & 0.891 & 2/5 & $-$0.0052 & +0.0035 \\
 & 20 & 0.918 & 0.919 & 0.905 & 0.893 & 2/5 & $-$0.0083 & +0.0038 \\
 & 50 & 0.915 & 0.911 & 0.907 & 0.899 & 2/5 & $-$0.0042 & +0.0040 \\
\midrule
GF & 5 & 0.881 & 0.875 & 0.838 & 0.842 & 5/5 & +0.0000 & $-$0.0045 \\
 & 10 & 0.869 & 0.903 & 0.810 & 0.849 & 2/5 & +0.0373 & $-$0.0019 \\
 & 20 & 0.904 & 0.909 & 0.827 & 0.853 & 0/5 & +0.0254 & +0.0000 \\
 & 50 & 0.907 & 0.919 & 0.845 & 0.851 & 1/5 & +0.0035 & $-$0.0023 \\
\midrule
PB & 5 & 0.898 & 0.876 & 0.883 & 0.859 & 5/5 & +0.0000 & +0.0236 \\
 & 10 & 0.899 & 0.871 & 0.886 & 0.859 & 5/5 & +0.0000 & +0.0270 \\
 & 20 & 0.904 & 0.883 & 0.887 & 0.853 & 5/5 & +0.0000 & +0.0334 \\
 & 50 & 0.898 & 0.877 & 0.890 & 0.862 & 5/5 & +0.0000 & +0.0278 \\
\midrule
VA & 5 & 0.844 & 0.791 & 0.855 & 0.814 & 4/5 & $-$0.0060 & +0.0354 \\
 & 10 & 0.842 & 0.741 & 0.846 & 0.809 & 5/5 & +0.0000 & +0.0371 \\
 & 20 & 0.808 & 0.794 & 0.854 & 0.834 & 4/5 & $-$0.0030 & +0.0175 \\
 & 50 & 0.845 & 0.819 & 0.861 & 0.843 & 5/5 & +0.0000 & +0.0183 \\
\midrule
CW & 5 & 0.888 & 0.897 & 0.888 & 0.892 & 0/5 & +0.0047 & +0.0000 \\
 & 10 & 0.891 & 0.892 & 0.887 & 0.892 & 0/5 & +0.0047 & +0.0000 \\
 & 20 & 0.894 & 0.894 & 0.894 & 0.892 & 2/5 & $-$0.0013 & +0.0013 \\
\midrule
IRF & 5 & 0.891 & 0.909 & 0.890 & 0.905 & 0/5 & +0.0147 & +0.0000 \\
 & 10 & 0.894 & 0.907 & 0.892 & 0.905 & 0/5 & +0.0125 & +0.0000 \\
 & 20 & 0.900 & 0.911 & 0.898 & 0.905 & 0/5 & +0.0073 & +0.0000 \\
\bottomrule
\end{tabular}
}
\end{table}

\section{Adapting SAM\,3 without fine-tuning its heads}

Three further ways of using the $k$ labelled images with a frozen SAM\,3 were run on the five public datasets
(one run each). \emph{ZS-sel}: zero-shot SAM\,3 with the text prompt (from a list of nine generic prompts) and output mode (union of instance masks or semantic head) that give the best mean IoU on the support
images. \emph{EX}: the same prompt plus visual exemplars, one box token per connected foreground component of the
support masks (largest components, at most 20 in all) and the mean class token, encoded on the support images and
injected at query time. \emph{PT}: prompt tuning, a learned residual on the text embedding of the chosen prompt,
trained on the support images (horizontal flips; BCE and Dice loss on the semantic head and on the soft union of
the instance masks; 200 steps), with the learning rate selected on the tune split at $k\in\{5,10\}$ from a grid
that was extended upwards until the selected value was no longer at its edge.

Fusion was better than ZS-sel in \res{S.ZSsel.better} of \res{S.ZSsel.n} dataset$\times k$ cells and worse in
\res{S.ZSsel.worse}, better than EX in \res{S.EXsel.better} and worse in \res{S.EXsel.worse}, and better than PT in
\res{S.PT.better} and worse in \res{S.PT.worse} (Table~\ref{tab:s-sec}). Prompt tuning is therefore the strongest
of these alternatives; like fine-tuning, it was better than fusion on VegAnn for $k\leq20$ and, for $k\geq10$, on PhenoBench.

\begin{table}[h]
\centering\footnotesize
\caption{Fusion versus SAM\,3 adapted without fine-tuning its heads; in brackets Fuse minus the baseline.}
\label{tab:s-sec}
\resizebox{\textwidth}{!}{\begin{tabular}{llrrrr}
\toprule
Dataset & $k$ & Fuse & ZS-sel (Fuse$-$) & EX (Fuse$-$) & PT (Fuse$-$) \\
\midrule
RF & 1 & 0.873 & 0.865 (+0.008$^{*}$) & 0.820 (+0.053$^{*}$) & 0.844 (+0.029$^{*}$) \\
 & 5 & 0.887 & 0.868 (+0.019$^{*}$) & 0.813 (+0.074$^{*}$) & 0.884 (+0.003) \\
 & 10 & 0.891 & 0.868 (+0.023$^{*}$) & 0.815 (+0.076$^{*}$) & 0.890 (+0.001) \\
 & 20 & 0.893 & 0.868 (+0.025$^{*}$) & 0.797 (+0.096$^{*}$) & 0.893 (+0.001) \\
 & 50 & 0.899 & 0.868 (+0.031$^{*}$) & 0.699 (+0.201$^{*}$) & 0.907 ($-$0.008$^{*}$) \\
\midrule
GF & 1 & 0.826 & 0.679 (+0.148$^{*}$) & 0.630 (+0.200$^{*}$) & 0.693 (+0.134$^{*}$) \\
 & 5 & 0.842 & 0.776 (+0.066$^{*}$) & 0.562 (+0.280$^{*}$) & 0.826 (+0.016$^{*}$) \\
 & 10 & 0.849 & 0.774 (+0.076$^{*}$) & 0.555 (+0.294$^{*}$) & 0.832 (+0.017$^{*}$) \\
 & 20 & 0.853 & 0.825 (+0.028$^{*}$) & 0.555 (+0.298$^{*}$) & 0.817 (+0.035$^{*}$) \\
 & 50 & 0.851 & 0.824 (+0.027$^{*}$) & 0.668 (+0.183$^{*}$) & 0.832 (+0.018$^{*}$) \\
\midrule
PB & 1 & 0.835 & 0.847 ($-$0.013$^{*}$) & 0.764 (+0.071$^{*}$) & 0.721 (+0.113$^{*}$) \\
 & 5 & 0.859 & 0.848 (+0.011$^{*}$) & 0.739 (+0.120$^{*}$) & 0.861 ($-$0.002) \\
 & 10 & 0.859 & 0.848 (+0.012$^{*}$) & 0.730 (+0.129$^{*}$) & 0.881 ($-$0.021$^{*}$) \\
 & 20 & 0.853 & 0.849 (+0.004$^{*}$) & 0.721 (+0.133$^{*}$) & 0.876 ($-$0.022$^{*}$) \\
 & 50 & 0.862 & 0.847 (+0.015$^{*}$) & 0.607 (+0.255$^{*}$) & 0.879 ($-$0.017$^{*}$) \\
\midrule
VA & 1 & 0.586 & 0.810 ($-$0.224$^{*}$) & 0.609 ($-$0.023$^{*}$) & 0.782 ($-$0.196$^{*}$) \\
 & 5 & 0.814 & 0.819 ($-$0.006) & 0.698 (+0.115$^{*}$) & 0.838 ($-$0.024$^{*}$) \\
 & 10 & 0.809 & 0.798 (+0.010) & 0.712 (+0.096$^{*}$) & 0.831 ($-$0.022$^{*}$) \\
 & 20 & 0.834 & 0.788 (+0.046$^{*}$) & 0.682 (+0.151$^{*}$) & 0.844 ($-$0.011$^{*}$) \\
 & 50 & 0.843 & 0.823 (+0.020$^{*}$) & 0.671 (+0.172$^{*}$) & 0.844 ($-$0.001) \\
\midrule
CW & 1 & 0.890 & 0.855 (+0.036$^{*}$) & 0.782 (+0.109$^{*}$) & 0.849 (+0.041$^{*}$) \\
 & 5 & 0.892 & 0.858 (+0.034$^{*}$) & 0.781 (+0.111$^{*}$) & 0.877 (+0.015$^{*}$) \\
 & 10 & 0.892 & 0.858 (+0.034$^{*}$) & 0.775 (+0.117$^{*}$) & 0.880 (+0.012$^{*}$) \\
 & 20 & 0.892 & 0.858 (+0.033$^{*}$) & 0.767 (+0.124$^{*}$) & 0.881 (+0.010$^{*}$) \\
\bottomrule
\end{tabular}
}
\end{table}

\section{Other learners in the fusion}

The few-shot SegFormer was replaced by a U-Net~\cite{ronneberger2015unet} with a ResNet-34 encoder~\cite{he2016resnet}
and by DeepLabv3+~\cite{chen2018deeplabv3plus} with a ResNet-50 encoder, both pre-trained on ImageNet and trained with the
same data pipeline and budget as the SegFormer (640-pixel random crops and flips, 800 steps, batch 4, AdamW with
learning rates $10^{-4}$ for the encoder and $10^{-3}$ for the decoder, linear decay, cross-entropy). The SAM\,3
variant was the one chosen by agreement with the SegFormer, and the empty-support guard was not applied, so the
SegFormer column of Table~\ref{tab:s-cnn} is the fusion without the guard.

Fusing a CNN with SAM\,3 was significantly better than the CNN alone (interval above zero) in
\res{S.unetfusedvsalone.better} of \res{S.unetfusedvsalone.n} cells for U-Net and \res{S.dlv3pfusedvsalone.better}
of \res{S.dlv3pfusedvsalone.n} for DeepLabv3+, and worse in none. Compared with the
SegFormer fusion, U-Net fusion was better in \res{S.unetfusedvsseg.better} cells and worse in \res{S.unetfusedvsseg.worse},
and DeepLabv3+ fusion was better in \res{S.dlv3pfusedvsseg.better} and worse in \res{S.dlv3pfusedvsseg.worse}. The
choice of learner matters, in line with the role of learner quality in the main text, but the SegFormer was the
more reliable choice overall. U-Net and DeepLabv3+ were trained for 800 steps only.

\begin{table}[h]
\centering\footnotesize
\caption{Fusion with other learners; in brackets the fused CNN minus the SegFormer fusion.}
\label{tab:s-cnn}
\resizebox{\textwidth}{!}{\begin{tabular}{llrrrrr}
\toprule
Dataset & $k$ & Fuse (SegFormer) & U-Net & Fuse (U-Net) & DLv3+ & Fuse (DLv3+) \\
\midrule
RF & 1 & 0.873 & 0.469 & 0.562 ($-$0.310$^{*}$) & 0.475 & 0.607 ($-$0.266$^{*}$) \\
 & 5 & 0.887 & 0.744 & 0.827 ($-$0.060$^{*}$) & 0.761 & 0.854 ($-$0.033$^{*}$) \\
 & 10 & 0.891 & 0.774 & 0.853 ($-$0.037$^{*}$) & 0.788 & 0.865 ($-$0.026$^{*}$) \\
 & 20 & 0.893 & 0.821 & 0.876 ($-$0.017$^{*}$) & 0.825 & 0.878 ($-$0.015$^{*}$) \\
 & 50 & 0.899 & 0.844 & 0.885 ($-$0.014$^{*}$) & 0.852 & 0.887 ($-$0.012$^{*}$) \\
\midrule
GF & 1 & 0.561 & 0.491 & 0.562 (+0.001) & 0.451 & 0.563 (+0.002) \\
 & 5 & 0.842 & 0.752 & 0.829 ($-$0.013$^{*}$) & 0.757 & 0.838 ($-$0.004$^{*}$) \\
 & 10 & 0.849 & 0.791 & 0.846 ($-$0.003$^{*}$) & 0.797 & 0.846 ($-$0.003$^{*}$) \\
 & 20 & 0.853 & 0.811 & 0.850 ($-$0.002$^{*}$) & 0.808 & 0.850 ($-$0.003$^{*}$) \\
 & 50 & 0.851 & 0.817 & 0.847 ($-$0.003$^{*}$) & 0.824 & 0.848 ($-$0.003$^{*}$) \\
\midrule
PB & 1 & 0.665 & 0.515 & 0.641 ($-$0.025$^{*}$) & 0.515 & 0.630 ($-$0.036$^{*}$) \\
 & 5 & 0.859 & 0.857 & 0.869 (+0.010$^{*}$) & 0.816 & 0.857 ($-$0.002$^{*}$) \\
 & 10 & 0.859 & 0.862 & 0.869 (+0.009$^{*}$) & 0.825 & 0.858 ($-$0.001$^{*}$) \\
 & 20 & 0.853 & 0.862 & 0.864 (+0.010$^{*}$) & 0.823 & 0.852 ($-$0.001$^{*}$) \\
 & 50 & 0.862 & 0.866 & 0.870 (+0.008$^{*}$) & 0.826 & 0.860 ($-$0.002$^{*}$) \\
\midrule
VA & 1 & 0.586 & 0.644 & 0.676 (+0.089$^{*}$) & 0.624 & 0.675 (+0.089$^{*}$) \\
 & 5 & 0.814 & 0.700 & 0.755 ($-$0.059$^{*}$) & 0.695 & 0.756 ($-$0.058$^{*}$) \\
 & 10 & 0.809 & 0.716 & 0.787 ($-$0.022$^{*}$) & 0.713 & 0.786 ($-$0.023$^{*}$) \\
 & 20 & 0.834 & 0.739 & 0.821 ($-$0.013$^{*}$) & 0.738 & 0.817 ($-$0.017$^{*}$) \\
 & 50 & 0.843 & 0.767 & 0.830 ($-$0.013$^{*}$) & 0.773 & 0.828 ($-$0.015$^{*}$) \\
\midrule
CW & 1 & 0.890 & 0.899 & 0.905 (+0.014$^{*}$) & 0.862 & 0.881 ($-$0.009$^{*}$) \\
 & 5 & 0.892 & 0.901 & 0.906 (+0.013$^{*}$) & 0.866 & 0.883 ($-$0.010$^{*}$) \\
 & 10 & 0.892 & 0.901 & 0.905 (+0.013$^{*}$) & 0.868 & 0.883 ($-$0.009$^{*}$) \\
 & 20 & 0.892 & 0.902 & 0.905 (+0.014$^{*}$) & 0.868 & 0.882 ($-$0.009$^{*}$) \\
\bottomrule
\end{tabular}
}
\end{table}

\section{Refining the fused mask with SAM\,2 (negative result)}

The pipeline also produced two refined versions of the fused mask: SAM\,2~\cite{ravi2025sam2} prompted with the box
and mask of every connected component of the fused mask, and a gated version that uses the refined mask only where
the fused probability is uncertain, with the uncertainty threshold chosen on the support images. Neither helped
consistently (Table~\ref{tab:s-ref}): the fusion without refinement was better than the full refinement in
\res{S.Acomp.better} of \res{S.Acomp.n} cells and worse in \res{S.Acomp.worse}, and better than the gated refinement in
\res{S.RAsup.better} cells and worse in \res{S.RAsup.worse}, with differences of at most a few hundredths of IoU for the
gated version. This is why the main text uses the fusion without refinement.

\begin{table}[h]
\centering\footnotesize
\caption{SAM\,2 refinement of the fused mask; in brackets the refined mask minus the fusion. Fuse is the fusion
without the empty-support guard, so at $k=1$ on GF and PB it differs from Table~2.}
\label{tab:s-ref}
\resizebox{\textwidth}{!}{\begin{tabular}{llrrr}
\toprule
Dataset & $k$ & Fuse & + SAM\,2 refinement ($-$Fuse) & + gated refinement ($-$Fuse) \\
\midrule
RF & 1 & 0.873 & 0.878 (+0.006$^{*}$) & 0.875 (+0.003$^{*}$) \\
 & 5 & 0.887 & 0.888 (+0.001$^{*}$) & 0.888 (+0.001$^{*}$) \\
 & 10 & 0.891 & 0.892 (+0.001$^{*}$) & 0.891 (+0.000$^{*}$) \\
 & 20 & 0.893 & 0.893 ($-$0.000) & 0.893 ($-$0.000) \\
 & 50 & 0.899 & 0.899 ($-$0.000) & 0.899 ($-$0.000) \\
\midrule
GF & 1 & 0.561 & 0.557 ($-$0.004$^{*}$) & 0.558 ($-$0.003$^{*}$) \\
 & 5 & 0.842 & 0.844 (+0.002$^{*}$) & 0.846 (+0.004$^{*}$) \\
 & 10 & 0.849 & 0.848 ($-$0.002$^{*}$) & 0.849 (+0.000) \\
 & 20 & 0.853 & 0.849 ($-$0.004$^{*}$) & 0.851 ($-$0.002$^{*}$) \\
 & 50 & 0.851 & 0.846 ($-$0.005$^{*}$) & 0.848 ($-$0.003$^{*}$) \\
\midrule
PB & 1 & 0.665 & 0.664 ($-$0.001$^{*}$) & 0.669 (+0.003$^{*}$) \\
 & 5 & 0.859 & 0.848 ($-$0.011$^{*}$) & 0.860 (+0.001$^{*}$) \\
 & 10 & 0.859 & 0.849 ($-$0.011$^{*}$) & 0.860 (+0.001$^{*}$) \\
 & 20 & 0.853 & 0.843 ($-$0.011$^{*}$) & 0.852 ($-$0.002$^{*}$) \\
 & 50 & 0.862 & 0.850 ($-$0.012$^{*}$) & 0.861 ($-$0.001$^{*}$) \\
\midrule
VA & 1 & 0.586 & 0.581 ($-$0.005) & 0.604 (+0.018$^{*}$) \\
 & 5 & 0.814 & 0.789 ($-$0.024$^{*}$) & 0.814 (+0.001$^{*}$) \\
 & 10 & 0.809 & 0.777 ($-$0.031$^{*}$) & 0.810 (+0.001) \\
 & 20 & 0.834 & 0.802 ($-$0.032$^{*}$) & 0.833 ($-$0.000) \\
 & 50 & 0.843 & 0.810 ($-$0.033$^{*}$) & 0.846 (+0.003$^{*}$) \\
\midrule
CW & 1 & 0.890 & 0.836 ($-$0.054$^{*}$) & 0.887 ($-$0.003$^{*}$) \\
 & 5 & 0.892 & 0.837 ($-$0.056$^{*}$) & 0.890 ($-$0.002$^{*}$) \\
 & 10 & 0.892 & 0.837 ($-$0.056$^{*}$) & 0.891 ($-$0.001$^{*}$) \\
 & 20 & 0.892 & 0.837 ($-$0.055$^{*}$) & 0.890 ($-$0.002$^{*}$) \\
\bottomrule
\end{tabular}
}
\end{table}

\section{Explanatory analyses per dataset and support size}

Table~\ref{tab:s-h} lists, for the SegFormer learner, the quantities behind the variant-choice and error
analyses: the learner's mean IoU on the
unlabelled tune images used for the variant choice (computed with their labels, for analysis only), Kendall's
$\tau$ between agreement and true IoU across the SAM\,3 variants, the regret of the agreement choice, the fraction
of disagreement pixels that the fusion resolves correctly, and the share of the fused error inside the boundary
band.

\begin{table}[h]
\centering\footnotesize
\caption{Variant-choice and error analyses per dataset and support size (SegFormer learner, five public datasets).}
\label{tab:s-h}
\resizebox{\textwidth}{!}{\begin{tabular}{llrrrrr}
\toprule
Dataset & $k$ & Learner IoU (tune) & $\tau$ & Regret & Resolved & Boundary share \\
\midrule
RF & 1 & 0.808 & +0.93 & 0.000 & 0.73 & 0.18 \\
 & 5 & 0.876 & +0.99 & 0.000 & 0.71 & 0.18 \\
 & 10 & 0.884 & +0.99 & 0.000 & 0.72 & 0.19 \\
 & 20 & 0.890 & +0.99 & 0.000 & 0.71 & 0.19 \\
 & 50 & 0.904 & +0.99 & 0.000 & 0.72 & 0.20 \\
\midrule
GF & 1 & 0.562 & +0.60 & 0.318 & 0.46 & 0.44 \\
 & 5 & 0.890 & +0.95 & 0.003 & 0.67 & 0.77 \\
 & 10 & 0.901 & +0.95 & 0.000 & 0.70 & 0.83 \\
 & 20 & 0.908 & +0.95 & 0.003 & 0.70 & 0.83 \\
 & 50 & 0.917 & +0.96 & 0.002 & 0.66 & 0.77 \\
\midrule
PB & 1 & 0.587 & +0.42 & 0.184 & 0.74 & 0.74 \\
 & 5 & 0.843 & +0.71 & 0.000 & 0.66 & 0.94 \\
 & 10 & 0.847 & +0.73 & 0.000 & 0.66 & 0.94 \\
 & 20 & 0.847 & +0.73 & 0.006 & 0.66 & 0.94 \\
 & 50 & 0.850 & +0.74 & 0.000 & 0.67 & 0.95 \\
\midrule
VA & 1 & 0.498 & +0.75 & 0.049 & 0.26 & 0.21 \\
 & 5 & 0.744 & +0.90 & 0.021 & 0.59 & 0.52 \\
 & 10 & 0.752 & +0.90 & 0.024 & 0.54 & 0.51 \\
 & 20 & 0.785 & +0.93 & 0.005 & 0.63 & 0.61 \\
 & 50 & 0.820 & +0.96 & 0.005 & 0.63 & 0.67 \\
\midrule
CW & 1 & 0.880 & +0.83 & 0.017 & 0.68 & 0.98 \\
 & 5 & 0.882 & +0.82 & 0.018 & 0.68 & 0.98 \\
 & 10 & 0.884 & +0.83 & 0.017 & 0.68 & 0.98 \\
 & 20 & 0.882 & +0.83 & 0.010 & 0.68 & 0.98 \\
\bottomrule
\end{tabular}
}
\end{table}

\section{Sensitivity analyses}\label{sec:s-sens}

Table~\ref{tab:s-sens} repeats the comparison of Table~2 under four changes. \emph{No guard}: fusion without the
post-hoc empty-support guard. \emph{Guard for both}: fine-tuning also falls back to zero-shot SAM\,3 at the tune
variant when the support foreground is below the guard threshold. \emph{Non-empty refs}: only eval images whose reference mask is
not empty (GrowliFlower and VegAnn are the only datasets with such images). \emph{Draws}: the number of draws in which
fusion is above fine-tuning (mean of the three FT runs) and the standard deviation of that difference over draws;
the intervals of the main text do not include this source of variation.

\begin{table}[h]
\centering\footnotesize
\caption{Fuse$-$FT under alternative analysis choices (robustness label in brackets) and at the level of draws.}
\label{tab:s-sens}
\resizebox{\textwidth}{!}{\begin{tabular}{llrrrrcr}
\toprule
Dataset & $k$ & Fuse$-$FT (main) & no guard & guard for both & non-empty refs & draws Fuse$>$FT & SD over draws \\
\midrule
RF & 1 & $-$0.001 (ns) & $-$0.001 (ns) & $-$0.001 (ns) & -- & 2/5 & 0.017 \\
 & 5 & $-$0.000 (ns) & $-$0.000 (ns) & $-$0.000 (ns) & -- & 2/5 & 0.010 \\
 & 10 & $-$0.008 ($-$) & $-$0.008 ($-$) & $-$0.008 ($-$) & -- & 0/5 & 0.005 \\
 & 20 & $-$0.012 ($-$) & $-$0.012 ($-$) & $-$0.012 ($-$) & -- & 0/5 & 0.002 \\
 & 50 & $-$0.007 (var) & $-$0.007 (var) & $-$0.007 (var) & -- & 0/5 & 0.004 \\
\midrule
GF & 1 & +0.151 ($+$) & $-$0.115 ($-$) & +0.055 ($+$) & +0.070 ($+$) & 5/5 & 0.162 \\
 & 5 & +0.003 (ns) & +0.003 (ns) & +0.003 (ns) & $-$0.003 (ns) & 4/5 & 0.005 \\
 & 10 & +0.057 ($+$) & +0.057 ($+$) & +0.057 ($+$) & +0.023 (var) & 4/5 & 0.048 \\
 & 20 & +0.021 ($+$) & +0.021 ($+$) & +0.021 ($+$) & +0.025 (var) & 5/5 & 0.019 \\
 & 50 & $-$0.003 (ns) & $-$0.003 (ns) & $-$0.003 (ns) & $-$0.007 (var) & 3/5 & 0.008 \\
\midrule
PB & 1 & $-$0.029 ($-$) & $-$0.198 ($-$) & $-$0.025 ($-$) & -- & 0/5 & 0.020 \\
 & 5 & $-$0.022 ($-$) & $-$0.022 ($-$) & $-$0.022 ($-$) & -- & 0/5 & 0.005 \\
 & 10 & $-$0.024 ($-$) & $-$0.024 ($-$) & $-$0.024 ($-$) & -- & 0/5 & 0.003 \\
 & 20 & $-$0.031 ($-$) & $-$0.031 ($-$) & $-$0.031 ($-$) & -- & 0/5 & 0.016 \\
 & 50 & $-$0.028 ($-$) & $-$0.028 ($-$) & $-$0.028 ($-$) & -- & 0/5 & 0.002 \\
\midrule
VA & 1 & $-$0.214 ($-$) & $-$0.214 ($-$) & $-$0.214 ($-$) & $-$0.224 ($-$) & 0/5 & 0.132 \\
 & 5 & $-$0.041 ($-$) & $-$0.041 ($-$) & $-$0.041 ($-$) & $-$0.041 ($-$) & 0/5 & 0.031 \\
 & 10 & $-$0.038 ($-$) & $-$0.038 ($-$) & $-$0.038 ($-$) & $-$0.033 ($-$) & 0/5 & 0.025 \\
 & 20 & $-$0.021 ($-$) & $-$0.021 ($-$) & $-$0.021 ($-$) & $-$0.020 ($-$) & 0/5 & 0.003 \\
 & 50 & $-$0.018 ($-$) & $-$0.018 ($-$) & $-$0.018 ($-$) & $-$0.011 ($-$) & 0/5 & 0.006 \\
\midrule
CW & 1 & +0.024 ($+$) & +0.024 ($+$) & +0.024 ($+$) & -- & 5/5 & 0.003 \\
 & 5 & +0.006 ($+$) & +0.006 ($+$) & +0.006 ($+$) & -- & 5/5 & 0.003 \\
 & 10 & +0.004 (var) & +0.004 (var) & +0.004 (var) & -- & 4/5 & 0.004 \\
 & 20 & $-$0.003 ($-$) & $-$0.003 ($-$) & $-$0.003 ($-$) & -- & 0/5 & 0.002 \\
\midrule
IRF & 1 & +0.020 ($+$) & +0.020 ($+$) & +0.020 ($+$) & -- & 5/5 & 0.007 \\
 & 5 & +0.015 ($+$) & +0.015 ($+$) & +0.015 ($+$) & -- & 5/5 & 0.002 \\
 & 10 & +0.011 ($+$) & +0.011 ($+$) & +0.011 ($+$) & -- & 5/5 & 0.003 \\
 & 20 & +0.009 ($+$) & +0.009 ($+$) & +0.009 ($+$) & -- & 5/5 & 0.002 \\
\bottomrule
\end{tabular}
}
\end{table}

\section{Draws as a second sampling level, and the learner against both routes}\label{sec:s-hier}

The intervals of the main text resample eval images for the five draws of each cell. Table~\ref{tab:s-hier} gives
the robustness label when the draws are also resampled (draws first, then images; on IRF bed blocks instead of
single images), with the same three-run rule. The column L$-$FT compares the few-shot SegFormer alone with fine-tuning
(per-$k$ learning rate, three runs, image-level bootstrap).

The last column is a post-hoc comparison of the fusion (with the guard) with the few-shot SegFormer alone, on the same draws
and with one training run of the SegFormer. The interval of the difference is above zero in \res{FL.better} of \res{FL.n} cells,
includes zero in \res{FL.ns} (\res{FL.nscells}) and is below zero in \res{FL.worse}. Without the guard the counts are the same
(\res{FL.ng.better}, \res{FL.ng.ns} and \res{FL.ng.worse}), but in the two cells where the guard fires the gain is smaller: \res{FL.ng.GF.1} instead of
\res{FL.GF.1} on GF at $k=1$, and \res{FL.ng.PB.1} instead of \res{FL.PB.1} on PB at $k=1$.

\begin{table}[h]
\centering\footnotesize
\caption{Robustness labels with draws as a second sampling level, and the learner alone (L) against fine-tuning and against the fusion.
Fuse$-$L: post-hoc; in brackets the sign of the difference if its 95\% interval over images excludes zero, otherwise ns.}
\label{tab:s-hier}
\resizebox{0.95\textwidth}{!}{\begin{tabular}{llccrr}
\toprule
Dataset & $k$ & Fuse vs FT (main) & Fuse vs FT (draws $\times$ images) & L$-$FT & Fuse$-$L \\
\midrule
RF & 1 & ns & ns & $-$0.075 ($-$) & +0.074 ($+$) \\
 & 5 & ns & ns & $-$0.026 ($-$) & +0.026 ($+$) \\
 & 10 & $-$ & $-$ & $-$0.029 ($-$) & +0.020 ($+$) \\
 & 20 & $-$ & $-$ & $-$0.026 ($-$) & +0.014 ($+$) \\
 & 50 & var & var & $-$0.016 ($-$) & +0.009 ($+$) \\
\midrule
GF & 1 & $+$ & $+$ & $-$0.140 ($-$) & +0.291 ($+$) \\
 & 5 & ns & ns & $-$0.010 (ns) & +0.014 (ns) \\
 & 10 & $+$ & var & +0.044 ($+$) & +0.013 (ns) \\
 & 20 & $+$ & var & +0.011 (ns) & +0.010 (ns) \\
 & 50 & ns & ns & $-$0.010 (ns) & +0.007 (ns) \\
\midrule
PB & 1 & $-$ & $-$ & $-$0.291 ($-$) & +0.262 ($+$) \\
 & 5 & $-$ & $-$ & $-$0.056 ($-$) & +0.034 ($+$) \\
 & 10 & $-$ & $-$ & $-$0.055 ($-$) & +0.032 ($+$) \\
 & 20 & $-$ & $-$ & $-$0.056 ($-$) & +0.025 ($+$) \\
 & 50 & $-$ & $-$ & $-$0.058 ($-$) & +0.031 ($+$) \\
\midrule
VA & 1 & $-$ & $-$ & $-$0.276 ($-$) & +0.062 ($+$) \\
 & 5 & $-$ & $-$ & $-$0.070 ($-$) & +0.030 ($+$) \\
 & 10 & $-$ & $-$ & $-$0.050 ($-$) & +0.012 ($+$) \\
 & 20 & $-$ & $-$ & $-$0.043 ($-$) & +0.022 ($+$) \\
 & 50 & $-$ & $-$ & $-$0.028 ($-$) & +0.011 ($+$) \\
\midrule
CW & 1 & $+$ & $+$ & +0.013 ($+$) & +0.011 ($+$) \\
 & 5 & $+$ & $+$ & $-$0.005 (var) & +0.011 ($+$) \\
 & 10 & var & ns & $-$0.006 ($-$) & +0.010 ($+$) \\
 & 20 & $-$ & ns & $-$0.012 ($-$) & +0.009 ($+$) \\
\midrule
IRF & 1 & $+$ & $+$ & +0.010 ($+$) & +0.010 ($+$) \\
 & 5 & $+$ & $+$ & +0.011 ($+$) & +0.003 ($+$) \\
 & 10 & $+$ & $+$ & +0.010 ($+$) & +0.001 (ns) \\
 & 20 & $+$ & $+$ & +0.009 ($+$) & +0.000 (ns) \\
\bottomrule
\end{tabular}
}
\end{table}

\section{Analyses run but not reported in detail}

\emph{Label-free safe fusion.} Before the guard, we specified two rules that fall back to zero-shot SAM\,3 when the
agreement between learner and SAM\,3 on unlabelled images is low, with the threshold set leave-one-dataset-out on
the tune split. On RF, GF, PB and CWFID the agreement was above the threshold in every draw, so the rules never
changed the fusion; on VegAnn at $k=1$ they improved the fusion only in part and stayed below zero-shot SAM\,3, and at
$k=10$ and $k=20$ they fell back where fusion was better. Agreement is therefore not a usable deployment-time
indicator of when to trust the fusion (see also the
label-free proxy in Section~4.4).

\emph{Change to the cross-validation script.} The order of the steps in the cross-validation script of the decision rule was changed after the first CWFID draws
(all fold learners first, then the SAM\,3 fine-tuning). The recipe did not change, but the random-number stream before fine-tuning differs between the
first CWFID draws ($k=5$ and $k=10$) and all later draws.

\emph{Exploratory baselines during development.} During the development of the fusion we also evaluated a PerSAM-style one-shot
prompt, linear probes on SAM\,2 and DINOv2 features, and GroundingDINO boxes refined by SAM\,2, on the eval splits of
some of the public datasets. These runs informed the design of the fusion and are not part of the planned comparison.

\section{Post-hoc analyses}

\emph{Four-way rule.} After interim results of the two-way rule had been seen, we added a rule, specified before its own results were
computed, that chooses by support cross-validation among FT, Fuse, FT+L and zero-shot SAM\,3. Over the \res{S.4way.n} draws of the
primary pool it was not better than the planned two-way rule (difference \res{S.4way.rule2} [\res{S.4way.rule2lo},
\res{S.4way.rule2hi}]) nor than always fine-tuning (\res{S.4way.ft} [\res{S.4way.ftlo}, \res{S.4way.fthi}]); its regret was
\res{S.4way.regret}, against \res{S.4way.regftl} for always using FT+L. Zero-shot SAM\,3 was picked in
\res{S.4way.picks3} draws but was the best option in \res{S.4way.bests3}; FT+L was the best option in \res{S.4way.bestftl}.

\emph{Fine-tuning with learning rates chosen on eval.} Before the per-$k$ selection was planned, a stress test, specified before it was computed, chose the FT configuration on the eval split itself, which is biased in favour of FT.
It used one FT run per configuration of the first grid that had been run on eval: ten configurations on RF and
CWFID, and eight on GF and VegAnn, where the learning rate $10^{-4}$ was not run on eval (PhenoBench has no eval grid).
\emph{Oracle-$k$} is the configuration with the best eval mean at that $k$; \emph{oracle-draw} is the best
configuration per draw and is more biased. Table~\ref{tab:s-oracle} compares the fusion with both, with the same paired
image bootstrap as the main text. The interpretation was fixed in advance: where the fusion is not significantly
better than oracle-$k$, its advantage depends on the FT learning-rate choice. Of the \res{Oracle.wins.n} robust fusion
wins of the main text on these datasets, \res{Oracle.kept.n} stay significant against oracle-$k$
(\res{Oracle.kept.list}); \res{Oracle.lost.list} does not. Against oracle-draw, \res{Oracle.draw.kept.list} stay
significant. The test also showed that the single learning rate was unsuitable at $k=1$ on RF, where much smaller
learning rates were better, and led to the per-$k$ selection on tune that is the primary FT protocol of the main text. Because it selects on eval data, it is not used for any other conclusion.

\begin{table}[h]
\centering\footnotesize
\caption{Post-hoc stress test: fusion against fine-tuning with the configuration chosen on the eval split. FT (tune):
the FT of the main text (per-$k$ pick on tune, mean of three runs); oracle config: learning rate and output mode
chosen by oracle-$k$; FT columns of the oracles: one run. $^{*}$: 95\% interval excludes zero.}
\label{tab:s-oracle}
\resizebox{\textwidth}{!}{\begin{tabular}{llrrcrrrr}
\toprule
Dataset & $k$ & Fuse & FT (tune) & oracle config & FT (oracle-$k$) & Fuse$-$oracle-$k$ & FT (oracle-draw) & Fuse$-$oracle-draw \\
\midrule
RF & 1 & 0.873 & 0.874 & 1e-6\,S & 0.875 & $-$0.003 & 0.879 & $-$0.007$^{*}$ \\
 & 5 & 0.887 & 0.887 & 3e-6\,S & 0.888 & $-$0.001 & 0.892 & $-$0.005$^{*}$ \\
 & 10 & 0.891 & 0.899 & 3e-5\,S & 0.902 & $-$0.011$^{*}$ & 0.906 & $-$0.015$^{*}$ \\
 & 20 & 0.893 & 0.905 & 1e-5\,S & 0.905 & $-$0.012$^{*}$ & 0.908 & $-$0.015$^{*}$ \\
 & 50 & 0.899 & 0.906 & 3e-5\,I & 0.912 & $-$0.013$^{*}$ & 0.914 & $-$0.015$^{*}$ \\
\midrule
GF & 1 & 0.826 & 0.676 & 3e-6\,I & 0.687 & +0.139$^{*}$ & 0.738 & +0.089$^{*}$ \\
 & 5 & 0.842 & 0.839 & 3e-6\,I & 0.839 & +0.003 & 0.843 & $-$0.001 \\
 & 10 & 0.849 & 0.792 & 1e-6\,I & 0.834 & +0.015 & 0.844 & +0.005 \\
 & 20 & 0.853 & 0.832 & 1e-6\,I & 0.836 & +0.017$^{*}$ & 0.846 & +0.006 \\
 & 50 & 0.851 & 0.854 & 3e-5\,S & 0.854 & $-$0.004 & 0.858 & $-$0.007 \\
\midrule
VA & 1 & 0.586 & 0.800 & 3e-6\,S & 0.801 & $-$0.215$^{*}$ & 0.806 & $-$0.220$^{*}$ \\
 & 5 & 0.814 & 0.854 & 1e-5\,I & 0.855 & $-$0.041$^{*}$ & 0.859 & $-$0.045$^{*}$ \\
 & 10 & 0.809 & 0.847 & 3e-6\,I & 0.853 & $-$0.045$^{*}$ & 0.854 & $-$0.046$^{*}$ \\
 & 20 & 0.834 & 0.855 & 1e-5\,I & 0.855 & $-$0.021$^{*}$ & 0.859 & $-$0.025$^{*}$ \\
 & 50 & 0.843 & 0.861 & 1e-5\,I & 0.859 & $-$0.016$^{*}$ & 0.862 & $-$0.019$^{*}$ \\
\midrule
CW & 1 & 0.890 & 0.866 & 1e-4\,S & 0.870 & +0.021$^{*}$ & 0.871 & +0.019$^{*}$ \\
 & 5 & 0.892 & 0.886 & 3e-5\,S & 0.887 & +0.005$^{*}$ & 0.888 & +0.004$^{*}$ \\
 & 10 & 0.892 & 0.889 & 1e-4\,S & 0.888 & +0.004 & 0.888 & +0.004 \\
 & 20 & 0.892 & 0.894 & 1e-4\,S & 0.893 & $-$0.002 & 0.894 & $-$0.002 \\
\bottomrule
\end{tabular}
}
\end{table}

\section{Training steps of the small network}\label{sec:s-steps}

The small network of the main text is trained for 800 steps, a fixed value that was not tuned. After its control network with
1600 steps in the test of Section~\ref{sec:s-ts} had scored higher than the 800-step one on PB, we repeated the training with
1600 steps in all \res{R3.all.n} cells (five draws), and with 3200 steps in the \res{ST3.n} cells with $k\geq5$ (the first three draws). Everything
else in the recipe is unchanged. The SAM\,3 variant of the fusion is chosen again by agreement with the longer-trained
network. FT is the per-$k$ FT of the main text (three runs), and the robustness labels follow the same rule. The analysis was
fixed before any of these results existed, except the PB results named in Table~\ref{tab:s-time}, and 800 steps remain the
setting of the main text.

\emph{1600 steps, five draws.} Table~\ref{tab:s-steps5} gives all cells. For $k\geq5$, \res{ST5.changed} of \res{ST5.n} labels
changed: CWFID at $k=10$ (\res{ST5.CW.10.800} to \res{ST5.CW.10.1600}) and at $k=20$ (\res{ST5.CW.20.800} to \res{ST5.CW.20.1600}).

\emph{$k=1$.} At $k=1$ the results vary strongly between support draws, so they are reported separately. With 1600 steps the
label changed on RF only, from ns to $-$ (\res{ST5.RF.1.800} to \res{ST5.RF.1.1600}). On PhenoBench the small network lost
\res{ST1.PB.dL} on average, almost entirely in one of the five draws. The intervals cover the evaluation images and not
the variation between draws. 3200 steps were not run at $k=1$.

\emph{800, 1600 and 3200 steps, three draws.} Table~\ref{tab:s-steps3} compares the three step counts on the same draws. The
last columns use the step count selected per dataset and $k$ on tune, with the rule used for the FT configuration (the first
three draws, up to a hundred labelled non-support tune images, highest mean IoU of the small network, ties to fewer steps); the same step
count is used for L and Fuse. 800 steps were selected in \res{ST3.nsel.800} cells, 1600 in \res{ST3.nsel.1600} and 3200, the
edge of the grid, in \res{ST3.nsel.3200}. With the selected steps the labels were \res{ST3.sel.fuse} $+$, \res{ST3.sel.ft} $-$,
\res{ST3.sel.var} var and \res{ST3.sel.ns} ns, against \res{ST3.800.fuse}, \res{ST3.800.ft}, \res{ST3.800.var} and
\res{ST3.800.ns} with 800 steps. With 3200 steps in every cell they were \res{ST3.3200.fuse}, \res{ST3.3200.ft},
\res{ST3.3200.var} and \res{ST3.3200.ns}; VegAnn at $k=50$ then also changed, from $-$ to var. On CWFID at $k=20$ the difference with the selected steps is
small, with a lowest interval bound of \res{ST3.CW.20.lo} over the three FT runs, and rests on \res{CW.neval} evaluation images. The fusion was worse at 3200 than at 800 steps in
\res{ST3.worseFuse} (95\% interval below zero). The 800-step labels on three draws differ in some cells from the five-draw
labels of the main text.

\begin{table}[h]
\centering\footnotesize
\caption{Small network trained for 800 and 1600 steps, five draws: mean IoU of the learner (L) and the fusion, paired
differences with 95\% intervals over images, and Fuse$-$FT with its robustness label in brackets.}
\label{tab:s-steps5}
\resizebox{\textwidth}{!}{\begin{tabular}{llrrrrrrrr}
\toprule
& & \multicolumn{2}{c}{L} & \multicolumn{2}{c}{Fuse} & \multicolumn{2}{c}{1600 minus 800 steps} & \multicolumn{2}{c}{Fuse$-$FT} \\
Dataset & $k$ & 800 & 1600 & 800 & 1600 & L & Fuse & 800 & 1600 \\
\midrule
RF & 1 & 0.799 & 0.795 & 0.873 & 0.867 & $-$0.004 {\scriptsize[$-$0.005, $-$0.003]} & $-$0.005 {\scriptsize[$-$0.006, $-$0.004]} & $-$0.001 (ns) & $-$0.007 ($-$) \\
 & 5 & 0.861 & 0.861 & 0.887 & 0.887 & +0.000 {\scriptsize[$-$0.001, +0.001]} & $-$0.001 {\scriptsize[$-$0.001, +0.000]} & $-$0.000 (ns) & $-$0.001 (ns) \\
 & 10 & 0.871 & 0.871 & 0.891 & 0.890 & +0.001 {\scriptsize[$-$0.000, +0.002]} & $-$0.001 {\scriptsize[$-$0.001, +0.000]} & $-$0.008 ($-$) & $-$0.009 ($-$) \\
 & 20 & 0.879 & 0.877 & 0.893 & 0.892 & $-$0.002 {\scriptsize[$-$0.003, $-$0.001]} & $-$0.001 {\scriptsize[$-$0.001, $-$0.000]} & $-$0.012 ($-$) & $-$0.013 ($-$) \\
 & 50 & 0.890 & 0.893 & 0.899 & 0.901 & +0.003 {\scriptsize[+0.002, +0.004]} & +0.002 {\scriptsize[+0.001, +0.003]} & $-$0.007 (var) & $-$0.005 (var) \\
\midrule
GF & 1 & 0.536 & 0.528 & 0.826 & 0.824 & $-$0.008 {\scriptsize[$-$0.013, $-$0.004]} & $-$0.003 {\scriptsize[$-$0.007, +0.001]} & +0.151 ($+$) & +0.148 ($+$) \\
 & 5 & 0.829 & 0.834 & 0.842 & 0.843 & +0.005 {\scriptsize[$-$0.003, +0.011]} & +0.001 {\scriptsize[$-$0.002, +0.003]} & +0.003 (ns) & +0.004 (ns) \\
 & 10 & 0.836 & 0.835 & 0.849 & 0.852 & $-$0.001 {\scriptsize[$-$0.007, +0.004]} & +0.003 {\scriptsize[+0.001, +0.005]} & +0.057 ($+$) & +0.060 ($+$) \\
 & 20 & 0.842 & 0.838 & 0.853 & 0.852 & $-$0.004 {\scriptsize[$-$0.010, +0.001]} & $-$0.001 {\scriptsize[$-$0.004, +0.002]} & +0.021 ($+$) & +0.020 ($+$) \\
 & 50 & 0.843 & 0.846 & 0.851 & 0.853 & +0.002 {\scriptsize[$-$0.000, +0.005]} & +0.002 {\scriptsize[+0.002, +0.002]} & $-$0.003 (ns) & $-$0.001 (ns) \\
\midrule
PB & 1 & 0.572 & 0.532 & 0.835 & 0.809 & $-$0.040 {\scriptsize[$-$0.044, $-$0.037]} & $-$0.025 {\scriptsize[$-$0.029, $-$0.022]} & $-$0.029 ($-$) & $-$0.054 ($-$) \\
 & 5 & 0.825 & 0.846 & 0.859 & 0.864 & +0.021 {\scriptsize[+0.020, +0.023]} & +0.005 {\scriptsize[+0.004, +0.006]} & $-$0.022 ($-$) & $-$0.017 ($-$) \\
 & 10 & 0.828 & 0.857 & 0.859 & 0.866 & +0.029 {\scriptsize[+0.026, +0.033]} & +0.007 {\scriptsize[+0.006, +0.007]} & $-$0.024 ($-$) & $-$0.017 ($-$) \\
 & 20 & 0.828 & 0.855 & 0.853 & 0.866 & +0.026 {\scriptsize[+0.024, +0.029]} & +0.013 {\scriptsize[+0.011, +0.015]} & $-$0.031 ($-$) & $-$0.018 ($-$) \\
 & 50 & 0.831 & 0.859 & 0.862 & 0.868 & +0.028 {\scriptsize[+0.025, +0.031]} & +0.006 {\scriptsize[+0.006, +0.007]} & $-$0.028 ($-$) & $-$0.021 ($-$) \\
\midrule
VA & 1 & 0.524 & 0.528 & 0.586 & 0.590 & +0.004 {\scriptsize[+0.003, +0.006]} & +0.004 {\scriptsize[+0.001, +0.007]} & $-$0.214 ($-$) & $-$0.210 ($-$) \\
 & 5 & 0.784 & 0.780 & 0.814 & 0.807 & $-$0.004 {\scriptsize[$-$0.006, $-$0.002]} & $-$0.007 {\scriptsize[$-$0.009, $-$0.005]} & $-$0.041 ($-$) & $-$0.048 ($-$) \\
 & 10 & 0.796 & 0.792 & 0.809 & 0.807 & $-$0.004 {\scriptsize[$-$0.006, $-$0.001]} & $-$0.002 {\scriptsize[$-$0.004, +0.000]} & $-$0.038 ($-$) & $-$0.040 ($-$) \\
 & 20 & 0.812 & 0.815 & 0.834 & 0.837 & +0.003 {\scriptsize[$-$0.000, +0.006]} & +0.003 {\scriptsize[+0.001, +0.005]} & $-$0.021 ($-$) & $-$0.018 ($-$) \\
 & 50 & 0.832 & 0.836 & 0.843 & 0.846 & +0.004 {\scriptsize[+0.001, +0.007]} & +0.003 {\scriptsize[$-$0.000, +0.005]} & $-$0.018 ($-$) & $-$0.015 ($-$) \\
\midrule
CW & 1 & 0.879 & 0.884 & 0.890 & 0.894 & +0.004 {\scriptsize[+0.003, +0.005]} & +0.004 {\scriptsize[+0.003, +0.005]} & +0.024 ($+$) & +0.028 ($+$) \\
 & 5 & 0.882 & 0.886 & 0.892 & 0.896 & +0.005 {\scriptsize[+0.004, +0.005]} & +0.004 {\scriptsize[+0.003, +0.004]} & +0.006 ($+$) & +0.010 ($+$) \\
 & 10 & 0.882 & 0.887 & 0.892 & 0.896 & +0.004 {\scriptsize[+0.004, +0.005]} & +0.003 {\scriptsize[+0.003, +0.004]} & +0.004 (var) & +0.007 ($+$) \\
 & 20 & 0.882 & 0.887 & 0.892 & 0.896 & +0.005 {\scriptsize[+0.004, +0.005]} & +0.004 {\scriptsize[+0.003, +0.005]} & $-$0.003 ($-$) & +0.002 (ns) \\
\midrule
IRF & 1 & 0.887 & 0.890 & 0.897 & 0.900 & +0.003 {\scriptsize[+0.002, +0.004]} & +0.002 {\scriptsize[+0.002, +0.003]} & +0.020 ($+$) & +0.023 ($+$) \\
 & 5 & 0.902 & 0.907 & 0.905 & 0.910 & +0.005 {\scriptsize[+0.005, +0.006]} & +0.005 {\scriptsize[+0.005, +0.006]} & +0.015 ($+$) & +0.020 ($+$) \\
 & 10 & 0.904 & 0.910 & 0.905 & 0.911 & +0.006 {\scriptsize[+0.005, +0.007]} & +0.006 {\scriptsize[+0.005, +0.006]} & +0.011 ($+$) & +0.017 ($+$) \\
 & 20 & 0.905 & 0.912 & 0.905 & 0.911 & +0.007 {\scriptsize[+0.006, +0.008]} & +0.006 {\scriptsize[+0.005, +0.007]} & +0.009 ($+$) & +0.015 ($+$) \\
\bottomrule
\end{tabular}
}
\end{table}

\begin{table}[h]
\centering\footnotesize
\caption{Small network trained for 800, 1600 and 3200 steps, three draws ($k\geq5$): mean IoU of the learner (L), the fusion
and FT, Fuse$-$FT with its robustness label in brackets, and the same with the step count selected on tune.}
\label{tab:s-steps3}
\resizebox{\textwidth}{!}{\begin{tabular}{llrrrrrrrrrrrr}
\toprule
& & \multicolumn{3}{c}{L} & \multicolumn{3}{c}{Fuse} & & \multicolumn{3}{c}{Fuse$-$FT} & \multicolumn{2}{c}{Selected on tune} \\
Dataset & $k$ & 800 & 1600 & 3200 & 800 & 1600 & 3200 & FT & 800 & 1600 & 3200 & steps & Fuse$-$FT \\
\midrule
RF & 5 & 0.861 & 0.863 & 0.863 & 0.885 & 0.885 & 0.883 & 0.888 & $-$0.002 (var) & $-$0.003 (var) & $-$0.005 (var) & 800 & $-$0.002 (var) \\
 & 10 & 0.877 & 0.879 & 0.878 & 0.894 & 0.894 & 0.892 & 0.902 & $-$0.007 ($-$) & $-$0.007 ($-$) & $-$0.010 ($-$) & 1600 & $-$0.007 ($-$) \\
 & 20 & 0.879 & 0.878 & 0.877 & 0.893 & 0.892 & 0.892 & 0.905 & $-$0.011 ($-$) & $-$0.012 ($-$) & $-$0.013 ($-$) & 1600 & $-$0.012 ($-$) \\
 & 50 & 0.891 & 0.893 & 0.894 & 0.899 & 0.901 & 0.902 & 0.909 & $-$0.010 ($-$) & $-$0.008 (var) & $-$0.007 (var) & 3200 & $-$0.007 (var) \\
\midrule
GF & 5 & 0.830 & 0.837 & 0.833 & 0.844 & 0.847 & 0.847 & 0.841 & +0.003 (ns) & +0.006 (ns) & +0.006 (ns) & 1600 & +0.006 (ns) \\
 & 10 & 0.834 & 0.834 & 0.835 & 0.847 & 0.852 & 0.852 & 0.821 & +0.026 (var) & +0.031 (var) & +0.031 (var) & 3200 & +0.031 (var) \\
 & 20 & 0.844 & 0.840 & 0.839 & 0.852 & 0.853 & 0.854 & 0.836 & +0.015 (var) & +0.016 (var) & +0.017 (var) & 1600 & +0.016 (var) \\
 & 50 & 0.844 & 0.846 & 0.848 & 0.853 & 0.855 & 0.854 & 0.853 & +0.000 (ns) & +0.002 (ns) & +0.001 (ns) & 1600 & +0.002 (ns) \\
\midrule
PB & 5 & 0.822 & 0.842 & 0.851 & 0.859 & 0.864 & 0.865 & 0.880 & $-$0.021 ($-$) & $-$0.016 ($-$) & $-$0.015 ($-$) & 3200 & $-$0.015 ($-$) \\
 & 10 & 0.828 & 0.856 & 0.864 & 0.859 & 0.865 & 0.869 & 0.883 & $-$0.023 ($-$) & $-$0.017 ($-$) & $-$0.014 ($-$) & 3200 & $-$0.014 ($-$) \\
 & 20 & 0.831 & 0.853 & 0.862 & 0.851 & 0.867 & 0.869 & 0.886 & $-$0.035 ($-$) & $-$0.019 ($-$) & $-$0.017 ($-$) & 3200 & $-$0.017 ($-$) \\
 & 50 & 0.833 & 0.858 & 0.866 & 0.862 & 0.868 & 0.871 & 0.889 & $-$0.027 ($-$) & $-$0.021 ($-$) & $-$0.018 ($-$) & 3200 & $-$0.018 ($-$) \\
\midrule
VA & 5 & 0.786 & 0.781 & 0.778 & 0.809 & 0.800 & 0.797 & 0.859 & $-$0.050 ($-$) & $-$0.059 ($-$) & $-$0.063 ($-$) & 800 & $-$0.050 ($-$) \\
 & 10 & 0.799 & 0.796 & 0.788 & 0.826 & 0.825 & 0.818 & 0.849 & $-$0.023 ($-$) & $-$0.024 ($-$) & $-$0.031 ($-$) & 800 & $-$0.023 ($-$) \\
 & 20 & 0.817 & 0.821 & 0.822 & 0.836 & 0.840 & 0.841 & 0.857 & $-$0.021 ($-$) & $-$0.017 ($-$) & $-$0.017 ($-$) & 1600 & $-$0.017 ($-$) \\
 & 50 & 0.837 & 0.841 & 0.842 & 0.844 & 0.849 & 0.852 & 0.859 & $-$0.016 ($-$) & $-$0.010 ($-$) & $-$0.007 (var) & 1600 & $-$0.010 ($-$) \\
\midrule
CW & 5 & 0.882 & 0.887 & 0.890 & 0.892 & 0.896 & 0.898 & 0.888 & +0.004 (var) & +0.008 ($+$) & +0.010 ($+$) & 3200 & +0.010 ($+$) \\
 & 10 & 0.883 & 0.887 & 0.890 & 0.892 & 0.895 & 0.897 & 0.888 & +0.004 (ns) & +0.007 ($+$) & +0.009 ($+$) & 3200 & +0.009 ($+$) \\
 & 20 & 0.882 & 0.887 & 0.890 & 0.892 & 0.896 & 0.898 & 0.895 & $-$0.003 ($-$) & +0.001 (ns) & +0.003 ($+$) & 3200 & +0.003 ($+$) \\
\midrule
IRF & 5 & 0.902 & 0.908 & 0.909 & 0.904 & 0.910 & 0.911 & 0.890 & +0.014 ($+$) & +0.019 ($+$) & +0.021 ($+$) & 3200 & +0.021 ($+$) \\
 & 10 & 0.904 & 0.910 & 0.911 & 0.905 & 0.911 & 0.912 & 0.893 & +0.012 ($+$) & +0.017 ($+$) & +0.019 ($+$) & 1600 & +0.017 ($+$) \\
 & 20 & 0.905 & 0.912 & 0.913 & 0.905 & 0.911 & 0.914 & 0.897 & +0.008 ($+$) & +0.014 ($+$) & +0.017 ($+$) & 1600 & +0.014 ($+$) \\
\bottomrule
\end{tabular}
}
\end{table}

\section{Fine-tuned SAM\,3 as teacher of the small network (criterion not met)}\label{sec:s-ts}

We tested on PhenoBench ($k=5$ and $k=10$, the first three draws) whether SAM\,3 fine-tuned on the $k$ images can teach the small network
through the unlabelled tune images. The teacher used the FT recipe with a fixed learning rate of $10^{-5}$ and the mean of its two output modes. The student,
a SegFormer trained for 1600 steps, saw true labels in half of each batch and pseudo-labels of the
teacher in the other half. A second student had zero-shot SAM\,3 as teacher. The criterion, fixed before the results, had two parts: a gain of
at least \res{TS.margin} IoU over the better of the networks trained on the $k$ labels alone for 800 or 1600 steps, and a
significant advantage over the student of the zero-shot teacher. The first part was not met: the student reached \res{TS.stuFT},
against \res{TS.L1600} with 1600 steps (difference \res{TS.stuFT-L1600} [\res{TS.stuFT-L1600.lo}, \res{TS.stuFT-L1600.hi}]) and
\res{TS.L800} with 800 steps (\res{TS.stuFT-L800} [\res{TS.stuFT-L800.lo}, \res{TS.stuFT-L800.hi}]). The second part was met
(\res{TS.stuFT-stuZS} [\res{TS.stuFT-stuZS.lo}, \res{TS.stuFT-stuZS.hi}]). The test was not extended to other datasets.

\section{Comparison with the $k$ labels only (exploratory)}\label{sec:s-klabel}

In the main comparison, FT selects its learning rate and output mode on labelled tune images of the target dataset, and the empty-support guard falls
back to a variant chosen on tune labels. This exploratory analysis, added after the main results and all other analyses had been seen, uses neither, so the only labels of the target dataset are those of
the $k$ support images. Labels are still used elsewhere: the FT configuration comes from tune labels of the other datasets. As before, the SAM\,3 variant of the fusion is chosen on unlabelled tune images. The rule was written before its own
results existed.

\emph{FT.} For each target dataset and $k$, the configuration is the one of the first grid (five learning rates, two output modes) with
the highest tune score averaged over the other datasets that have this $k$. The tune score is that of the main protocol (three draws).
Nothing of the target dataset and no eval result enters. \emph{Fuse} is the fusion with 800 steps and without the guard.

FT has one run per cell, so the sign in Table~\ref{tab:s-klabel} is that of a single paired bootstrap over images (five draws) and not the
robustness label. It is compared with the sign of the main comparison (with the guard) for its first FT run. Fusion is better in
\res{KL.strict.fuse} cells, FT in \res{KL.strict.ft}, and \res{KL.strict.ns} are not significant, against \res{KL.main.fuse}, \res{KL.main.ft} and
\res{KL.main.ns} in the main comparison. The sign differs in \res{KL.changed} cells: \res{KL.tofuse} and \res{KL.tons} because of the FT configuration,
and \res{KL.toft} because of the missing guard. With the guard the counts are \res{KL.guard.fuse}, \res{KL.guard.ft} and \res{KL.guard.ns}. The largest
difference in favour of FT is \res{KL.big.fuse} (\res{KL.big.fusecell}) and in favour of fusion \res{KL.big.ft} (\res{KL.big.ftcell}).

The configuration ranked second was at most \res{KL.gap.k1} below the chosen one in mean tune score at $k=1$ and at most \res{KL.gap.k5} for
$k\geq5$, so another set of source datasets could give other picks. In the cells where the chosen configuration had been run three times, the sign
was the same in every run except at \res{KL.runs.mixed}. The fusion was developed on the five public datasets, so on
these its design is not independent of the target.

\begin{table}[h]
\centering\footnotesize
\caption{Fusion without the guard against FT with a configuration taken from the other datasets (I: instance masks, S: semantic head), one FT run.
FT$-$FT (main): difference to the first FT run of the main text. With guard: the same difference with the empty-support guard (--: the guard does not fire). Sign: 95\% interval above zero ($+$), below zero ($-$) or including zero (ns);
Sign (main): the same for the first FT run of the main comparison (with the guard). The change at GF $k=1$ comes from the missing guard, not from the FT configuration.
Where the chosen configuration had three runs, only \res{KL.runs.mixed} was unstable: $+$ in two runs and ns in the third.}
\label{tab:s-klabel}
\resizebox{\textwidth}{!}{\begin{tabular}{lllcclclcrc}
\toprule
Dataset & $k$ & FT configuration & Fuse & FT & Fuse$-$FT & Sign & with guard & Sign & FT$-$FT (main) & Sign (main) \\
\midrule
RF & 1 & $10^{-6}$ S & 0.873 & 0.875 & $-$0.003 [$-$0.006, +0.000] & ns & -- & -- & +0.001 (ns) & ns \\
 & 5 & $3\times10^{-6}$ I & 0.887 & 0.873 & +0.014 [+0.008, +0.021] & $+$ & -- & -- & $-$0.013 ($-$) & ns \\
 & 10 & $3\times10^{-5}$ I & 0.891 & 0.901 & $-$0.010 [$-$0.014, $-$0.007] & $-$ & -- & -- & +0.003 ($+$) & $-$ \\
 & 20 & $3\times10^{-5}$ I & 0.893 & 0.902 & $-$0.009 [$-$0.012, $-$0.006] & $-$ & -- & -- & $-$0.002 ($-$) & $-$ \\
 & 50 & $10^{-5}$ I & 0.899 & 0.910 & $-$0.011 [$-$0.015, $-$0.007] & $-$ & -- & -- & +0.001 (ns) & $-$ \\
\midrule
GF & 1 & $3\times10^{-6}$ S & 0.561 & 0.634 & $-$0.073 [$-$0.106, $-$0.040] & $-$ & +0.192 [+0.168, +0.217] & $+$ & $-$0.036 ($-$) & $+$ \\
 & 5 & $3\times10^{-5}$ S & 0.842 & 0.747 & +0.095 [+0.070, +0.120] & $+$ & -- & -- & $-$0.091 ($-$) & ns \\
 & 10 & $3\times10^{-5}$ I & 0.849 & 0.801 & +0.048 [+0.031, +0.066] & $+$ & -- & -- & +0.020 ($+$) & $+$ \\
 & 20 & $3\times10^{-5}$ S & 0.853 & 0.815 & +0.038 [+0.023, +0.053] & $+$ & -- & -- & $-$0.008 (ns) & $+$ \\
 & 50 & $3\times10^{-5}$ I & 0.851 & 0.839 & +0.011 [$-$0.002, +0.025] & ns & -- & -- & $-$0.011 (ns) & ns \\
\midrule
PB & 1 & $10^{-6}$ S & 0.665 & 0.859 & $-$0.194 [$-$0.197, $-$0.191] & $-$ & $-$0.025 [$-$0.029, $-$0.021] & $-$ & $-$0.004 ($-$) & $-$ \\
 & 5 & $3\times10^{-6}$ I & 0.859 & 0.869 & $-$0.010 [$-$0.012, $-$0.008] & $-$ & -- & -- & $-$0.012 ($-$) & $-$ \\
 & 10 & $3\times10^{-5}$ I & 0.859 & 0.884 & $-$0.024 [$-$0.027, $-$0.022] & $-$ & -- & -- & +0.000 (ns) & $-$ \\
 & 20 & $3\times10^{-5}$ S & 0.853 & 0.887 & $-$0.033 [$-$0.037, $-$0.030] & $-$ & -- & -- & +0.001 ($+$) & $-$ \\
 & 50 & $10^{-5}$ I & 0.862 & 0.886 & $-$0.024 [$-$0.026, $-$0.022] & $-$ & -- & -- & $-$0.004 ($-$) & $-$ \\
\midrule
VA & 1 & $10^{-6}$ S & 0.586 & 0.794 & $-$0.208 [$-$0.220, $-$0.196] & $-$ & -- & -- & $-$0.005 ($-$) & $-$ \\
 & 5 & $3\times10^{-6}$ I & 0.814 & 0.849 & $-$0.035 [$-$0.042, $-$0.029] & $-$ & -- & -- & $-$0.006 ($-$) & $-$ \\
 & 10 & $3\times10^{-5}$ S & 0.809 & 0.836 & $-$0.028 [$-$0.036, $-$0.019] & $-$ & -- & -- & $-$0.010 ($-$) & $-$ \\
 & 20 & $3\times10^{-5}$ S & 0.834 & 0.854 & $-$0.020 [$-$0.027, $-$0.014] & $-$ & -- & -- & +0.000 (ns) & $-$ \\
 & 50 & $3\times10^{-5}$ I & 0.843 & 0.854 & $-$0.011 [$-$0.017, $-$0.006] & $-$ & -- & -- & $-$0.007 ($-$) & $-$ \\
\midrule
CW & 1 & $10^{-6}$ S & 0.890 & 0.863 & +0.028 [+0.019, +0.038] & $+$ & -- & -- & $-$0.003 ($-$) & $+$ \\
 & 5 & $3\times10^{-6}$ I & 0.892 & 0.866 & +0.026 [+0.015, +0.039] & $+$ & -- & -- & $-$0.021 ($-$) & $+$ \\
 & 10 & $3\times10^{-5}$ I & 0.892 & 0.882 & +0.010 [+0.002, +0.021] & $+$ & -- & -- & $-$0.007 ($-$) & ns \\
 & 20 & $3\times10^{-5}$ S & 0.892 & 0.891 & +0.001 [$-$0.002, +0.004] & ns & -- & -- & $-$0.003 ($-$) & $-$ \\
\midrule
IRF & 1 & $10^{-6}$ S & 0.897 & 0.877 & +0.020 [+0.018, +0.023] & $+$ & -- & -- & +0.000 (ns) & $+$ \\
 & 5 & $3\times10^{-6}$ I & 0.905 & 0.882 & +0.023 [+0.020, +0.026] & $+$ & -- & -- & $-$0.008 ($-$) & $+$ \\
 & 10 & $3\times10^{-5}$ I & 0.905 & 0.893 & +0.012 [+0.010, +0.014] & $+$ & -- & -- & $-$0.003 ($-$) & $+$ \\
 & 20 & $3\times10^{-5}$ S & 0.905 & 0.895 & +0.010 [+0.009, +0.012] & $+$ & -- & -- & $-$0.003 ($-$) & $+$ \\
\bottomrule
\end{tabular}
}
\end{table}

\end{document}